\documentclass[letterpaper]{article} 
\usepackage[preprint]{aaai2027}
\usepackage[hyphens]{url}             
\usepackage{graphicx}                 
\usepackage{natbib}                   
\usepackage{caption}                  
\usepackage{booktabs}
\usepackage{array}
\usepackage{amsmath,amssymb,amsthm}
\usepackage{mathtools}
\usepackage{algorithm}
\usepackage{algorithmic}

\theoremstyle{plain}
\newtheorem{theorem}{Theorem}
\newtheorem{proposition}[theorem]{Proposition}
\newtheorem{lemma}[theorem]{Lemma}
\newtheorem{corollary}[theorem]{Corollary}
\theoremstyle{definition}
\newtheorem{definition}[theorem]{Definition}
\newtheorem*{definition*}{Definition}

\theoremstyle{remark}
\newtheorem{remark}[theorem]{Remark}

\newcommand{\R}{\mathbb{R}}
\newcommand{\E}{\mathbb{E}}
\newcommand{\KL}{\mathrm{KL}}

\newcommand{\wh}[1]{\widehat{#1}}
\newcommand{\wt}[1]{\widetilde{#1}}
\newcommand{\bLam}{\bar{\Lambda}}
\newcommand{\Meff}{M_{\mathrm{eff}}}
\newcommand{\Meffh}{M_{\mathrm{eff},h}}
\newcommand{\Mdir}{M_{\mathrm{dir}}}
\newcommand{\Mdirh}{M_{\mathrm{dir},h}}
\newcommand{\Mstar}{M_U^{\star}}
\newcommand{\Mstarh}{M_{U,h}^{\star}}
\newcommand{\Mtilde}{\Mdir}
\newcommand{\Mbar}{\Meff}
\newcommand{\Mbarh}{\Meffh}
\newcommand{\eps}{\varepsilon^{\mathrm{total}}}
\newcommand{\rhot}{\rho^{\mathrm{total}}}
\newcommand{\cdelta}{c_{\delta}}
\newcommand{\Cclass}{\mathcal{G}_{\mathrm{loc}}}
\newcommand{\SubOpt}{\mathrm{SubOpt}}
\newcommand{\Otil}{\widetilde{O}}
\newcommand{\Omtil}{\widetilde{\Omega}}

\title{Effective Participation under Local Privacy in Federated Offline Reinforcement Learning}

\author{
    Haowen Lan\textsuperscript{\rm 1},
    Nan Yang\textsuperscript{\rm 2}\thanks{Corresponding authors.},
    Yanli Li\textsuperscript{\rm 1},
    Dong Yuan\textsuperscript{\rm 1}\footnotemark[1]
}
\affiliations{
    \textsuperscript{\rm 1}The University of Sydney\\
    \textsuperscript{\rm 2}University of Southern Queensland\\
    hlan9232@sydney.edu.au, nan.yang@unisq.edu.au, yanli.li@sydney.edu.au, dong.yuan@sydney.edu.au
}

\begin{document}
\maketitle

\begin{abstract}
Imagine several hospitals learning a treatment policy from their past patient cases. Although many hospitals may participate, only a few may have encountered the patient conditions and treatment choices that matter for the best policy. A federation can therefore appear large while providing little useful information. We show that this mismatch is a fundamental limit within the local-release model we study, rather than a weakness of a particular estimator: the nominal number of clients can substantially overstate the benefit of collaboration. We study this phenomenon in federated offline linear Markov decision processes under client-level local differential privacy. For client-level Gaussian releases of local sufficient statistics, we identify $\Meff$, an occupancy-weighted notion of effective participation that captures how target-relevant coverage competes with accumulated local privacy noise, and that accommodates heterogeneous sample sizes and sensitivity radii. On aligned, sensitivity-matched rank-one instances it reduces to the participation proxy $M_U^\star$. More generally, a client contributes only through its coverage of directions that matter to the target policy. We establish privacy at the client level and a performance bound for finite samples under explicit conditions on coverage, spectrum, and sample size. On balanced two-feature instances with rank-one optimal occupancy, matching upper and lower bounds show that the limitation arises from the release model itself, rather than from a particular estimator. Further constructions clarify the roles of directional coverage and subspace dimension. Overall, under local privacy, useful participation is determined by where clients provide information, not simply by how many clients participate.
\end{abstract}

\section{Introduction}

What is the correct notion of participation in locally private federated offline reinforcement learning? Consider $M$ hospitals with the same data volume and privacy setting, but suppose only $K$ have observed the treatment direction relevant to the optimal policy. Without privacy, pooling their data improves coverage. Under local differential privacy (LDP), each hospital must randomize its statistics before the server sees them. Signal then accumulates only over the $K$ relevant hospitals, whereas local noise accumulates over all $M$ releases. Consequently, aggregating the full roster gives effective participation proportional to $K^2/M$, while aggregating the relevant subset gives $K$. The server may discard released messages, but doing so usefully requires identifying the relevant clients from the same noisy releases used for learning. This creates an identification bottleneck: before relevance is resolved, no selection or reweighting recovers the oracle participation scale. More clients therefore provide more useful information only when they add coverage where the target policy needs it.

Neither nominal client count nor aggregate coverage explains this paradox. Client count ignores whether local data support decisions used by the optimal policy, and aggregate coverage does not charge for the independent noise in each local message, which a trusted curator avoids by aggregating clean statistics before perturbation. A useful participation measure must therefore retain the client decomposition and compare value-relevant coverage with accumulated local noise.

We capture this through effective participation, $\Meffh$, which measures target-relevant coverage relative to the local privacy noise accumulated across clients. It recovers ordinary client count when clients are homogeneous and aligned, but can be much smaller when coverage is concentrated, misaligned, or privately unknown. Our finite-sample analysis shows that it governs the privacy cost $1/\sqrt{\rhot\Meff}$ under heterogeneous coverage and target occupancies.

\paragraph{Contributions.}
\begin{itemize}
\item \textbf{Effective participation.} We introduce $\Meff$, which measures collaboration through target-relevant coverage relative to accumulated local privacy noise, rather than through nominal roster size.
\item \textbf{A sharp participation limit.} We establish matching $1/\sqrt{\rhot\Meff}$ dependence on realizable instances, showing that effective participation is a property of the local-release model rather than of a particular estimator.
\item \textbf{Private relevance as an identification problem.} When client relevance is unknown, arbitrary transcript-dependent selection or reweighting cannot recover oracle participation below an identification threshold, and posterior weighting attains the corresponding transition. The framework further accommodates heterogeneous sensitivities and finite-sample estimation in linear Markov decision processes (MDPs).
\end{itemize}
Theorems~\ref{thm:privacy} and~\ref{thm:upper} hold for arbitrary public profiles; Corollary~\ref{cor:matching-rate} and Propositions~\ref{prop:unknown-relevance}--\ref{prop:dim} are proved on constructed families within the release class of Section~\ref{sec:setup}, and Proposition~\ref{prop:dim} leaves an $r^{1/4}$ gap. Proofs, constructions, and numerical details are in Appendices A--F (App.).

\section{Related Work}

\paragraph{Offline and federated offline RL.} Pessimistic value iteration and single-policy coverage \citep{JinYangWang2021} make the relation between behavior covariance and target occupancy central to offline RL. A large dataset can still be uninformative in feature directions that matter for the target policy. Federated offline RL extends this question to clients with complementary tabular or linear coverage \citep{ZhouFORL2024,WooShiJoshiChi2024,ShiXSY2023}. Without privacy, \citet{WooShiJoshiChi2024} show that collaborative single-policy coverage suffices, so clients without target coverage cost nothing; under local release they still add noise, cutting the relevant scale from $K$ to $K^2/M$. FEDORA \citep{RengarajanFEDORA2024} weights client policies by performance estimated on local data and down-weights irrelevant data; under local privacy such estimates must come from the noisy releases, which is the identification problem of Proposition~\ref{prop:unknown-relevance}. DRPO and FORLER study distribution shift, policy pollution, and safe improvement with decentralized private data \citep{YueDRPO2024,QiaoYueFORLER2026}.

\paragraph{Private reinforcement learning.} Central-DP offline RL, including expert-level private offline RL and PriMORL, relies on a trusted curator that sees unnoised inputs \citep{QiaoWang2023,SharmaExpertDP2025,RioPriMORL2024}. We have no trusted curator: one client's entire offline block is adjacent, and each client randomizes its statistics locally. Local-DP RL \citep{Garcelon2021,LiaoHeGu2023} shares this trust boundary but uses interactive feedback, and private bandits and linear-MDP exploration study central or joint privacy \citep{SajedSheffet2019,NgoVietriWu2022}. Here the behavior data are fixed before learning, so the bottleneck is whether noisy client covariances cover the target policy's directions.

\paragraph{Heterogeneity in federated learning.} Federated optimization has studied weighting under unequal privacy budgets and data sizes \citep{NobleBelletDieuleveut2022,MalekmohammadiYuCao2024}, and \citet{ZengYangZhuJinYuan2026} separate label-distribution skew from label-coverage deficiency in supervised federated learning. Classical LDP estimation \citep{DJW2013,WangXu2019}, inter-silo record-level private optimization \citep{LowyRazaviyayn2023}, private federated bandits \citep{HuangFLCB2023}, and shuffle privacy \citep{CheuSUZZ2019,ErlingssonFMRTT2019,BalleBGN2019} use different objectives or trust models.

\section{Problem Setup}\label{sec:setup}

\subsection{Federated Linear MDP}
Client $m\in[M]$ holds a block $\mathcal D_m$ of $N_m$ trajectories collected under a behavior policy $\mu_m$, with step-$h$ covariance $\Lambda_{h,m}$ and public Frobenius radius $U_m^{(\Lambda)}$; coverage may differ across clients. Let $\bLam_h=\sum_m\Lambda_{h,m}$, $N_{\rm tot}=\sum_mN_m$, and let $\Sigma_h^{\star}$ denote the optimal-policy feature occupancy. $\bLam_h^\dagger$ denotes the Moore--Penrose pseudoinverse, restricted to the retained subspace of condition (R0) when Section~\ref{sec:mechanism} retains one, and $\bLam_h^{\dagger2}:=(\bLam_h^\dagger)^2$.

We adopt the episodic linear MDP of \citet{JinYangWang2021}: state space $\mathcal S$, action space $\mathcal A$, horizon $H$, feature map $\phi: \mathcal S \times \mathcal A \to \R^{d}$ with $\|\phi\|_2 \le 1$, and rewards $|r_h|\le1$ a.s.  For every $V:\mathcal S\to[-(H-h),H-h]$, the Bellman backup is linear,
$({\mathbb B}_hV)(s,a)=\langle\phi(s,a),w_h^V\rangle$, and the standard linear-MDP normalization supplies the public deterministic envelope
$\|w_h^V\|_2\le W_h:=(H-h+1)\sqrt d$.  In particular $|V_h^{\star}|\le H-h+1$ and $Q_h^{\star}(s,a)=\langle\phi(s,a),w_h^{\star}\rangle$.

\subsection{Local Release Mechanism}
For each step $h$, let
$\Lambda_{h,m}:=\sum_{(s,a)\in\mathcal D_m}\phi\phi^\top$ and
$b_{h,m}:=\sum_{(s,a,s')\in\mathcal D_m}\phi(r+\wh V_{h+1}(s'))$ denote the \emph{raw} statistics. The client clips them to public radii $U_m^{(\Lambda)}$ and
\begin{equation}
  U_m^{(b)} \;:=\; 2H\sqrt{N_m U_m^{(\Lambda)}},
  \label{eq:Ub}
\end{equation}
a valid add/remove sensitivity (App.~A.1).

\begin{definition*}[Gaussian local release class]
Fix a public roster $[M]$, public $\{N_m,U_m^{(\Lambda)},U_m^{(b)}\}$, and the balanced allocation $\rho_{b,h}=\rho_{\Lambda,h}=\rhot/(2H)$, fixed independently of the data. A mechanism in $\Cclass$ outputs, for every roster slot $(m,h)$,
$\wt\Lambda_{h,m}=\operatorname{clip}_F(\Lambda_{h,m};U_m^{(\Lambda)})+E_{h,m}$ and $\wt b_{h,m}=\operatorname{clip}_2(b_{h,m};U_m^{(b)})+e_{h,m}$.
Here $e_{h,m}$ is isotropic Gaussian, and $E_{h,m}$ is isotropic in orthonormal Frobenius coordinates for symmetric matrices. All noise is zero mean and independent across clients, channels, and steps. Its variance is fixed by the public zCDP allocation. The class excludes data-dependent calibration, non-Gaussian or correlated local randomization, and data-dependent roster disclosure; the server is otherwise unrestricted in post-processing, including selection and reweighting of released messages. App.~A.1 states the adjacency convention and the dummy-message requirement.
\end{definition*}

Each client uses a global zCDP budget $\rhot$. We convert this budget to $(\eps,\delta)$ through
\begin{equation}
 \rhot
 =\Bigl(\sqrt{\log(1/\delta)+\eps}-\sqrt{\log(1/\delta)}\Bigr)^2,
 \label{eq:rho-exact}
\end{equation}
which solves $\rho+2\sqrt{\rho\log(1/\delta)}=\eps$; equivalently $1/\sqrt{\rhot}=\Theta(\sqrt{\log(1/\delta)}/\eps)$ in the standard regime $\eps\le\log(1/\delta)$ \citep{BunSteinke2016}, with the exact reciprocal in App.~A.3. All theorem and proof rates use $1/\sqrt{\rhot}$, and each Gaussian coordinate has variance $\sigma_{\bullet,m}^2=H(U_m^{(\bullet)})^2/\rhot$.

\begin{theorem}[Client-level privacy of the release]\label{thm:privacy}
Under the fixed-roster transcript above, calibrating both Gaussian channels with $\rho_{b,h}=\rho_{\Lambda,h}=\rhot/(2H)$ makes the $2H$ releases compose adaptively to $\rhot$-zCDP. Hence the full labeled transcript satisfies client-level $(\eps,\delta)$-DP; the estimator and any secure aggregate inherit the guarantee by post-processing. Revealing which client is physically absent is not covered.
\end{theorem}

For the utility analysis, define
\begin{equation}
 \mathcal E_{\rm nc}:=
 \bigcap_{m\in[M],\,h\in[H]}
 \{\|\Lambda_{h,m}\|_F\le U_m^{(\Lambda)}\}.
 \label{eq:no-clipping-event}
\end{equation}
On $\mathcal E_{\rm nc}$ both clippings are inactive for every adaptive broadcast with $\|\wh V_{h+1}\|_\infty\le H$ (App.~A.2), so $\wt\Lambda_h=\bLam_h+E_{\Lambda,h}$ and $\wt b_h=\bar b_h+E_{b,h}$; privacy does not use this event. The choice $U_m^{(\Lambda)}=N_m$ guarantees the event because $\|\Lambda_{h,m}\|_F\le\sum_i\|\phi_i\phi_i^\top\|_F\le N_m$. Smaller radii require a public condition on the design or a bound $\Pr(\mathcal E_{\rm nc}^c)\le\eta_{\rm clip}$.

\section{Effective Participation}\label{sec:effective-necessity}

\subsection{Definition and Interpretation}
For a unit direction $v$ and step $h$, let $a_{h,m}(v) := v^{\top}\Lambda_{h,m} v$ and $A_h(v) := \sum_m a_{h,m}(v) = v^{\top}\bLam_h v$. Let $\Sigma_h^{\star} := \E_{\pi^{\star}}[\phi\phi^{\top}]$ be the feature second moment under $\pi^{\star}$. We suppress $h$ on families that are identical across steps.

We use a single matrix/feature concentrability notion throughout:
\begin{equation}
 C^\star:=\max_{h\in[H]}\inf\{C\ge1:\ \Sigma_h^\star\preceq C\,\bar\Sigma_h\},
 \label{eq:matrix-concentrability}
\end{equation}
where $\bar\Sigma_h:=\E_{\bar\mu_h}[\phi\phi^\top]$ for the $N_m$-weighted behavior mixture $\bar\mu_h:=\sum_m(N_m/N_{\rm tot})\mu_{m,h}$, so $\E\bLam_h=N_{\rm tot}\bar\Sigma_h$. This requires domination in feature covariance, not positive behavior probability on every decision action.

\begin{definition*}[Effective participation]
For any fixed public set $\mathcal C\subseteq[M]$, let
$\bLam_{h,\mathcal C}:=\sum_{m\in\mathcal C}\Lambda_{h,m}$. Define
\begin{equation}
  \Meffh(\mathcal C) :=
  \frac{1}{\mathrm{tr}\bigl(\bLam_{h,\mathcal C}^{\dagger 2}\Sigma_h^{\star}\bigr)
  \sum_{m\in\mathcal C} N_m U_m^{(\Lambda)}} .
  \label{eq:Meff}
\end{equation}
The inverse is restricted to the feature subspace in (R0). We abbreviate $\Meffh([M])$ as $\Meffh$.
\end{definition*}
Equation~\eqref{eq:Meff} is dimensionless: the trace factor scales as the
inverse square of sample count, while
$\sum_mN_mU_m^{(\Lambda)}$ scales as its square.  The latter is exactly
the aggregate $b$-channel noise scale, since
$\sum_mN_mU_m^{(\Lambda)}=\sum_m(U_m^{(b)})^2/(4H^2)$, and the trace
factor measures how the inverse covariance propagates that noise toward
the target occupancy.  Thus $\Meffh$ is a normalized signal-to-noise
participation scale, not necessarily a literal number of clients, and it
may be below one.  When $U_m^{(\Lambda)}=N_m$ and clients are homogeneous
and aligned, it recovers ordinary client count.  Otherwise each client is credited for useful coverage and charged its contribution $N_mU_m^{(\Lambda)}$ to release noise. We write
$\Meff$ when it is constant across steps. Because the sensitivity sum charges
each client separately, $\Meffh$ is not a functional of the pooled
covariance: App.~C.10 gives two rosters with identical $\bar\Sigma_h$,
$C^\star$ and $N_{\rm tot}$ whose effective participation differs by
$\sqrt d$. The algorithm never evaluates $\Meffh$ or $\Sigma_h^\star$;
only the error analysis refers to the optimal-policy occupancy. The
server can still certify $\Meffh$ from below, since $\|\phi\|_2\le1$
caps $\mathrm{tr}(\bLam_h^{\dagger2}\Sigma_h^\star)$ by
$\lambda_{r_{\rm alg}}(\bLam_h)^{-2}$ (App.~B.6).

\begin{figure}[t]
  \centering
  \includegraphics[width=\columnwidth]{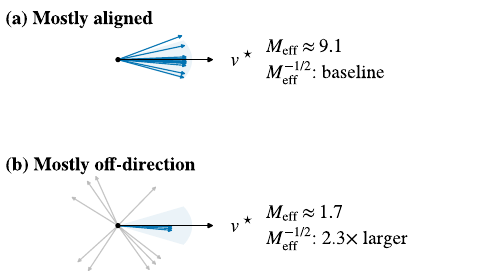}
  \caption{Effective participation \eqref{eq:Meff} on two rosters of $M=12$ clients with the same public radii, differing only in the directions they cover. The privacy term enters as $\Meff^{-1/2}$, so the annotation compares errors, not variances: $\sqrt{9.1/1.7}\approx2.3$.}
  \label{fig:meff}
\end{figure}

Repeated target-direction coverage improves the inverse quadratically, whereas independent local noise accumulates linearly; hence aligned homogeneous clients give $\Meffh\asymp M$, while off-direction clients may add noise without useful coverage (Figure~\ref{fig:meff}).

If $\Sigma_h^\star$ has rank one, $\Sigma_h^\star=v_h^\star(v_h^\star)^\top$, then \eqref{eq:Meff} reduces to a directional inverse norm, $\Meffh=1/(\|\bLam_h^\dagger v_h^\star\|_2^2\sum_mN_mU_m^{(\Lambda)})$, and if in addition $v_h^\star$ is an eigendirection of $\bLam_h$ this becomes $A_h(v_h^\star)^2/\sum_mN_mU_m^{(\Lambda)}$. Under the further sensitivity matching $\sum_mN_mU_m^{(\Lambda)}=\sum_m(U_m^{(\Lambda)})^2$, as when $U_m^{(\Lambda)}=N_m$, it equals the aligned coverage proxy
\begin{equation}
  \Mstarh := \frac{A_h(v_h^{\star})^{2}}{\sum_m (U_m^{(\Lambda)})^{2}},
  \label{eq:Mstar}
\end{equation}
the aligned participation proxy quoted in the abstract. These are special cases of \eqref{eq:Meff}, not separate measures; App.~C.7 states the general relation and the three factors by which $\Mstarh$ can overstate $\Meffh$.

The next theorem shows that this dependence is necessary on a realizable family.

\subsection{Necessity of Effective Participation}
\begin{theorem}[Minimax lower bound on a balanced two-feature family]\label{thm:lower}
Within $\Cclass$, consider the fully specified linear-MDP family in App.~C.2. Each step has one public constant feature and one signed decision feature, homogeneous sample sizes and sensitivity radii, a deterministic common transition, and nonnegative rewards $1/2+\sigma_h a\Delta$. The declared radii equal the raw covariance norms, so $\mathcal E_{\rm nc}$ holds deterministically and both clipping operations are inactive. The optimal occupancy is rank one, while the populated covariance has rank two; $r_{\rm alg}=2$, $\kappa_h=1$, and $\Meffh\asymp\Mstarh\asymp M$ for all $h$. Define
\begin{equation}
\mathcal R_{\Cclass}:=\inf_{\mathcal A\in\Cclass}
\sup_{\sigma\in\{\pm1\}^H}\E[V_1^{\star,\sigma}-V_1^{\wh\pi}].
 \label{eq:minimax-risk}
\end{equation}
Then
\begin{equation}
  \mathcal R_{\Cclass}
  \ge \Omega\!\left(\min\!\left\{H,
  \frac{H^{5/2}}{\sqrt{\rhot\Meff}}\right\}\right).
  \label{eq:thm-lower-rate}
\end{equation}
Since $\Meff\asymp\Mstar$ on this family, $\Mstar$ gives the same rate up to an absolute factor.
\end{theorem}

Thus $\Meff$ is not an artifact of the estimator: even unrestricted server post-processing cannot improve this dependence within $\Cclass$. The realizable construction and proof are given in App.~C.2--C.5.

Table~\ref{tab:glance} summarizes the scales predicted by effective participation; its rows are reductions of $\Meffh$, not separate complexity measures.

\begin{table*}[t]
\centering
\setlength{\tabcolsep}{6pt}
\renewcommand{\arraystretch}{1.12}
\begin{tabular}{@{}>{\raggedright\arraybackslash}p{.31\textwidth}
                    >{\centering\arraybackslash}p{.18\textwidth}
                    >{\raggedright\arraybackslash}p{.43\textwidth}@{}}
\toprule
Setting & Effective scale & Privacy implication \\
\midrule
$M$ aligned clients &
$\Meff=\Theta(M)$ &
Federation works as expected: the privacy error decreases as $1/\sqrt M$. \\
$K$ relevant clients among $M$, relevance private &
$\Meff=\Theta(K^2/M)$ &
Nominal $M$ overstates useful participation, and private relevance prevents recovery of the oracle $K$ scale below the identification threshold. \\
Known relevant subset of size $K$ &
$\Meff(\mathcal C_{\rm sig})=\Theta(K)$ &
Identifying the useful clients recovers oracle participation and the $1/\sqrt K$ rate. \\
Trusted curator with $M$ aligned clients &
$M^2$ (rate equivalent) &
The trust model changes the client scaling: clean aggregation before privatization gives $1/M$. \\
$r$-dimensional isotropic coverage &
$\Meff=\Theta(M/r^{3/2})$ &
Participation depends on coverage geometry, not only on nominal $M$. \\
\bottomrule
\end{tabular}
\caption{What effective participation explains. Common factors in $H$, $\rhot$, and logarithms are suppressed. Local-release rows specialize $\Meffh(\mathcal C)$; the trusted-curator $M^2$ is only rate equivalent. Table~\ref{tab:dependency-audit} gives detailed conditions.}
\label{tab:glance}
\end{table*}

\section{Achievability under Local Privacy}\label{sec:mechanism}

\subsection{Pessimistic Construction}
The achievability witness combines three ideas: a floored projected
inverse that is defined for every noisy release, a full bonus that gives
uniform pessimism, and an inverse-coverage analysis that turns
isotropic local noise into the $\Meffh^{-1/2}$ rate.

Projecting the release before inversion removes the off-subspace bias of the full inverse (App.~E).

For a target failure probability $\eta$, define the public covariance-noise scale
\begin{equation}
 \tau_{\Lambda,h}:=c\sqrt{\frac{Hd\log(dH/\eta)}{\rhot}
 \sum_m(U_m^{(\Lambda)})^2},
 \label{eq:tau-lambda-main}
\end{equation}
a public high-probability envelope for $\|E_{\Lambda,h}\|_{\rm op}$.

We instantiate the pessimistic value iteration (PEVI) template of \citet{JinYangWang2021}. For any release, select its top $r_{\rm alg}$ eigenvectors $\wh U_h$, where $r_{\rm alg}$ is a public retained rank, under a fixed tie rule and set
\begin{equation}
  M_h:=\wh U_h\operatorname{Inv}_{+}\left(
  \wh U_h^{\top}\wt\Lambda_h\wh U_h+\lambda I\right)\wh U_h^{\top}.
  \label{eq:Mh-main}
\end{equation}
Here $\operatorname{Inv}_{+}$ inverts the retained block above the public
floor $\lambda/2$ and returns zero otherwise. A failed gate returns a
fixed safe policy before bonus evaluation. This fixed rule defines the
estimator for every symmetric release and ensures $M_h\succeq0$; on the
good event, $M_h$ is the usual projected inverse (App.~B.1--B.2).
The three server-computable bonus components are
\begin{equation}
\begin{aligned}
  \tau_{b,h}
  :={}&\sqrt{\frac{2LH}{\rhot}
  \textstyle\sum_m(U_m^{(b)})^2},\\
  \Gamma_h^{(b)}(s,a)
  :={}&\tau_{b,h}\bigl\|M_h\,\phi(s,a)\bigr\|_2,\\
  \Gamma_h^{\rm model}(s,a)
  :={}&W_h\Bigl[(\tau_{\Lambda,h}+\lambda)
  \|M_h\phi(s,a)\|_2\\
  &\qquad+\|(I-\wh P_h)\phi(s,a)\|_2\Bigr],\\
  \Gamma_h(s,a):={}&\Gamma_h^{\rm stat}(s,a)
  +\Gamma_h^{(b)}(s,a)+\Gamma_h^{\rm model}(s,a),
\end{aligned}
\label{eq:priv-bonus-main}
\end{equation}

where $\wh P_h=\wh U_h\wh U_h^\top$ and $\Gamma_h^{\rm stat}=\beta_{\rm stat}\sqrt{\phi^\top M_h\phi}$ is the usual self-normalized term with $\beta_{\rm stat}=\widetilde O(dH)$ (App.~B.6). With $\wh w_h=M_h\wt b_h$, the estimator uses the pessimistic recursion
\begin{equation}
\begin{aligned}
 \wh Q_h(s,a)&=\bigl[\langle\phi(s,a),\wh w_h\rangle
   -\Gamma_h(s,a)\bigr]_{[-(H-h+1),\,H-h+1]},\\
 \wh V_h(s)&=\max_a\wh Q_h(s,a),\qquad
 \wh\pi_h(s)\in\arg\max_a\wh Q_h(s,a).
\end{aligned}
 \label{eq:pessimistic-recursion}
\end{equation}
Here $L\asymp r_{\rm alg}+\log(1/\eta)$. On the good event, $\Gamma_h$ is uniform over state--action pairs: $\Gamma_h^{(b)}$ propagates $b$-noise through $M_h$, and $\Gamma_h^{\rm model}$ covers covariance noise, ridge bias, and subspace error. Pessimism is established before target-occupancy averaging, which then exposes $\Meffh$. All bonus quantities are public or computed from the release; Algorithm~\ref{alg:pevi} in App.~B gives the pseudocode.

\subsection{Finite-Sample Guarantee}
We first specialize the guarantee to a homogeneous full-rank profile and then give the general result. Suppose $N_m=N$, $U_m^{(\Lambda)}=U$, the retained rank is full ($r_{\rm alg}=d$, so no subspace is estimated), the aggregate covariance is well conditioned ($\kappa_h=O(1)$), and the ridge is set at $\lambda=\Theta(\tau_{\Lambda,h})$. Then the subspace term of the model envelope vanishes, and \eqref{eq:thm-upper-rate} below reads
\begin{equation}
\begin{aligned}
 V_1^\star-V_1^{\wh\pi}\le\Otil\Bigl(&
 \underbrace{\tfrac{\sqrt{C^\star}d^{3/2}H^2}{\sqrt{N_{\rm tot}}}}_{\text{sampling}}\\
 &+\min\bigl\{H,\
 \underbrace{\tfrac{H^{5/2}\sqrt d}{\sqrt{\rhot\Meff}}}_{\text{privacy}}
 +\underbrace{\textstyle\sum_h\mathcal B_h}_{\text{covariance/ridge}}\bigr\}\Bigr).
\end{aligned}
 \label{eq:simple-upper}
\end{equation}
If, in addition, $\Sigma_h^\star$ is rank one along an eigendirection of $\bLam_h$ and $U=N$, then $\Meffh=\Mstarh$ (Section~\ref{sec:effective-necessity}). The general statement keeps the same three terms and replaces homogeneity by arbitrary public profiles and full rank by a retained subspace, which reintroduces the Davis--Kahan term in $\mathcal B_h$.

\begin{theorem}[Upper bound for effective participation]\label{thm:upper}
For each step let $P_h$ be the clean top-$r_{\rm alg}$ projector and let $\kappa_h:=\lambda_1(\bLam_h)/\lambda_{r_{\rm alg}}(\bLam_h)$ be the retained-block condition number. With $\tau_{\Lambda,h}$ defined in \eqref{eq:tau-lambda-main}, assume:
\begin{description}
\item[\normalfont(R0)] \emph{(subspace capture)} $\mathrm{supp}(\Sigma_h^{\star})\subseteq\mathrm{range}(P_h)$;
\item[\normalfont(R1)] \emph{(relative spectral stability)} $\kappa_h<\infty$ and the ridge in \eqref{eq:Mh-main} obeys $2\tau_{\Lambda,h}\le\lambda\le c_0\lambda_{r_{\rm alg}}(\bLam_h)$ for every $h$, for an absolute $c_0<1$;
\item[\normalfont(R2)] \emph{(subspace recovery)} when $r_{\rm alg}<d$, the boundary gap $\Delta_h:=\lambda_{r_{\rm alg}}(\bLam_h)-\lambda_{r_{\rm alg}+1}(\bLam_h)$ satisfies $\Delta_h\ge4\tau_{\Lambda,h}$. When $r_{\rm alg}=d$, $P_h=I$ is fixed and (R2) is omitted;
\item[\normalfont(R3)] \emph{(finite samples)} $N_{\mathrm{tot}}\ge8\log(2dH/\eta)/\lambda_{\min,+}(\bar\Sigma_h)$ for every $h$.
\item[\normalfont(R4)] \emph{(inactive clipping for utility)} the event $\mathcal E_{\rm nc}$ in \eqref{eq:no-clipping-event} satisfies $\Pr(\mathcal E_{\rm nc}^{c})\le\eta_{\rm clip}$, with $\eta+\eta_{\rm clip}<1$.
\end{description}
For the PEVI value class use the public envelope $W_h=(H-h+1)\sqrt d$ from \S\ref{sec:setup}.  Define the population rate envelope for covariance, ridge, and subspace effects,
\begin{equation}
\begin{aligned}
 \mathcal B_h:={}&2\kappa_h W_h(\tau_{\Lambda,h}+\lambda)
 \sqrt{\mathrm{tr}(\bLam_h^{\dagger2}\Sigma_h^\star)}\\
 &+\mathbf 1\{r_{\rm alg}<d\}\frac{2W_h\tau_{\Lambda,h}}{\Delta_h}.
\end{aligned}
 \label{eq:bias-ledger-main}
\end{equation}
and the $b$-channel privacy term
\begin{equation}
 \mathcal P_{\rm priv}:=
 \frac{H^{3/2}\sqrt{r_{\rm alg}}}{\sqrt{\rhot}}
 \sum_{h=1}^H \kappa_h\,\Meffh^{-1/2}.
 \label{eq:stepwise-privacy-main}
\end{equation}
Algorithm~\ref{alg:pevi} is defined for every symmetric release by \eqref{eq:Mh-main}--\eqref{eq:pessimistic-recursion}. With probability at least $1-\eta-\eta_{\rm clip}$, the event $\mathcal E_{\rm good}:=\mathcal E_{\rm nc}\cap\mathcal E_{\rm an}$ occurs. Condition (R1) then makes every spectral gate pass, and the pessimistic algorithm satisfies
\begin{equation}
\begin{aligned}
 V_1^\star-V_1^{\wh\pi}
 \le\Otil\!\Biggl(&
 \frac{\sqrt{C^\star}d^{3/2}H^2}{\sqrt{N_{\rm tot}}}\\
 &+\min\!\Bigl\{H,\,\mathcal P_{\rm priv}
 +\sum_{h=1}^H\mathcal B_h\Bigr\}\Biggr).
\end{aligned}
\label{eq:thm-upper-rate}
\end{equation}
When $\kappa_h=O(1)$, $\Meffh\equiv\Meff$, and $\sum_h\mathcal B_h$ is lower order, the privacy rate is $\Otil(H^{5/2}\sqrt{r_{\rm alg}}/\sqrt{\rhot\Meff})$.
\end{theorem}

\paragraph{Choosing the retained rank.}
The public $r_{\rm alg}$ is not selected from $\Sigma_h^\star$: $r_{\rm alg}=d$ makes (R0) automatic and (R2) vacuous, while a smaller rank needs an externally specified model rank.

\begin{corollary}[Matching privacy rate]\label{cor:matching-rate}
On the balanced two-feature family of Theorem~\ref{thm:lower}, suppose
the conditions of Theorem~\ref{thm:upper} hold and the ordinary sampling
term is lower order. Then, after converting the upper bound to
expectation as in App.~C.5,
\begin{equation}
 \mathcal R_{\Cclass}
 =\widetilde{\Theta}\!\left(
 \min\!\left\{H,\frac{H^{5/2}}{\sqrt{\rhot\Meff}}\right\}\right).
 \label{eq:matching-rate-cor}
\end{equation}
Thus $1/\sqrt{\rhot\Meff}$ is the minimax privacy dependence for this
release model on the realizable family.
\end{corollary}

Conditions (R0)--(R2) describe the regime in which the target subspace remains recoverable at the privacy-noise scale $\tau_{\Lambda,h}$; near its boundary the error moves toward the value ceiling (App.~F.10). Up to constants and logarithms, the bounds meet with privacy dominating sampling error when $\max\{H^3,Hd\}\lesssim\rhot\Meff\lesssim r_{\rm alg}HN_{\rm tot}/(C^\star d^3)$; App.~B.7 gives the constants and bias requirements.

\begin{figure*}[t]
  \centering
  \includegraphics[width=\textwidth]{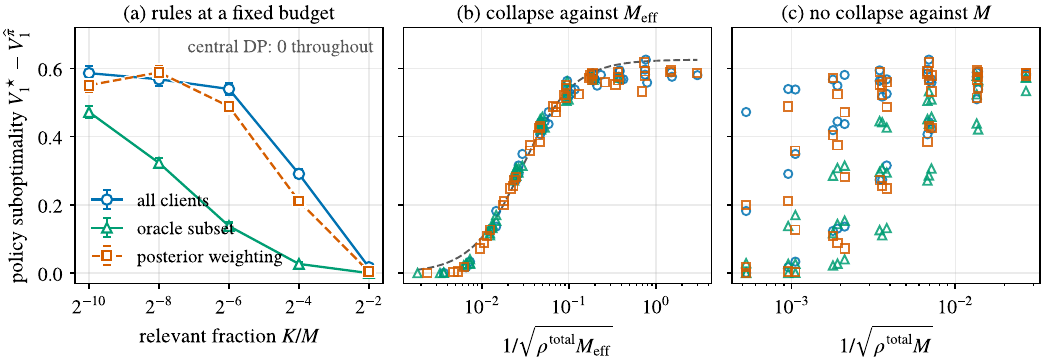}
  \caption{Effective participation, not roster size, predicts
  policy suboptimality. (a) On one $M=2^{20}$ roster at $\eps=8$,
  uniform aggregation pays $\Meff([M])\propto K^2/M$, the oracle subset pays
  $\Meff(\mathcal C_{\rm sig})\propto K$, and posterior weighting interpolates
  according to relevance identifiability. (b),~(c) Across
  $135$ runs spanning the displayed client fractions and privacy budgets,
  errors collapse against each rule's effective participation (RMS $0.026$)
  but not against $M$ (RMS $0.144$), measured about one common monotone fit. Runs use Algorithm~\ref{alg:pevi} with noise in both channels and ridge $2\tau_{\Lambda,h}$ but subtract only $\Gamma^{(b)}_h$; subtracting $\Gamma^{(b)}_h+\Gamma^{\rm model}_h$ gives RMS $0.033$ and $0.143$ (App.~F.11). Means over $200$ seeds; error bars show
  one standard error.}
  \label{fig:roster-policy-gap}
\end{figure*}

\section{Consequences of Effective Participation}

\subsection{Participation Profiles}\label{sec:participation-profiles}

\begin{remark}[Reductions of $\Meff$]\label{rem:reductions}
For rank-one aligned occupancy with sensitivity matching, $\Meffh=\Mstarh$. In general, occupancy spread, covariance misalignment, and sensitivity mismatch separate the two quantities; App.~C.7 gives the exact factors.
\end{remark}

The aligned sensitivity-matched rank-one slice gives an exact \emph{oracle} admission criterion. For a current client set $\mathcal C$, write $A_{\mathcal C}=\sum_{m\in\mathcal C}a_m(v^\star)$ and $B_{\mathcal C}=\sum_{m\in\mathcal C}(U_m^{(\Lambda)})^2$. When the reductions in Remark~\ref{rem:reductions} apply, adding client $j\notin\mathcal C$ changes effective participation by
\begin{equation}
 \frac{\Meff(\mathcal C\cup\{j\})}{\Meff(\mathcal C)}
 =\frac{(1+a_j(v^\star)/A_{\mathcal C})^2}
 {1+(U_j^{(\Lambda)})^2/B_{\mathcal C}}.
 \label{eq:client-admission}
\end{equation}
Hence the client helps exactly when
$2a_j(v^\star)/A_{\mathcal C}+(a_j(v^\star)/A_{\mathcal C})^2
>(U_j^{(\Lambda)})^2/B_{\mathcal C}$.
Since $a_j(v^\star)$ depends on the unknown occupancy and on covariances seen only through privatized releases, this is a structural characterization of admission, not an executable selection rule.
A client with no target-direction coverage strictly hurts the aggregate over $\mathcal C\cup\{j\}$, because it adds local noise without signal. With $K$ equally informative clients among $M$, this calculation gives $\Meff([M])=K^2/M$ but $\Meff(\mathcal C_{\rm sig})=K$. This is the participation paradox.

\begin{remark}[Oracle weighting and private relevance]\label{rem:selection}
Because released messages can be discarded by post-processing, the relevant question is how much effective participation an optimal weighting can recover; $\Meff(\mathcal C)$ is accordingly a property of the client set a protocol aggregates rather than of the roster. In the aligned slice, weighting client $m$ by $w_m\ge0$ replaces $A_{\mathcal C}$ and $B_{\mathcal C}$ by $\sum_mw_ma_m(v^\star)$ and $\sum_mw_m^2(U_m^{(\Lambda)})^2$, so Cauchy--Schwarz gives
$\sup_{w\ge0}\Meff(w)=\sum_{m}a_m(v^\star)^2/(U_m^{(\Lambda)})^2$ at $w_m^\star\propto a_m(v^\star)/(U_m^{(\Lambda)})^2$: weighting each client by its target-direction coverage normalized by sensitivity maximizes effective participation, and recovers the scale $K$ in the spiked example. Weights by data size or by privacy-noise level, as studied in private federated optimization \citep{NobleBelletDieuleveut2022,MalekmohammadiYuCao2024}, ignore $a_m(v^\star)$; with equal sizes and radii both reduce to uniform weighting at the $K^2/M$ scale. The optimal weights depend on $a_m(v^\star)$, which is itself private, since sample sizes and sensitivity radii are public but target-direction coverage is not. Client selection therefore becomes a relevance-identification problem.
\end{remark}

Because relevance is private, a server that may select or reweight must first infer it from the same noisy messages. Let $\mathcal G$ be generated by all $\Lambda$-releases and the $\sigma$-free part of the $b$-releases, whose law does not depend on $\sigma$, let $\nu_m:=\Pr(m\in\mathcal C_{\rm sig}\mid\mathcal G)$, and define \emph{posterior-weighted effective participation}
\begin{equation}
 \Meff^{\rm unk}:=\frac{a^2}{U^2}\,\E\Bigl[\sum\nolimits_m\nu_m^2\Bigr]
 \in\bigl[\Meff([M]),\,\Meff(\mathcal C_{\rm sig})\bigr].
 \label{eq:meff-unknown-main}
\end{equation}

\begin{proposition}[Unknown relevance]\label{prop:unknown-relevance}
On a spiked family with common public $N_m=N$ and $U_m^{(\Lambda)}=U$, in which each client is relevant independently with probability $p$ (so $K=pM$ in expectation), a relevant client covers $v^\star$ with coverage $a\le U$ and an irrelevant one an orthogonal direction, and relevance is not public, every protocol in $\Cclass$, including one that selects or reweights messages by an arbitrary measurable function of the whole transcript, incurs
$\Omega(\min\{H,H^{5/2}/\sqrt{\rhot\Meff^{\rm unk}}\})$
whenever $R:=\E[\sum_m\nu_m^2]\ge c_1$ for an absolute constant $c_1$; this holds automatically in the active regime when $\rhot\lesssim H^3$, and otherwise the bound holds with $\max\{R,c_1\}$ in place of $R$. Posterior weighting, which uses only $N$, $U$, the public noise scales and $p$, attains this rate. Writing $\vartheta\le3\rhot$ for the per-client divergence between a relevant and an irrelevant release,
$\Meff^{\rm unk}\asymp\min\{\Meff(\mathcal C_{\rm sig}),e^{\vartheta}\Meff([M])\}$,
so $\Meff^{\rm unk}=\Theta(K^2/M)$ for $\rhot=O(1)$ and the oracle rate becomes available only once $\vartheta\gtrsim\log(1/p)$.
\end{proposition}

Effective participation thus stays at the full-roster scale $K^2/M$ until the releases carry enough information to overcome the prior odds $1/p$, and moves toward the oracle scale $K$ beyond it; at fixed $p$ this crossover does not recede as $M$ grows, whereas the estimation error does (App.~C.9).

The next result separates $\Meff$ from nominal $M$ under arbitrary public sensitivity profiles.

\begin{proposition}[Lower bound under unequal sensitivity profiles]\label{prop:het-main}
Fix any public profile $\{N_m,U_m^{(\Lambda)}\in(0,N_m]\}_{m\in[M]}$, and let $N_{\max}=\max_mN_m$ and $B_{\rm tot}=\sum_mN_mU_m^{(\Lambda)}$. There is a realizable two-direction linear-MDP family, with client $m$ placing coverage $A_m(v^\star)=N_mU_m^{(\Lambda)}/N_{\max}$ on the target direction and the remainder on $d-2$ orthogonal directions, on which
\begin{equation}
 \Meff=\frac{B_{\rm tot}}{N_{\max}^2},
 \qquad \Mstar\ge\Meff,
 \label{eq:heterogeneous-match}
\end{equation}
and every protocol in $\Cclass$ incurs
$\Omega(\min\{H,H^{5/2}/\sqrt{\rhot\Meff}\})$. The declared radii dominate the constructed raw norms, so (R4) holds deterministically and the construction satisfies (R0); the pessimistic estimator attains the same $b$-channel order.
\end{proposition}

App.~C.8 proves the proposition. On its upper side, if (R3) holds and $\sqrt{\rhot\Meff}\gtrsim\max\{H^{3/2},\sqrt{Hd}\}$, then (R1)--(R2) hold and $\sum_h\mathcal B_h\lesssim dH^{5/2}/\sqrt{\rhot\Meff}$ up to logarithms, so when the statistical term is smaller the two rates agree in $\Meff$, $\rhot$ and $H$ up to a factor $1+d$. Since $\Meff=B_{\rm tot}/N_{\max}^2$ ranges from $\Theta(M)$ down to $\Theta(1)$ as the profile becomes unequal, the bound is a statement about effective participation rather than about roster size, and the simpler expression $\Mstar$ can overestimate it. In simulations whose radii do not track sample sizes, realized errors collapse against $\Meff$ (RMS $0.017$ where (R1) holds) rather than against $\Mstar$ ($0.033$) or $M$ ($0.125$) (App.~F.12).

\subsection{Local and Central Privacy}
The trust model changes the client-scaling even when the adjacency relation and privacy budget are fixed. Local releases produce aggregate $b$-noise proportional to $\sqrt{\sum_m(U_m^{(b)})^2}$. A trusted curator can first form the clean clipped aggregate and calibrate one Gaussian release to $\max_mU_m^{(b)}$. On the homogeneous two-feature family, the resulting privacy terms are $\Otil(H^{5/2}/\sqrt{\rhot M})$ for Gaussian local releases and $\Otil(H^{5/2}/(\sqrt{\rhot}\,M))$ for a trusted curator. With the local lower bound and the central comparator in App.~B.8, this is a factor-$\sqrt M$ separation in the privacy contribution, and in total suboptimality in the privacy-dominated regime.

\subsection{Higher-Rank Occupancy}
\begin{proposition}[Higher-rank scaling on the isotropic family]\label{prop:dim}
On the isotropic family in App.~D.1--D.4, where the public radii specialize to $U^{(\Lambda)}_m\asymp N_m/\sqrt r$, one has $\Meff=\Theta(M/r^{3/2})$. Under Theorem~\ref{thm:upper}'s conditions
and with lower-order sampling error, the privacy risk satisfies
\begin{equation}
\begin{aligned}
 R_{\rho}&:=\frac{H^{5/2}}{\sqrt{\rhot\Meff}},\\
 \Omtil\!\left(\min\{H,R_{\rho} r^{1/2}\}\right)
 &\le\mathfrak R_{\rm priv}
 \le\Otil\!\left(\min\{H,R_{\rho} r^{3/4}\}\right),
\end{aligned}
  \label{eq:prop-dim-rate}
\end{equation}
\end{proposition}

Both sides use the same $\Meff$. We conjecture that the lower exponent $r^{1/2}$ is tight: the extra $r^{1/4}$ comes from the plug-in covariance-noise term (App.~D.4), which the lower-bound family cannot detect because its $\Lambda$-releases do not depend on the hypothesis. App.~D.1--D.6 gives the
construction, regimes, and proof.

\section{Proof Overview}
\label{sec:sketches}

Privacy follows from per-release Gaussian zCDP and adaptive composition across the $2H$ releases (App.~A). For the lower bound, a two-feature family makes the covariance releases hypothesis-independent, while the $b$-channel divergence scales as $\KL_h=\Theta(\Delta^2\rhot\Meff/H^3)$; Le Cam and an $H$-bit Assouad argument then give Theorem~\ref{thm:lower} (App.~C). For the upper bound, on $\mathcal E_{\rm good}$ the projected ridge estimator satisfies
\begin{equation}
\begin{aligned}
 \wh w_h-w_h^V={}&M_h\xi_h+M_hE_{b,h}
 -M_hE_{\Lambda,h}w_h^V\\
 &-\lambda M_hw_h^V-(I-\wh P_h)w_h^V.
\end{aligned}
 \label{eq:exact-ledger-main}
\end{equation}
On $\mathcal E_{\rm good}$, each term is controlled by a component of the bonus in \eqref{eq:priv-bonus-main}, giving the uniform bound
\begin{equation}
 \bigl|\langle\phi(s,a),\wh w_h-w_h^V\rangle\bigr|
 \le \Gamma_h(s,a),\qquad \forall(h,s,a).
 \label{eq:uniform-pessimism-main}
\end{equation}
It holds uniformly, not only under $\pi^\star$, so model errors cannot make unsupported actions optimistic. PEVI pessimism then yields $\SubOpt(\wh\pi)\le2\sum_h\E_{\pi^\star}[\Gamma_h]$; averaging under the optimal occupancy converts the local-noise term into $\mathcal P_{\rm priv}$ through $\Meffh$, while covariance and subspace errors contribute $\sum_h\mathcal B_h$ (App.~B).

\section{Conclusion}\label{sec:conclusion}

Local privacy both corrupts estimation and obscures which clients are
useful. The measure $\Meff$ captures the first as a target-aware
signal-to-noise quantity, while $\Meff^{\rm unk}$ captures the second,
interpolating between $K^2/M$ and $K$ as relevance becomes identifiable.
Both depend on the optimal occupancy and therefore define design targets
rather than an implemented weighting. The local-versus-central separation
has the same origin: local noise is added before aggregation. Within the
stated release class, the two-feature rates establish necessity and
achievability of the $1/\sqrt{\rhot\Meff}$ dependence, and the higher-rank construction shows that the same measure remains informative while covariance estimation adds dimension-dependent cost. The limit does not hinge on isotropy: protecting each client's whole sensitivity ball forces any publicly fixed Gaussian covariance to dominate the isotropic calibration, so the lower-bound divergences can only shrink; shuffling at fixed local noise is post-processing, and only a trusted shuffler that amplifies to a central guarantee changes the trust model. Correlated multi-client randomizers remain open. What counts in a locally
private federation is not how many clients release data, but how much
target-relevant coverage survives their local noise.

\bibliography{refs}

\clearpage
\appendix
\setcounter{theorem}{0}\renewcommand{\thetheorem}{S\arabic{theorem}}
\setcounter{equation}{0}\renewcommand{\theequation}{S\arabic{equation}}
\setcounter{figure}{0}\renewcommand{\thefigure}{S\arabic{figure}}
\setcounter{table}{0}\renewcommand{\thetable}{S\arabic{table}}
\renewcommand{\thealgorithm}{S\arabic{algorithm}}

\section*{Appendix Overview}
\noindent Contents:
\begin{itemize}
\item[\textbf{A}] Client-level local differential privacy of the release: Gaussian calibration, adaptive composition over the backward sweep, and the exact zCDP conversion.
\item[\textbf{B}] The upper bound: statistical error, the $b$-channel privacy term, covariance perturbation, subspace recovery, the ridge scale, and the privacy-dominated regime.
\item[\textbf{C}] The lower bound: a single-step two-point reduction and an $H$-bit Assouad argument, then known relevant clients, rank-one reductions of $\Meff(\mathcal C)$, unequal sensitivity profiles, and unknown relevance, the last valid against arbitrary selection and reweighting.
\item[\textbf{D}] Dimension-dependent bounds and realizability of the isotropic-$P$ family.
\item[\textbf{E}] Off-block bias, and why the released covariance can be projected by post-processing.
\item[\textbf{F}] Settings, diagnostics, and reproducibility details for the numerical experiments.
\end{itemize}
Numbering of theorem-like environments, equations, figures, and tables is prefixed with ``S''; un-prefixed numbers refer to the main text.

\paragraph{Inverse and transcript conventions.} For a possibly singular clean covariance $\bLam_h$, $\bLam_h^\dagger$ is the Moore--Penrose inverse and $\bLam_h^{\dagger2}:=(\bLam_h^\dagger)^2$. Every unregularized $\bLam_h^{-1}$ or $\bLam_h^{-2}$ below acts only on the feature subspace specified by (R0) and is zero on its orthogonal complement. The algorithm uses the regularized projected inverse $M_h$ in \eqref{eq:Mh}. The transcript has a fixed public roster and identical labeled slots in adjacent worlds. An absent data block is mapped to zero clipped statistics plus the same Gaussian randomizer. Revealing a changing participation set is outside the privacy theorem.

\begin{table*}[t]
\centering
\small
\begin{tabular}{@{}l >{\raggedright\arraybackslash}p{0.30\textwidth} @{\qquad} l >{\raggedright\arraybackslash}p{0.30\textwidth}@{}}
\toprule
Symbol & Meaning & Symbol & Meaning\\
\midrule
$M$, $[M]$ & public roster & $\Lambda_{h,m}$, $b_{h,m}$ & raw step-$h$ covariance and target statistic of client $m$\\
$N_m$, $N_{\rm tot}$ & trajectories of client $m$; total & $\bLam_h$, $\bar b_h$ & clean aggregates over clients\\
$U_m^{(\Lambda)}$, $U_m^{(b)}$ & public radii, $U_m^{(b)}=2H\sqrt{N_mU_m^{(\Lambda)}}$ & $\wt\Lambda_{h,m}$, $\wt b_{h,m}$ & Gaussian local releases\\
$\rhot$, $\eps$, $\delta$ & per-client zCDP budget and its $(\varepsilon,\delta)$ form & $\Cclass$ & Gaussian local release class\\
$\Sigma_h^\star$, $v_h^\star$ & optimal-policy feature occupancy; its direction if rank one & $\bar\Sigma_h$, $C^\star$ & behavior-mixture covariance; matrix concentrability\\
$a_{h,m}(v)$, $A_h(v)$ & coverage along $v$ of client $m$; of all clients & $\Meffh(\mathcal C)$ & effective participation \eqref{eq:Meff}\\
$\Mstarh$ & aligned coverage proxy \eqref{eq:Mstar} & $\Meff^{\rm unk}$, $\nu_m$, $R$ & posterior-weighted participation; posterior relevance; $\E\sum_m\nu_m^2$\\
$K$, $p$, $\mathcal C_{\rm sig}$ & number, probability, and set of relevant clients & $\vartheta$ & per-client identification divergence\\
$r_{\rm alg}$, $\wh U_h$, $\wh P_h$ & public retained rank; retained eigenvectors; projector & $M_h$ & floored projected inverse \eqref{eq:Mh-main}\\
$\tau_{\Lambda,h}$, $\tau_{b,h}$ & public noise envelopes & $\Gamma^{\rm stat}_h$, $\Gamma^{(b)}_h$, $\Gamma^{\rm model}_h$ & bonus components \eqref{eq:priv-bonus-main}\\
$\kappa_h$, $\Delta_h$ & retained condition number; boundary eigengap & $\mathcal B_h$, $\mathcal P_{\rm priv}$ & model envelope \eqref{eq:bias-ledger-main}; privacy term \eqref{eq:stepwise-privacy-main}\\
$W_h$ & Bellman-parameter envelope $(H-h+1)\sqrt d$ & $\mathcal E_{\rm nc}$, $\mathcal E_{\rm good}$ & no-clipping event; good event\\
\bottomrule
\end{tabular}

\smallskip
Notation used throughout the paper and the appendices.
\end{table*}


\section{Privacy Guarantee}\label{sec:apxA}

Notation: $\Lambda_{h,m}$ and $b_{h,m}$ denote the raw statistics; $C^{\Lambda}_{h,m}:=\operatorname{clip}_F(\Lambda_{h,m};U_m^{(\Lambda)})$ and $C^{b}_{h,m}:=\operatorname{clip}_2(b_{h,m};U_m^{(b)})$ denote their clipped versions. Also $\bLam_h = \sum_m\Lambda_{h,m}$ (raw clean aggregate), $E_{\Lambda,h} = \sum_m E_{h,m}$ (aggregate DP noise), $\Meffh=[\mathrm{tr}(\bLam_h^{\dagger2}\Sigma_h^\star)\sum_mN_mU_m^{(\Lambda)}]^{-1}$ is effective participation using all clients, $\Mstarh=A_h(v_h^\star)^2/\sum_m(U_m^{(\Lambda)})^2$ is its aligned coverage proxy, and $\cdelta=\sqrt{2\log(1/\delta)}$. We suppress $h$ only on families that are identical across steps.

\begin{definition*}[Gaussian local release class $\Cclass$]
For every public roster slot $(m,h)$, $\Cclass$ releases the Frobenius-clipped $\Lambda_{h,m}$ plus an isotropic Gaussian in the orthonormal coordinates of $\mathrm{Sym}_d$, and the $\ell_2$-clipped $b_{h,m}$ plus an isotropic vector Gaussian. The allocation is fixed to $\rho_{b,h}=\rho_{\Lambda,h}=\rhot/(2H)$ before the transcript; all noises are independent across clients, channels, and steps. Arbitrary randomized post-processing is allowed. Anisotropic covariance, cross-client correlation, data-dependent budget allocation or clipping radius, and non-Gaussian randomizers are excluded. The server may observe the full labeled transcript; secure aggregation is a permitted post-processing.
\end{definition*}

\subsection{Per-Release zCDP}\label{sec:apxA1}
We use four facts from the zCDP toolkit \citep{BunSteinke2016}: Gaussian mechanism (their Prop.~1.6, with the scalar Gaussian R\'enyi divergence calculation in their Lemma~2.4), adaptive composition (Lemma~\ref{lem:adaptive-zcdp} below; their Lemma~2.3), post-processing closure (their Lemma~1.8), and $\rho\to(\varepsilon,\delta)$ conversion (Lemma~\ref{lem:zcdp-conversion}; their Prop.~1.3).

\smallskip
\noindent\emph{Vector Gaussian release ($b$-channel).} The actual release is $\wt b_{h,m} = C^b_{h,m} + e_{h,m}$ with $e_{h,m}\sim\mathcal N(0,\sigma_{b,m}^{2} I_d)$. Under the paper's add/remove-to-empty adjacency, $C^b_{h,m}(\varnothing)=0$ and $\|C^b_{h,m}(\mathcal D_m)\|_2\le U_m^{(b)}$, so its sensitivity is at most $U_m^{(b)}=2H\sqrt{N_mU_m^{(\Lambda)}}$ regardless of whether the raw statistic is clipped. Therefore Prop.~1.6 gives
\begin{equation}
  \rho_{b,h}\text{-zCDP},\quad \rho_{b,h} = \frac{(U_m^{(b)})^{2}}{2\sigma_{b,m}^{2}}.\label{eq:rho-b}
\end{equation}
\smallskip
\noindent\emph{Symmetrized Gaussian release ($\Lambda$-channel).} The actual $\Lambda$-release uses an Analyze-Gauss--style symmetric Gaussian \citep{DworkTTZ2014}: $\wt\Lambda_{h,m} = C^\Lambda_{h,m} + E_{h,m}$ with entrywise off-diagonal variance $(E_{h,m})_{ij} = (E_{h,m})_{ji}\sim\mathcal N(0,\sigma_{\mathrm{off}}^{2})$ for $i<j$, and diagonal $(E_{h,m})_{ii}\sim\mathcal N(0,2\sigma_{\mathrm{off}}^{2})$ (the GOE normalization). Under add/remove-to-empty adjacency, $C^\Lambda_{h,m}(\varnothing)=0$ and $\|C^\Lambda_{h,m}(\mathcal D_m)\|_F\le U_m^{(\Lambda)}$. Bun--Steinke Prop.~1.6 is stated for scalar/vector Gaussians; we reduce the clipped symmetric-matrix release to a vector Gaussian explicitly.

\smallskip
\noindent\emph{Reduction to a vector Gaussian.} The space $\mathrm{Sym}_d(\R)$ of $d\times d$ real symmetric matrices is a real Hilbert space of dimension $D := d(d{+}1)/2$ under the Frobenius inner product
\begin{equation}
  \langle A, B\rangle_F \;=\; \sum_{i,j}A_{ij}B_{ij} \;=\; \sum_{i}A_{ii}B_{ii} \;+\; 2\sum_{i<j}A_{ij}B_{ij}.
\end{equation}
An \emph{orthonormal} basis of $\mathrm{Sym}_d(\R)$ for this inner product is
\begin{equation}
  D_i := E_{ii}\ (i=1,\ldots,d),\quad O_{ij} := \tfrac{1}{\sqrt 2}(E_{ij}+E_{ji})\ (i<j),
\end{equation}
where $E_{ij}$ are the standard matrix units. The diagonal basis vectors are \emph{not} scaled by $1/\sqrt 2$ because $\|D_i\|_F^{2} = (D_i)_{ii}^{2} = 1$ already; the off-diagonal $1/\sqrt 2$ is the standard symmetric-matrix-unit normalization $\|O_{ij}\|_F^{2} = 2\cdot(1/\sqrt 2)^{2} = 1$.

\noindent\emph{Coordinates of the GOE noise in this basis.}
\begin{align}
  \langle E_{h,m}, D_i\rangle_F &= (E_{h,m})_{ii},\qquad \mathrm{Var} = 2\sigma_{\mathrm{off}}^{2},\\
  \langle E_{h,m}, O_{ij}\rangle_F &= \tfrac{1}{\sqrt 2}\bigl((E_{h,m})_{ij}+(E_{h,m})_{ji}\bigr)\\
  &= \sqrt 2\,(E_{h,m})_{ij}, \quad \mathrm{Var} = 2\sigma_{\mathrm{off}}^{2}.
\end{align}
(the last step uses $(E_{h,m})_{ji} = (E_{h,m})_{ij}$ by symmetry). Therefore \emph{all $D$ coordinates of $\mathrm{vec}(E_{h,m})$ are i.i.d.\ $\mathcal N(0,\,2\sigma_{\mathrm{off}}^{2})$}: $\mathrm{vec}(E_{h,m})\sim\mathcal N(0,\,2\sigma_{\mathrm{off}}^{2}\,I_D)$, exactly isotropic, and the vec map is an isometry $\|A\|_F = \|\mathrm{vec}(A)\|_2$.

\smallskip
\noindent\emph{Calibration convention.} We let $\sigma_{\Lambda,m}^{2}$ denote the variance of each coordinate of $\mathrm{vec}(E_{h,m})$. This is also the diagonal entry variance of $E_{h,m}$, so $\sigma_{\Lambda,m}^{2} = 2\sigma_{\mathrm{off}}^{2}$. Applying Bun--Steinke Prop.~1.6 to the $D$ dimensional vector release $\mathrm{vec}(\wt\Lambda_{h,m}) = \mathrm{vec}(C^\Lambda_{h,m}) + \mathrm{vec}(E_{h,m})$, whose sensitivity is at most $\|C^\Lambda_{h,m}\|_F\le U_m^{(\Lambda)}$, gives
\begin{equation}
  \rho_{\Lambda,h}\text{-zCDP},\qquad \rho_{\Lambda,h} \;=\; \frac{(U_m^{(\Lambda)})^{2}}{2\,\sigma_{\Lambda,m}^{2}}.\label{eq:rho-lambda}
\end{equation}
The factor of $2$ relative to $\sigma_{\mathrm{off}}^{2}$ follows from the coordinate convention above. The sensitivities are public and independent of the data.

\smallskip
\noindent\emph{Relation to Appendices~\ref{sec:apxB4} and~\ref{sec:apxB5}.} The operator norm bounds there use $\sigma=\sigma_{\mathrm{off}}$, the off-diagonal entry standard deviation. Since $\sigma_{\Lambda,m}^{2}=2\sigma_{\mathrm{off}}^{2}$, they become $\|E_\Lambda\|_{\mathrm{op}}\le(c_1/\sqrt2)\sigma_{\Lambda,m}\sqrt d$. We absorb the fixed $\sqrt2$ factor into $c_{\rm G}$ in \eqref{eq:tau-lambda}.

\subsection{Adaptive Composition of the Broadcast}\label{sec:apxA2}
The backward sweep makes the step-$h$ $b$-target $r_h + \wh V_{h+1}(s_{h+1})$ a function of releases at episode steps $> h$ (including client $m$'s own). Let $\mathcal F_{>h}$ denote the $\sigma$-algebra generated by the transcript at later steps; the step-$h$ release $\wt b_{h,m}$ is measurable with respect to $\mathcal F_{>h}\vee\sigma(D_m)$.

\begin{lemma}[Adaptive zCDP composition]\label{lem:adaptive-zcdp}
Let $M_1,\ldots,M_T$ be a sequence of mechanisms where, conditional on every realization of $M_1,\ldots,M_{i-1}$, $M_i$ is $\rho_i$-zCDP w.r.t.\ the raw dataset. Then the joint mechanism $(M_1,\ldots,M_T)$ is $\bigl(\sum_{i=1}^{T}\rho_i\bigr)$-zCDP.
\end{lemma}

This is \citet[Lemma~2.3]{BunSteinke2016}. Two specializations of \eqref{eq:Ub} are used later: if a rank-one covariance attains the clipping radius then $U_m^{(\Lambda)}=N_m$ and $U_m^{(b)}=2HU_m^{(\Lambda)}$, which need not hold for every low-rank covariance, whereas the isotropic-$P$ family of Appendix~\ref{sec:apxD} gives $U_m^{(\Lambda)}\asymp N_m/\sqrt r$ and $U_m^{(b)}\asymp 2HN_m/r^{1/4}$. We use fixed-roster add/remove adjacency: $\mathcal D_m$ is replaced by the empty block while its message slots remain present and apply the same randomizer to zero statistics. This protects data presence, not observable participation outside the transcript.

\begin{lemma}[Inactivity of $b$ clipping]\label{lem:cs-b}
Fix client $m$ and step $h$. If the raw covariance satisfies $\|\Lambda_{h,m}\|_F\le U_m^{(\Lambda)}$, then, uniformly over every adaptive broadcast with $\|\wh V_{h+1}\|_\infty\le H$, with $|y_i| := |r_i + \wh V_{h+1}(s_i^{+})|\le H+1\le 2H$,
\begin{align}
  \|b_{h,m}\|_2 \;=\;& \bigl\|\textstyle\sum_{i\in\mathcal D_m}y_i\phi_i\bigr\|_2 \\
  \;\le\;& \sqrt{(2H)^{2} N_m \cdot\|\Lambda_{h,m}\|_{\mathrm{op}}} \\
  \;\le\;& 2H\sqrt{N_m\,U_m^{(\Lambda)}} \;=\; U_m^{(b)},
\end{align}
where, writing $\Phi$ for the matrix with rows $\phi_i^\top$, the first inequality is $\|\sum_i y_i\phi_i\|_2=\|\Phi^{\top}y\|_2\le\|y\|_2\,\|\Phi\|_{\mathrm{op}}=\|y\|_2\,\|\Lambda_{h,m}\|_{\mathrm{op}}^{1/2}$ with $\|y\|_2^2\le(2H)^2N_m$, and the second uses $\|\Lambda_{h,m}\|_{\mathrm{op}}\le\|\Lambda_{h,m}\|_{F}\le U_m^{(\Lambda)}$. Consequently, on $\mathcal E_{\rm nc}$ defined in main-text \S\ref{sec:setup}, both $C^\Lambda_{h,m}=\Lambda_{h,m}$ and $C^b_{h,m}=b_{h,m}$ for every client, step, and realization of the backward broadcast.
\end{lemma}

\begin{proposition}[Per-client zCDP via adaptive composition of the backward sweep]\label{prop:adaptive-perclient}
Under fixed-roster client-level add/remove adjacency where $D,D'$ differ by replacing client $m$'s entire trajectory block by the empty block, the joint per-client release $(\wt\Lambda_{h,m}, \wt b_{h,m})_{h=1}^{H}$ produced by Algorithm~\ref{alg:pevi} is
\begin{equation}
  \rho^{\mathrm{total}}_m\text{-zCDP},\qquad \rho^{\mathrm{total}}_m = \sum_{h=1}^{H}\bigl(\rho_{\Lambda,h} + \rho_{b,h}\bigr),
\end{equation}
with $\rho_{\bullet,h} = (U_m^{(\bullet)})^{2}/(2\sigma_{\bullet,m}^{2})$ per release.
\end{proposition}

\begin{proof}
Process the $2H$ releases in the backward order $\wt\Lambda_H, \wt b_H, \wt\Lambda_{H-1}, \wt b_{H-1}, \ldots, \wt\Lambda_1, \wt b_1$. We verify the conditional-zCDP hypothesis of Lemma~\ref{lem:adaptive-zcdp} for each release given all prior outputs.

\emph{$\Lambda$-channel releases (non-adaptive).} The raw statistic $\Lambda_{h,m}(\mathcal D_m) = \sum_i\phi_i\phi_i^{\top}$ does not depend on the transcript, so $\wt\Lambda_{h,m}=C^\Lambda_{h,m}+E_{h,m}$ is a non-adaptive Gaussian mechanism on client $m$'s step-$h$ block. Under add/remove adjacency its clipped mean changes from $C^\Lambda_{h,m}(\mathcal D_m)$ to $C^\Lambda_{h,m}(\varnothing)=0$, a Frobenius change at most $U_m^{(\Lambda)}$ by definition of clipping. By Appendix~\ref{sec:apxA1}, $\wt\Lambda_{h,m}$ is $\rho_{\Lambda,h}$-zCDP unconditionally, hence conditional on every realization of earlier outputs. This argument does not assume $C^\Lambda_{h,m}=\Lambda_{h,m}$.

\emph{$b$-channel releases (adaptive but uniformly bounded after clipping).} The step-$h$ $b$-target is $r_i + \wh V_{h+1}(s_i^{+})$, where $\wh V_{h+1}$ is a deterministic function of the prior transcript $\mathcal F_{>h} := \sigma(\wt\Lambda_{h'}, \wt b_{h'} : h'>h)$. Fix any realization of $\mathcal F_{>h}$; this freezes a particular function $\wh V_{h+1}\in[-H,H]^{|\mathcal S|}$. Conditional on this realization, $\wt b_{h,m}=C^b_{h,m}+e_{h,m}$ is a non-adaptive Gaussian mechanism on $\mathcal D_m$'s step-$h$ block. Its clipped mean changes from $C^b_{h,m}(\mathcal D_m)$ to $C^b_{h,m}(\varnothing)=0$, an $\ell_2$ change at most $U_m^{(b)}$ for every raw $b_{h,m}$ and every frozen broadcast. By Appendix~\ref{sec:apxA1}, $\wt b_{h,m}\mid\mathcal F_{>h}$ is $\rho_{b,h}$-zCDP, satisfying the adaptive hypothesis of Lemma~\ref{lem:adaptive-zcdp}. Lemma~\ref{lem:cs-b} is needed only for utility, to certify that this clipping is inactive on $\mathcal E_{\rm nc}$; privacy does not require that event.

\emph{Cross-step state reuse.} The next-state $s_{h+1}$ appears both in the step-$h$ target $(r_h + \wh V_{h+1}(s_{h+1}))$ and in the step-$(h{+}1)$ block. This does not break the per-step bound: under add/remove adjacency, removing $\mathcal D_m$ changes the step-$h$ conditional release by exactly $b_{h,m}(\mathcal D_m)$ (bounded by $U_m^{(b)}$ as above) and the step-$(h{+}1)$ release by its own block (bounded by $U_m^{(b)}$); each step's conditional sensitivity is bounded separately. That $\mathcal F_{>h}$ itself depends on $\mathcal D_m$ through later blocks is precisely what adaptive composition handles (each mechanism is conditioned on the realized earlier outputs, not on adversary's knowledge of $\mathcal D_m$).

\emph{Composition.} Lemma~\ref{lem:adaptive-zcdp} applied to the $2H$ conditional releases in backward order sums the $\rho$'s, yielding $\rho^{\mathrm{total}}_m = \sum_h(\rho_{\Lambda,h} + \rho_{b,h})$.
\end{proof}

The $(\eps,\delta)$-DP conclusion follows by Lemma~\ref{lem:zcdp-conversion} (Prop.~1.3 of \citealt{BunSteinke2016}).

\smallskip
\noindent\textbf{Adaptive release versus server computation.} The broadcast $\wh V$ enters a target computed from raw data, so adaptive composition accounts for it. The projected solve $\Pi_{\wh P}\wt\Lambda^{-1}\wt b$ acts only on released messages and is post-processing \citep[Lemma~1.8]{BunSteinke2016}. It uses no additional privacy budget.

\subsection{Privacy Conversion and Calibration}\label{sec:apxA3}
We use the quadratic conversion below.

\begin{lemma}[zCDP-to-$(\varepsilon,\delta)$ conversion]\label{lem:zcdp-conversion}
\citep[Prop.~1.3]{BunSteinke2016} If $M$ is $\rho$-zCDP, then for every $\delta\in(0,1)$, $M$ is $(\varepsilon,\delta)$-DP with $\varepsilon = \rho + 2\sqrt{\rho\log(1/\delta)}$. Solving this equality for a target $(\eps,\delta)$ gives
\begin{equation}
\begin{aligned}
 \rhot
 &=\left(\sqrt{\log(1/\delta)+\eps}
          -\sqrt{\log(1/\delta)}\right)^2,\\
 \frac1{\sqrt{\rhot}}
 &=\frac{\sqrt{\log(1/\delta)+\eps}
          +\sqrt{\log(1/\delta)}}{\eps}.
\end{aligned}
\label{eq:exact-rho-supp}
\end{equation}
All theorem and proof rates use $1/\sqrt{\rhot}$. Only when
$0<\eps\le\log(1/\delta)$ do we use the optional corollary
$1/\sqrt{\rhot}=\Theta(\sqrt{\log(1/\delta)}/\eps)
=\Theta(\cdelta/\eps)$, where $\cdelta:=\sqrt{2\log(1/\delta)}$.
For $\eps\gg\log(1/\delta)$, the exact scale is instead
$\Theta(1/\sqrt\eps)$, so a global $1/\eps$ statement is invalid.
\end{lemma}

The mechanism class fixes the balanced allocation
\begin{equation}
  \rho_{b,h}=\rho_{\Lambda,h}=\frac{\rhot}{2H}.
\end{equation}
Substituting these values into the Gaussian calibration
\begin{equation}
  \sigma_{\bullet,m}^{2}
  =
  \frac{(U_m^{(\bullet)})^{2}}{2\rho_{\bullet,h}}
\end{equation}
gives the coordinate variance used throughout the paper:
\begin{equation}
  \sigma_{\bullet,m}^{2}
  =\frac{H(U_m^{(\bullet)})^{2}}{\rhot},
  \qquad \bullet\in\{b,\Lambda\}.
  \label{eq:calibration}
\end{equation}

\subsection{Client-Level Privacy}\label{sec:apxA4}
The fixed-roster transcript is the product of $M$ independent mechanisms on disjoint blocks, including a same-format randomizer for an empty block. Hence it is $(\eps,\delta)$-DP with respect to any one client block. Aggregation, secure aggregation, subspace estimation, and PEVI are post-processing. A network trace that reveals physical absence is not a function of the protected transcript. All upper and lower bounds below use the balanced allocation in \eqref{eq:calibration}. \hfill $\square$

\smallskip

\section{Proof of the Upper Bound}\label{sec:apxB}

\begin{algorithm}[t]
\caption{Projected PEVI witness used in the achievability proof. All operations after the local releases are post-processing.}
\label{alg:pevi}
\begin{algorithmic}[1]
\STATE \textbf{Input:} $\{\wt\Lambda_h\}_{h=1}^{H}$, local $b$-release interface, $1\le r_{\rm alg}\le d$, $\lambda>0$, $\rhot$, public envelopes $\{\tau_{\Lambda,h},W_h\}_{h=1}^H$, and a fixed policy $\pi^{\rm safe}$.
\STATE Initialize $\wh V_{H+1}\equiv0$.
\FOR{$h=H,H-1,\ldots,1$}
\STATE $\wh U_h\leftarrow$ top-$r_{\rm alg}$ eigenvectors of $\wt\Lambda_h$ under a fixed deterministic tie rule; set $G_h\leftarrow\wh U_h^\top\wt\Lambda_h\wh U_h+\lambda I$.
\STATE Set $M_h\leftarrow\wh U_h\operatorname{Inv}_{+}(G_h)\wh U_h^\top$ by \eqref{eq:Mh}. If $G_h\not\succeq(\lambda/2)I$, complete unused fixed-format release slots with fixed safe broadcasts, \textbf{return} $\pi^{\rm safe}$, and stop.
\STATE Broadcast $\wh V_{h+1}$ and aggregate the resulting step-$h$ local target releases into $\wt b_h$.
\STATE Set $\wh w_h\leftarrow M_h\wt b_h$.
\STATE Form $\Gamma_h^{\rm stat}$, $\Gamma_h^{(b)}$, and $\Gamma_h^{\rm model}$ by main-text Eq.~\eqref{eq:priv-bonus-main}; set $\Gamma_h=\Gamma_h^{\rm stat}+\Gamma_h^{(b)}+\Gamma_h^{\rm model}$.
\STATE $z_h(s,a)\leftarrow\langle\phi(s,a),\wh w_h\rangle-\Gamma_h(s,a)$.
\STATE $\wh Q_h(s,a)\leftarrow[z_h(s,a)]_{[-(H-h+1),\,H-h+1]}$.
\STATE $\wh V_h(s)\leftarrow\max_a\wh Q_h(s,a)$.
\ENDFOR
\STATE \textbf{Output:} $\wh\pi_h(s)\in\arg\max_a\wh Q_h(s,a)$ under the fixed action tie rule.
\end{algorithmic}
\end{algorithm}

\paragraph{Setup.} Algorithm~\ref{alg:pevi} gives the full pseudocode for the witness summarized in the main text. It first aggregates the locally privatized sufficient statistics,
\[
  \{\wt\Lambda_h,\wt b_h\}_{h=1}^{H},
\]
then estimates $\wh P_h$ as the top-$r_{\text{alg}}$ eigenspace of $\wt\Lambda_h$ by post-processing. Fix a deterministic eigenbasis tie rule and define, for every symmetric $G$,
\begin{equation}
 \operatorname{Inv}_{+}(G):=
 \begin{cases}
   G^{-1},&G\succeq(\lambda/2)I,\\
   0,&\text{otherwise}.
 \end{cases}
 \label{eq:safe-inverse}
\end{equation}
The projected solve is
\[
  \wh w_h = M_h\,\wt b_h,
\]
where the \emph{regularized projected inverse} used by the algorithm is
\begin{equation}
\begin{aligned}
  G_h&:=\wh U_h^{\top}\wt\Lambda_h\wh U_h+\lambda I_{r_{\rm alg}},\\
  M_h&:=\wh U_h\operatorname{Inv}_{+}(G_h)\wh U_h^{\top}.
\end{aligned}
\label{eq:Mh}
\end{equation}
Thus $M_h\succeq0$ and $\|x\|_{M_h}:=\sqrt{x^\top M_hx}$ are defined for every symmetric release. A failed gate returns the fixed, data-independent $\pi^{\rm safe}$ before an inverse, quadratic norm, or data-dependent $b$-target at that step is evaluated; fixed safe broadcasts may complete the unused labeled slots so the privacy transcript retains the $2H$-release format. On the passing branch, \eqref{eq:Mh} is the usual projected inverse. The bridge to the clean pseudoinverse is asserted only on Theorem~\ref{thm:upper}'s good event and carries the retained condition number $\kappa_h$ (Lemma~\ref{lem:clean-noisy-bridge}).
PEVI uses the full server-computable bonus
\[
  \Gamma_h = \Gamma_h^{\mathrm{stat}}+\Gamma_h^{(b)}
  +\Gamma_h^{\mathrm{model}},
\]
where $\Gamma_h^{\rm model}$ contains covariance-noise, ridge, and estimated-subspace components.  Throughout the analysis, the clean aggregate $\bLam_h$ is used only to track scale; the implementable algorithm uses $M_h$, $\wh P_h$, and public envelopes everywhere.  The bridge from $\bLam_h$ to $M_h$ is stated explicitly in Appendix~\ref{sec:apxB2}.

\smallskip
\noindent\textbf{No-clipping scope of utility.} From this point through the end of Appendix~\ref{sec:apxB}, utility is analyzed on the event $\mathcal E_{\rm nc}$ defined in main-text \S\ref{sec:setup}. Lemma~\ref{lem:cs-b} then makes both clientwise clipping maps the identity, uniformly over the adaptive backward sweep, and therefore
\begin{equation}
 \wt\Lambda_h=\bLam_h+E_{\Lambda,h},
 \qquad
 \wt b_h=\bar b_h+E_{b,h}.
 \label{eq:release-identities-noclip}
\end{equation}
Every clean/released identity and every Weyl or Davis--Kahan comparison in Appendix~\ref{sec:apxB} is restricted to this event. The privacy proof in Appendix~\ref{sec:apxA} is not: it uses the clipped means directly. If $\Pr(\mathcal E_{\rm nc}^{c})\le\eta_{\rm clip}$, the final utility probability loses an additional $\eta_{\rm clip}$ by a union bound. Let $\mathcal E_{\rm an}$ collect the covariance-noise, sampling, and Gaussian-bonus events in Appendices~\ref{sec:apxB2}--\ref{sec:apxB6} under the proof's failure allocation, so $\Pr(\mathcal E_{\rm an}^c)\le\eta$, and define $\mathcal E_{\rm good}:=\mathcal E_{\rm nc}\cap\mathcal E_{\rm an}$.

\begin{lemma}[Totality of Algorithm~\ref{alg:pevi} and inactivity of the gate]\label{lem:algorithm-total}
For every collection of symmetric releases, Algorithm~\ref{alg:pevi} returns a policy and every quadratic norm it evaluates is induced by a positive semidefinite matrix. Moreover, on the covariance-noise event
\begin{equation}
 \mathcal E_{\Lambda}:=\bigcap_{h=1}^H
 \{\|E_{\Lambda,h}\|_{\rm op}\le\tau_{\Lambda,h}\},
 \label{eq:covariance-noise-event-total}
\end{equation}
condition (R1) implies $G_h\succeq(\lambda/2)I$ for every $h$. Hence the fallback is inactive on $\mathcal E_{\rm good}$ and introduces no failure probability beyond $\eta+\eta_{\rm clip}$.
\end{lemma}

\begin{proof}
The fixed tie rule selects $\wh U_h$ even at repeated eigenvalues. The map \eqref{eq:safe-inverse} is defined for every symmetric $G_h$; it is either the inverse of a positive definite matrix or zero, so $M_h\succeq0$. If the gate fails, the algorithm completes any remaining labeled release slots using fixed safe broadcasts and returns the already fixed policy $\pi^{\rm safe}$; otherwise every subsequent inverse and quadratic norm is defined. Completing and then ignoring those slots is post-processing-compatible and preserves the transcript convention of Appendix~\ref{sec:apxA}.

For the second claim, write the released covariance as $\wt\Lambda_h=C_h^\Lambda+E_{\Lambda,h}$, where $C_h^\Lambda$ is the sum of the Frobenius-clipped covariance blocks. Frobenius clipping only rescales each positive semidefinite block by a nonnegative scalar, so $C_h^\Lambda\succeq0$ whether or not clipping is active. On $\mathcal E_\Lambda$,
\begin{equation}
\begin{aligned}
 G_h
 &=\wh U_h^\top C_h^\Lambda\wh U_h
   +\wh U_h^\top E_{\Lambda,h}\wh U_h+\lambda I\\
 &\succeq(\lambda-\tau_{\Lambda,h})I
 \succeq(\lambda/2)I,
\end{aligned}
\end{equation}
where the last inequality is the lower side $2\tau_{\Lambda,h}\le\lambda$ of (R1). Since $\mathcal E_\Lambda\subseteq\mathcal E_{\rm an}$, the claim follows.
\end{proof}

\subsection{Pessimism and Estimation Error}\label{sec:apxB1}
On $\mathcal E_{\rm nc}\cap\mathcal E_{\Lambda}$, Lemma~\ref{lem:algorithm-total} puts the algorithm on its passing branch. Write the clean sample relation as $\bar b_h=\bLam_hw_h^V+\xi_h$ and use \eqref{eq:release-identities-noclip}. Since $\wh U_h$ is an eigenbasis of $\wt\Lambda_h$, $M_h\wt\Lambda_h=\wh P_h-\lambda M_h$, where $\wh P_h=\wh U_h\wh U_h^\top$. On this event, the projected ridge estimator obeys
\begin{equation}
\begin{aligned}
 \wh w_h-w_h^V={}&M_h\xi_h+M_hE_{b,h}-M_hE_{\Lambda,h}w_h^V\\
 &-\lambda M_hw_h^V-(I-\wh P_h)w_h^V.
\end{aligned}
\label{eq:error-decomp}
\end{equation}
The five terms are sampling error, $b$ noise, $\Lambda$ noise, ridge bias, and subspace error. Appendices~\ref{sec:apxB2}--\ref{sec:apxB6} bound them directly.

\begin{lemma}[Uniform Bellman bound implies policy performance]\label{lem:full-pessimism}
Suppose that, simultaneously for all $(s,a,h)$ produced in the backward sweep,
\begin{equation}
 \left|\phi(s,a)^\top\!\left(\wh w_h-w_h^{\wh V_{h+1}}\right)\right|
 \le \Gamma_h(s,a).
 \label{eq:uniform-bellman-certificate}
\end{equation}
Let Algorithm~\ref{alg:pevi} subtract this same $\Gamma_h$.  Then, with
\begin{equation}
 \delta_h(s,a):=({\mathbb B}_h\wh V_{h+1})(s,a)-\wh Q_h(s,a),
\end{equation}
one has pointwise $0\le\delta_h(s,a)\le2\Gamma_h(s,a)$, and
\begin{equation}
 V_1^\star-V_1^{\wh\pi}
 \le \sum_{h=1}^H\E_{\pi^\star}[\delta_h(s_h,a_h)]
 \le2\sum_{h=1}^H\E_{\pi^\star}[\Gamma_h(s_h,a_h)].
 \label{eq:pevi-performance-full}
\end{equation}
\end{lemma}

\begin{proof}
Write $T_h=({\mathbb B}_h\wh V_{h+1})(s,a)$ and
$z_h=\phi(s,a)^\top\wh w_h$.  Since $|r_h|\le1$ and
$\|\wh V_{h+1}\|_\infty\le H-h$, both $T_h$ and the clipping interval lie in
$[-(H-h+1),H-h+1]$.  From \eqref{eq:uniform-bellman-certificate},
$T_h-2\Gamma_h\le z_h-\Gamma_h\le T_h$; clipping therefore gives
$T_h-2\Gamma_h\le\wh Q_h\le T_h$, proving the pointwise claim.

Greediness gives $\wh V_h(s)=\wh Q_h(s,\wh\pi_h(s))$.  Hence
\begin{equation}
 V_h^{\wh\pi}-\wh V_h
 =P_h^{\wh\pi}(V_{h+1}^{\wh\pi}-\wh V_{h+1})
 +\delta_h(s,\wh\pi_h(s))\ge0
\end{equation}
by backward induction.  Also
$\wh V_h(s)\ge\wh Q_h(s,\pi_h^\star(s))$, so
\begin{equation}
 V_h^\star-\wh V_h
 \le P_h^{\pi^\star}(V_{h+1}^\star-\wh V_{h+1})
 +\delta_h(s,\pi_h^\star(s)).
\end{equation}
Unrolling under $\pi^\star$ and using
$V_1^{\wh\pi}\ge\wh V_1$ proves \eqref{eq:pevi-performance-full}.
\end{proof}

The remainder of Appendix~\ref{sec:apxB} proves \eqref{eq:uniform-bellman-certificate} for
the \emph{bonus actually computed by Algorithm~\ref{alg:pevi}}.  Conditions
on the $\pi^\star$ occupancy enter only later, when bounding the expectation
in \eqref{eq:pevi-performance-full}; they are never used to establish
pointwise validity or to exclude an off-support action.

\subsection{Validity of the $b$-Channel Bonus}\label{sec:apxB2}
We isolate the $b$-channel contribution. Conditional on $\bLam_h$, $E_b := \sum_m e_{h,m}\sim\mathcal N(0,\sigma_{\sum b}^{2} I_d)$ with $\sigma_{\sum b}^{2} = \sum_m\sigma_{b,m}^{2}$ is isotropic and independent of $\bLam_h$. Thus for fixed $\phi$,
\begin{equation}
  \phi^{\top}\bLam_h^{-1} E_b \;\sim\; \mathcal N\bigl(0,\,\sigma_{\sum b}^{2}\,\|\bLam_h^{-1}\phi\|^{2}\bigr).
\end{equation}
A standard $\eta$-net argument (covering the projected $r_{\text{alg}}$-dim image of $\bLam_h^{-1}$ to resolution $1/N_{\text{tot}}$, plus Lipschitz extension) gives:

\begin{proposition}[Clean $b$-channel comparison]\label{prop:bonus-b}
Let $\mathcal N_\eta$ be an $\eta$-net of $\{\bLam_h^{-1}\phi: \|\phi\|\le 1,\,\phi\in\mathrm{range}(\wh P)\}$ of size $|\mathcal N_\eta|\le(C/\eta)^{r_{\text{alg}}}$. On $\mathcal E_{\rm nc}$ and under the resolvent good event of Proposition~\ref{prop:good-event} below, with probability at least $1-\eta$, simultaneously for all $(s,a)$,
\begin{equation}
  \bigl|\phi(s,a)^{\top}\bLam_h^{-1}E_b\bigr|
  \le \Gamma_{h,\mathrm{clean}}^{(b)}(s,a),
\end{equation}
with
\begin{equation}
  \Gamma_{h,\mathrm{clean}}^{(b)}(s,a)
  := \sigma_{\sum b}\,\|\bLam_h^{-1}\phi(s,a)\|\,\sqrt{2 L},
\end{equation}
where $L := r_{\text{alg}}\log(C/\eta) + \log(2/\eta)$ is the union-bound log factor. The $\eta$-net construction, the union bound, and the off-net Lipschitz extension are carried out in full in Lemmas~\ref{lem:bonus-lip}--\ref{lem:bonus-offnet} below, which close the statement.
\end{proposition}

The scale is the $\bLam^{-2}$-norm $\|\bLam^{-1}\phi\| = \|\phi\|_{\bLam^{-2}}$, one extra inverse power compared to the self-normalized sampling norm $\|\phi\|_{\bLam^{-1}}$, because the DP noise is post-hoc isotropic and \emph{not} adapted to $\bLam$.

\smallskip
\noindent\emph{Extension from the net.} The following lemmas extend the Gaussian bound from an $\eta$ net to every state and action pair.

\begin{lemma}[Lipschitz of the bonus map]\label{lem:bonus-lip}
On $\mathcal E_{\rm nc}$ and the spectral-margin event $\|E_{\Lambda,h}\|_{\rm op}\le\tau_{\Lambda,h}\le\lambda_{r_{\rm alg}}(\bLam_h)/2$, the map $\phi\mapsto\|M_h\phi\|_2$ is $L_{\rm Lip}$-Lipschitz with
\begin{equation}
  L_{\mathrm{Lip}}\le\|M_h\|_{\mathrm{op}}\le 2/\lambda_{r_{\rm alg}}(\bLam_h).
\end{equation}
\end{lemma}
\emph{Proof.} The Lipschitz constant is $\|M_h\|_{\rm op}$. By Weyl, the $r_{\rm alg}$th eigenvalue of $\wt\Lambda_h$ is at least $\lambda_{r_{\rm alg}}(\bLam_h)-\tau_{\Lambda,h}\ge\lambda_{r_{\rm alg}}(\bLam_h)/2$; the positive ridge can only increase this denominator. $\square$

\begin{lemma}[Covering and union-bound assembly]\label{lem:bonus-cover}
Let $K_h := \{\Pi_{\wh P}\phi(s,a) : (s,a)\}$, the projected feature image (a subset of the unit ball in the $r_{\mathrm{alg}}$-dim range of $\wh P$). For every $\eta>0$ there exists an $\eta$-net $\mathcal N_\eta\subset K_h$ with $|\mathcal N_\eta|\le(3/\eta)^{r_{\mathrm{alg}}}$. Apply Gaussian tails and union over $\mathcal N_\eta$: with probability at least $1-\eta_0$, simultaneously for all $\psi\in\mathcal N_\eta$,
\begin{equation}\begin{aligned}
  |\psi^{\top}\bLam_h^{-1}E_b| &\;\le\; \sigma_{\sum b}\,\|\bLam_h^{-1}\psi\|\cdot\sqrt{2L}, \\
  L &:= \log(|\mathcal N_\eta|/\eta_0) \le r_{\mathrm{alg}}\log(3/\eta)+\log(1/\eta_0).
\end{aligned}\end{equation}
\end{lemma}

\begin{lemma}[Off-net extension via Lipschitz]\label{lem:bonus-offnet}
For arbitrary $\phi\in K_h$ pick $\psi\in\mathcal N_\eta$ with $\|\phi-\psi\|\le\eta$. Then
\begin{equation}
\begin{aligned}
  |\phi^{\top}\bLam_h^{-1}E_b - \psi^{\top}\bLam_h^{-1}E_b| &\;\le\; \|\bLam_h^{-1}E_b\|\cdot\eta\\
  &\;\le\; \|\bLam_h^{-1}\|_{\mathrm{op}}\|E_b\|_{2}\cdot\eta.
\end{aligned}
\end{equation}
On the captured span, $\|\bLam_h^\dagger\|_{\rm op}=1/\lambda_{r_{\rm alg}}(\bLam_h)$, and $\|E_b\|_2\le\sigma_{\sum b}(\sqrt d+\sqrt{2\log(1/\eta_0)})$ with probability $1-\eta_0$. Thus the off-net residual at resolution $\eta$ is at most $\sigma_{\sum b}\eta(\sqrt d+\sqrt{2\log(1/\eta_0)})/\lambda_{r_{\rm alg}}(\bLam_h)$. Taking $\eta=N_{\rm tot}^{-2}$ records an explicit negligible additive term using the retained clean eigenvalue.
\end{lemma}

\smallskip
\noindent Combining Lemmas~\ref{lem:bonus-lip}--\ref{lem:bonus-offnet} proves uniform validity over $(s,a)$. Absorbing $\eta_0$ into $\Otil$ gives $L \le r_{\mathrm{alg}}\log(3 N_{\mathrm{tot}}) + \log(1/\eta_0)$. The resulting factors are:
\begin{itemize}
\item \emph{Rank-1 (Appendix~\ref{sec:apxB3}, $r_{\mathrm{alg}}=1$):} $L = \log(3N_{\mathrm{tot}})+\log(1/\eta_0)=\Otil(1)$, so $\sqrt{2L}=\Otil(1)$ absorbed into $\Otil$; the per-step clean comparison satisfies $\Gamma_{h,\mathrm{clean}}^{(b)}(\phi^{\star})\asymp\sigma_{\sum b}/A(v^{\star})\cdot\Otil(1)\asymp H^{3/2}/\sqrt{\rhot\Mstar}$.
\item \emph{Isotropic-$P$, $r_{\mathrm{alg}}=r+1$ (Appendix~\ref{sec:apxD4}):} $L\asymp r+1=\Theta(r)$, so $\sqrt{2L}=\Theta(\sqrt r)$ is not absorbed; it lifts the point-form $1/\sqrt{\Meff}$ to $\sqrt r/\sqrt{\Meff}$ (equivalently, from $r^{1/4}/\sqrt{\Mstar}$ to $r^{3/4}/\sqrt{\Mstar}$ under the family-proxy normalization).
\end{itemize}
Both calculations use $\sqrt{2L}=\Otil(\sqrt{r_{\mathrm{alg}}})$. The retained clean eigenvalue controls the Lipschitz constant.

\smallskip
\noindent\emph{Implementable bonus: direct validity.} The bonus in Algorithm~\ref{alg:pevi} uses the regularized projected inverse $M_h$ of the released aggregate $\wt\Lambda_h$, not the idealized $\bLam_h$. Its validity does \emph{not} route through Prop.~\ref{prop:bonus-b}: it holds directly, conditionally on the release, for every realization of $\wt\Lambda_h$.

\begin{lemma}[Conditional validity of the implementable $b$-bonus]\label{lem:mh-bonus}
Fix $h$ and condition on the broadcast filtration $\mathcal F_{>h}$ and on $\wt\Lambda_h$ (hence on $\wh U_h$ and $M_h$). The step-$h$ aggregate $b$-noise $E_b = \sum_m e_{h,m}\sim\mathcal N(0,\sigma_{\sum b}^{2}I_d)$ is independent of the conditioning ($b$- and $\Lambda$-channel noises are independent, and $e_{h,m}$ is fresh at step $h$), so for every fixed $\phi$,
\begin{equation}
  \phi^{\top}M_h E_b \;\big|\; (\mathcal F_{>h},\wt\Lambda_h) \;\sim\; \mathcal N\bigl(0,\ \sigma_{\sum b}^{2}\,\|M_h\,\phi\|_2^{2}\bigr).
\end{equation}
Moreover, since $M_h$ is symmetric with $\mathrm{range}(M_h)\subseteq\mathrm{range}(\wh U_h)$ of dimension $r_{\mathrm{alg}}$, a single $\chi^{2}$ event certifies uniformity over all $(s,a)$ at once: with probability at least $1-\eta_0$, conditionally on every realization of $(\mathcal F_{>h},\wt\Lambda_h)$ --- hence unconditionally ---
\begin{equation}
\begin{aligned}
  \sup_{(s,a)}\frac{|\phi(s,a)^\top M_hE_b|}{\|M_h\phi(s,a)\|_2}
  &\le \|\wh U_h^\top E_b\|_2,\\
  \|\wh U_h^\top E_b\|_2
  &\le \sigma_{\sum b}\!\left(\sqrt{r_{\rm alg}}+\sqrt{2\log(1/\eta_0)}\right).
\end{aligned}
  \label{eq:mh-bonus-ratio}
\end{equation}
Consequently the bonus $\Gamma^{(b)}_h$ of Algorithm~\ref{alg:pevi} (step~8) is pointwise valid when $\sqrt{2L}\ge\sqrt{r_{\mathrm{alg}}}+\sqrt{2\log(1/\eta_0)}$. No resolvent event is needed because the same $\|M_h\phi\|$ appears on both sides of the bound.
\end{lemma}

\begin{proof}
Independence gives the conditional Gaussian law with variance $\sigma_{\sum b}^{2}\|M_h^{\top}\phi\|_2^{2} = \sigma_{\sum b}^{2}\|M_h\phi\|_2^{2}$ ($M_h$ symmetric). For uniformity, write $\phi^{\top}M_hE_b = (M_h\phi)^{\top}\wh U_h(\wh U_h^{\top}E_b)$ using $M_h\phi = \wh U_h\wh U_h^{\top}M_h\phi$; Cauchy--Schwarz in the $r_{\mathrm{alg}}$-dimensional coordinates gives the ratio bound, and $\wh U_h^{\top}E_b\sim\mathcal N(0,\sigma_{\sum b}^{2}I_{r_{\mathrm{alg}}})$ conditionally, with the Gaussian norm tail $\Pr\bigl(\|g\|_2 \ge \sigma(\sqrt{r_{\mathrm{alg}}}+\sqrt{2t})\bigr)\le e^{-t}$.
\end{proof}

\smallskip
\noindent\emph{Comparison with the clean trace.}

\begin{lemma}[Clean/noisy projected-inverse bridge]\label{lem:clean-noisy-bridge}
Let $P_h$ be the clean top-$r_{\rm alg}$ projector and assume $\mathcal E_{\rm nc}$, (R0), and $\|E_{\Lambda,h}\|_{\rm op}\le\lambda_{r_{\rm alg}}(\bLam_h)/2$. With $\kappa_h=\lambda_1(\bLam_h)/\lambda_{r_{\rm alg}}(\bLam_h)$, every $\phi\in\mathrm{range}(P_h)$ satisfies
\begin{equation}
 \|M_h\phi\|_2\le2\kappa_h\|\bLam_h^\dagger\phi\|_2.
 \label{eq:bridge-mh-clean}
\end{equation}
Consequently
\begin{equation}
 \E_{\pi^\star}\|M_h\phi\|_2
 \le2\kappa_h\sqrt{\mathrm{tr}(\bLam_h^{\dagger2}\Sigma_h^\star)}.
 \label{eq:bridge-trace}
\end{equation}
\end{lemma}

\begin{proof}
Weyl gives $\lambda_{r_{\rm alg}}(\wt\Lambda_h)\ge\lambda_{r_{\rm alg}}(\bLam_h)/2$, hence $\|M_h\|_{\rm op}\le2/\lambda_{r_{\rm alg}}(\bLam_h)$. For $\phi\in\mathrm{range}(P_h)$, $\|\bLam_h^\dagger\phi\|_2\ge\|\phi\|_2/\lambda_1(\bLam_h)$. Combining gives \eqref{eq:bridge-mh-clean}; Jensen gives \eqref{eq:bridge-trace}. This proof deliberately retains $\kappa_h$: (R0)--(R2) alone do not imply a constant-factor comparison on a poorly conditioned retained block.
\end{proof}

Lemma~\ref{lem:mh-bonus} gives validity for the implementable bonus, while Lemma~\ref{lem:clean-noisy-bridge} converts its expected size to the clean trace. These are logically separate steps.

\subsection{Stepwise $b$-Channel Privacy Term}\label{sec:apxB3}
For every step, the calibration in Appendix~\ref{sec:apxA} and $\sum_m(U_m^{(b)})^2=4H^2\sum_mN_mU_m^{(\Lambda)}$ give
\begin{equation}
 \sigma_{\sum b,h}^2
 =\frac{4H^3}{\rhot}
 \sum_mN_mU_m^{(\Lambda)}.
 \label{eq:sigma-b-rank1}
\end{equation}
Accordingly the coefficient actually used by Algorithm~\ref{alg:pevi} is
\begin{equation}
\begin{aligned}
 \tau_{b,h}&:=\sqrt{2L}\,\sigma_{\sum b,h}
 =\sqrt{\frac{2LH}{\rhot}}
   \left(\sum_m(U_m^{(b)})^2\right)^{1/2},\\
 \Gamma_h^{(b)}&:=\tau_{b,h}\|M_h\phi\|_2.
\end{aligned}
 \label{eq:tau-b-supp}
\end{equation}
Combining Lemmas~\ref{lem:mh-bonus} and~\ref{lem:clean-noisy-bridge} with the definition of $\Mbarh$ yields
\begin{equation}
 \E_{\pi^\star}[\Gamma_h^{(b)}]
 \le\Otil\!\left(
 \frac{H^{3/2}\kappa_h\sqrt{r_{\rm alg}}}
 {\sqrt{\rhot\Mbarh}}
 \right).
 \label{eq:bonus-identity}
\end{equation}
Therefore the general privacy contribution is the stepwise sum
\begin{equation}
 \sum_{h=1}^H\E_{\pi^\star}[\Gamma_h^{(b)}]
 \le\Otil\!\left(
 \frac{H^{3/2}\sqrt{r_{\rm alg}}}{\sqrt{\rhot}}
 \sum_{h=1}^H\frac{\kappa_h}{\sqrt{\Mbarh}}
 \right).
 \label{eq:privacy-rate}
\end{equation}
Only when $\kappa_h=O(1)$ and $\Mbarh$ is constant over $h$ does this become $\Otil(H^{5/2}\sqrt{r_{\rm alg}}/\sqrt{\rhot\Mbar})$.

\smallskip
\emph{Single-direction algebra.} If $\Sigma_h^\star=v_h^\star(v_h^\star)^\top$, then the general quantity specializes exactly to $\Meffh=\Mdirh$. Value-eigendirection alignment removes the alignment factor; equality of the sensitivity sums removes the sensitivity factor and yields $\Mstarh$. In particular, this equality holds when $U_m^{(\Lambda)}=N_m$ for every client. The realizable family in Appendix~\ref{sec:apxC} instead includes a public constant coordinate, so $\Meffh\asymp\Mstarh$ rather than equality. Appendix~\ref{sec:apxD} similarly computes its constants directly. The matrix concentrability coefficient is defined throughout by $\Sigma_h^\star\preceq C^\star\bar\Sigma_h$; no pointwise behavior-mass claim is used.

\subsection{Covariance-Channel Perturbation}\label{sec:apxB4}
Write $E_{\Lambda,h}:=\sum_mE_{h,m}$ and let
\begin{equation}
\begin{aligned}
 \tau_{\Lambda,h}&:=c_{\rm G}\sigma_{\Sigma,\Lambda,h}
 \sqrt{d\log(2dH/\eta)},\\
 \sigma_{\Sigma,\Lambda,h}^{2}&=
 \frac{H}{\rhot}
 \sum_m(U_m^{(\Lambda)})^{2}.
\end{aligned}
 \label{eq:tau-lambda}
\end{equation}

\begin{proposition}[Aggregate covariance-noise event]\label{prop:good-event}
For the symmetric Gaussian convention of Appendix~\ref{sec:apxA1}, matrix Gaussian concentration
\citep{Tropp2012} and a union bound over $h$ give
\begin{equation}
 \Pr\!\left(\max_{h\in[H]}\|E_{\Lambda,h}\|_{\rm op}
 \le\tau_{\Lambda,h}\right)\ge1-\eta .
 \label{eq:lambda-good-event}
\end{equation}
The absolute constant $c_{\rm G}$ absorbs the fixed diagonal/off-diagonal
normalization.  Thus (R1), $2\tau_{\Lambda,h}\le
\lambda_{r_{\rm alg}}(\bLam_h)$, is exactly the margin required by
Lemma~\ref{lem:clean-noisy-bridge}.
\end{proposition}

Use the public Bellman-parameter envelope $W_h=(H-h+1)\sqrt d$ and define
the implementable covariance-noise bonus
\begin{equation}
 \Gamma_h^{(\Lambda)}(s,a):=
 W_h\tau_{\Lambda,h}\|M_h\phi(s,a)\|_2.
 \label{eq:covariance-bonus}
\end{equation}
On \eqref{eq:lambda-good-event}, the third term in the exact identity
\eqref{eq:error-decomp} is bounded \emph{for every} $(s,a)$ by
\begin{equation}
 \bigl|\phi(s,a)^\top M_hE_{\Lambda,h}w_h^{\wh V}\bigr|
 \le \Gamma_h^{(\Lambda)}(s,a).
 \label{eq:covariance-bonus-valid}
\end{equation}
Only the subsequent size calculation uses the optimal-policy occupancy:
\begin{equation}
\begin{aligned}
 \E_{\pi^\star}[\Gamma_h^{(\Lambda)}]
 &= \tau_{\Lambda,h}W_h\E_{\pi^\star}\|M_h\phi\|_2\\
 &\le2\kappa_hW_h\tau_{\Lambda,h}
 \sqrt{\mathrm{tr}(\bLam_h^{\dagger2}\Sigma_h^\star)}.
 \label{eq:lambda-channel-ledger}
\end{aligned}
\end{equation}
This quantity is retained in the theorem's bias ledger.  It is not declared
sub-leading on a general instance; such a comparison requires explicit bounds
on $W_h$, $\kappa_h$, and the relevant trace.

\subsection{Subspace Recovery and Projection Error}\label{sec:apxB5}
When
$r_{\rm alg}<d$, the algorithm must \emph{estimate} $\wh P_h$ from
$\wt\Lambda_h$.

\begin{lemma}[Davis--Kahan with constant $C=2$, population gap]\label{lem:dk}
\citep[Thm.~2]{YuWangSamworth2015} For symmetric $A,\wt A = A+E$ with $A$ having top-$r$ eigenspace $P$ and eigengap $\Delta_r := \lambda_r(A)-\lambda_{r+1}(A) > 0$, the top-$r$ eigenspace $\wh P$ of $\wt A$ satisfies
\begin{equation}
  \|\sin\Theta(\wh P, P)\|_{\mathrm{op}} \;\le\; \frac{2\,\|E\|_{\mathrm{op}}}{\Delta_r}.
\end{equation}
\end{lemma}

On $\mathcal E_{\rm nc}$, applying Lemma~\ref{lem:dk} with $A=\bLam_h$, $E=E_{\Lambda,h}$,
and the instance-specific boundary gap
$\Delta_h:=\lambda_{r_{\rm alg}}(\bLam_h)-
\lambda_{r_{\rm alg}+1}(\bLam_h)$ gives, on
\eqref{eq:lambda-good-event},
\begin{equation}
 \|\wh P_h-P_h\|_{\rm op}\le
 \frac{2\tau_{\Lambda,h}}{\Delta_h}.
 \label{eq:projector-ledger}
\end{equation}
For every action, define the server-computable subspace bonus
\begin{equation}
 \Gamma_h^{(\mathrm{sub})}(s,a):=
 W_h\|(I-\wh P_h)\phi(s,a)\|_2.
 \label{eq:subspace-bonus}
\end{equation}
Cauchy--Schwarz gives the pointwise bound
\begin{equation}
 \bigl|\phi(s,a)^\top(I-\wh P_h)w_h^{\wh V}\bigr|
 \le\Gamma_h^{(\mathrm{sub})}(s,a)
 \quad\text{for every }(s,a),
 \label{eq:subspace-bonus-valid}
\end{equation}
without an occupancy assumption.  Under (R0), every occupancy-supported
feature lies in $\mathrm{range}(P_h)$; \eqref{eq:projector-ledger} therefore
bounds only the expected \emph{size} of this valid bonus:
\begin{equation}
 \E_{\pi^\star}[\Gamma_h^{(\mathrm{sub})}]
 \le \frac{2W_h\tau_{\Lambda,h}}{\Delta_h}.
 \label{eq:subspace-bias-ledger}
\end{equation}
This is the second explicit rate component of $\mathcal B_h$.  When
$r_{\rm alg}=d$ we set $P_h=\wh P_h=I$ and omit both (R2) and
\eqref{eq:subspace-bias-ledger}.  On the isotropic-$P$ family of Appendix~\ref{sec:apxD1},
$\Delta_h=\Theta(MN/r)$; in general it is not identified with
$A_h(v_h^\star)$.

Using $\|E_{\Lambda,h}\|_{\mathrm{op}}\le c_1\sigma_{\Sigma,\Lambda}\sqrt d$ from \citet{DavidsonSzarek2001} and $\sigma_{\Sigma,\Lambda}=\sqrt{H\sum_m(U_m^{(\Lambda)})^{2}/\rhot}$, the general bound is
\begin{equation}
  \|\sin\Theta(\wh P_h, P_h)\|_{\mathrm{op}} \;\le\; \frac{2 c_1\sqrt{Hd\sum_m(U_m^{(\Lambda)})^{2}\log(d/\eta)}}{\Delta_h\sqrt{\rhot}}.
\end{equation}
For $\sin\Theta\le 1/2$ (the threshold needed for the projected resolvent of Appendix~\ref{sec:apxB4}), the required eigengap--privacy condition is
\begin{equation}
  \text{(R2)}
  \qquad
  \Delta_h\sqrt{\rhot}
  \;\gtrsim\;
  \sqrt{Hd\sum_m(U_m^{(\Lambda)})^{2}}.
  \label{eq:R2-general}
\end{equation}

\smallskip
\emph{Specialization to the isotropic-$P$ family (Appendix~\ref{sec:apxD}).} Here $r_{\rm alg}=r+1$, $d=2(r+1)$, $\sum_m(U_m^{(\Lambda)})^2=\Theta(MN^2/r)$, $\Delta_{r+1}=\Theta(MN/r)$, and $\Mstar=\Theta(M/r)$. Hence
\begin{align}
  \sqrt{\rhot\Mstar} \;\gtrsim\;& \frac{\sqrt{2H(r+1)\cdot MN^{2}/r}}{MN/r}\cdot\sqrt{M/r} \\
  \;\asymp\;& \frac{N\sqrt{HM}\cdot r}{MN}\cdot\sqrt{M/r} \;=\; \sqrt{Hr},
\end{align}
i.e.\ on this family
\begin{equation}
  \text{(R2 on isotropic-$P$)}
  \qquad
  \sqrt{\rhot\Mstar}\gtrsim\sqrt{Hr}.
  \label{eq:R2-isotropic}
\end{equation}
This is already inside the stated dimension regime. The boundary gap is $\Delta_{r+1}$ from the populated constant axis to the ambient zero block; the internal $P$--$e_0$ split is not used for (R0).

\smallskip
\emph{Ambient dimension.} The rate has no additional factor beyond the intrinsic $r$ accounting; ambient $d=2(r+1)$ appears in (R2), where $\Delta_{r+1}=\Theta(MN/r)$ reduces the condition to $\sqrt{Hr}$.

\subsection{Ridge Scale and Spectral Conditions}\label{sec:apxB6}
The algorithm adds the ridge once, after aggregation.  Its scale therefore has
no factor of $M$.  The theorem assumes the two-sided window
\begin{equation}
  2\tau_{\Lambda,h}\le\lambda
  \le c_0\lambda_{r_{\rm alg}}(\bLam_h),
  \qquad 0<c_0<1.
  \label{eq:lambda-window}
\end{equation}
The lower side is a conservative noise-floor choice; the upper side prevents
the ridge from overwhelming the retained clean spectrum.  Define the
implementable ridge bonus
\begin{equation}
 \Gamma_h^{(\mathrm{ridge})}(s,a):=
 W_h\lambda\|M_h\phi(s,a)\|_2.
 \label{eq:ridge-bonus}
\end{equation}
For every $(s,a)$, Cauchy--Schwarz gives
\begin{equation}
 \bigl|\lambda\phi(s,a)^\top M_hw_h^{\wh V}\bigr|
 \le\Gamma_h^{(\mathrm{ridge})}(s,a).
 \label{eq:ridge-bonus-valid}
\end{equation}
The bridge lemma is then used only to bound its expected size:
\begin{equation}
 \E_{\pi^\star}[\Gamma_h^{(\mathrm{ridge})}]
 \le2\kappa_hW_h\lambda
 \sqrt{\mathrm{tr}(\bLam_h^{\dagger2}\Sigma_h^\star)}.
 \label{eq:ridge-bias-ledger}
\end{equation}
The model bonus actually subtracted by Algorithm~\ref{alg:pevi} is
\begin{equation}
 \Gamma_h^{\rm model}:=\Gamma_h^{(\Lambda)}
 +\Gamma_h^{(\mathrm{ridge})}+\Gamma_h^{(\mathrm{sub})}.
 \label{eq:full-model-bonus}
\end{equation}
Equations \eqref{eq:covariance-bonus-valid},
\eqref{eq:subspace-bonus-valid}, and \eqref{eq:ridge-bonus-valid} establish
its pointwise validity before any occupancy integration.  Equations
\eqref{eq:lambda-channel-ledger}, \eqref{eq:subspace-bias-ledger}, and
\eqref{eq:ridge-bias-ledger} subsequently give
\begin{equation}
\begin{aligned}
 \mathcal B_h:={}&2\kappa_hW_h(\tau_{\Lambda,h}+\lambda)
 \sqrt{\mathrm{tr}(\bLam_h^{\dagger2}\Sigma_h^\star)}\\
 &+\mathbf1\{r_{\rm alg}<d\}
 \frac{2W_h\tau_{\Lambda,h}}{\Delta_h}.
\end{aligned}
 \label{eq:bias-ledger}
\end{equation}
and therefore
\begin{equation}
 \E_{\pi^\star}[\Gamma_h^{\rm model}]\le\mathcal B_h.
 \label{eq:model-bonus-expectation}
\end{equation}
Thus $\mathcal B_h$ bounds the average size of a bonus already present in
the algorithm.

\smallskip
\noindent\emph{Data-driven spectral inputs.} The aggregate $\Lambda$-noise
scale is a function of the public radii and $\rhot$ alone, so the spectral
noise floor is computable by the server.

\begin{corollary}[Choosing $\wh r$ and $\wh\lambda$ from the spectrum]\label{cor:data-driven}
Assume $\mathcal E_{\rm nc}$. Let $\tau_{\mathrm{pub}}$ be the public envelope in
\eqref{eq:tau-lambda}, enlarged if necessary so that
$\Pr(\|E_{\Lambda,h}\|_{\mathrm{op}}\le\tau_{\mathrm{pub}})
\ge1-\eta/H$. Define
\begin{equation}
  \wh r \;:=\; \#\bigl\{k:\ \lambda_k(\wt\Lambda_h) \ge 2\tau_{\mathrm{pub}}\bigr\},
  \qquad
  \wh\lambda \;:=\; 2\tau_{\mathrm{pub}},
  \label{eq:data-driven-rule}
\end{equation}
both post-processing of the release.  If no eigenvalue of $\bLam_h$ lies in
$(\tau_{\mathrm{pub}},3\tau_{\mathrm{pub}})$, then on the noise event
\emph{(i)} $\wh r=\#\{k:\lambda_k(\bLam_h)\ge3\tau_{\mathrm{pub}}\}$ and
\emph{(ii)} $\wh\lambda$ satisfies \eqref{eq:lambda-window} with
$c_0=2/3$. This rule uses only the spectrum. Theorem~\ref{thm:upper}
applies when occupancy capture (R0), matrix concentrability, sample size
(R3), and the required bound on $\sum_h\mathcal B_h$ are verified
separately.
\end{corollary}

\begin{corollary}[A computable lower bound on effective participation]\label{cor:meff-certificate}
Assume $\mathcal E_{\rm nc}$ and (R0), and let $\tau_{\mathrm{pub}}$ be the public envelope of Corollary~\ref{cor:data-driven}. Define
\begin{equation}
 \wh M^{\rm cert}_{\mathrm{eff},h}
 :=\frac{\bigl(\max\{0,\ \lambda_{r_{\rm alg}}(\wt\Lambda_h)-\tau_{\mathrm{pub}}\}\bigr)^{2}}
 {\sum_mN_mU_m^{(\Lambda)}} .
 \label{eq:meff-certificate}
\end{equation}
On the noise event, $\wh M^{\rm cert}_{\mathrm{eff},h}\le\Meffh$ simultaneously for all $h$, for \emph{every} target occupancy $\Sigma_h^\star$. The right-hand side of \eqref{eq:meff-certificate} is a function of the release and of public constants, so it is post-processing and costs no privacy budget.
\end{corollary}

\begin{proof}
A lower bound on $\Meffh$ is an upper bound on $\mathrm{tr}(\bLam_h^{\dagger2}\Sigma_h^\star)$, the only unknown factor in \eqref{eq:Meff}. Under (R0) the occupancy is supported on the retained block, and $\|\phi\|_2\le1$ gives $\mathrm{tr}(\Sigma_h^\star)=\E_{\pi^\star}\|\phi\|_2^2\le1$, so
\[
 \mathrm{tr}(\bLam_h^{\dagger2}\Sigma_h^\star)
 \le\|\bLam_h^{\dagger}\|_{\mathrm{op}}^{2}\,\mathrm{tr}(\Sigma_h^\star)
 \le\lambda_{r_{\rm alg}}(\bLam_h)^{-2},
\]
uniformly over $\Sigma_h^\star$. On $\mathcal E_{\rm nc}$ the release satisfies $\wt\Lambda_h=\bLam_h+E_{\Lambda,h}$, so Weyl's inequality gives $\lambda_{r_{\rm alg}}(\bLam_h)\ge\lambda_{r_{\rm alg}}(\wt\Lambda_h)-\|E_{\Lambda,h}\|_{\mathrm{op}}\ge\lambda_{r_{\rm alg}}(\wt\Lambda_h)-\tau_{\mathrm{pub}}$ on the noise event. Substituting both displays into \eqref{eq:Meff} and using that the sensitivity sum is public gives the claim.
\end{proof}

\begin{remark}[What can and cannot be certified]\label{rem:certificate-scope}
Three features of \eqref{eq:meff-certificate} are worth recording. It is informative exactly when the retained spectrum clears the noise floor, which is the content of (R1)--(R2); when it returns zero, the instance is outside the regime in which Theorem~\ref{thm:upper} describes the error, so the certificate doubles as a computable check of that regime. It is tight when $v_h^\star$ is among the least covered retained directions, the case the paper treats as hard, and conservative otherwise: the bound charges the occupancy to the worst covered retained direction. Finally, only this one-sided certificate is free: certifying that participation is \emph{small} would require locating the occupancy inside the retained block, which is the identification problem of Appendix~\ref{sec:apxC9} and is infeasible below the threshold there; worst-casing over $\Sigma_h^\star$ is what makes the lower bound assumption-free. Numerically, on the aligned two-feature family the certificate is $0.84$, $0.92$ and $0.98$ times $\Meff$ at $(M,\eps)=(2^{12},8),(2^{14},8),(2^{16},16)$. On the spiked family of Appendix~\ref{sec:apxF11}, it is $0.66$ to $0.94$ times $\Meff$ once $K/M\ge1/4$ and becomes trivial as coverage approaches the noise floor; it remains below $\Meffh$ in every draw.
\end{remark}

\begin{proof}
For a clean eigenvalue at least $3\tau_{\mathrm{pub}}$, Weyl gives a
released eigenvalue at least $2\tau_{\mathrm{pub}}$; for a clean eigenvalue
at most $\tau_{\mathrm{pub}}$, it gives a released eigenvalue at most
$2\tau_{\mathrm{pub}}$.  Equality at the threshold has probability zero under
the continuous Gaussian noise and is resolved by a fixed tie rule; the
band-gap excludes any other case, proving (i).
Moreover $\wh\lambda=2\tau_{\mathrm{pub}}$ is the lower endpoint of
\eqref{eq:lambda-window}, while
$\wh\lambda\le(2/3)\lambda_{\wh r}(\bLam_h)$ proves (ii).  Neither Weyl's
inequality nor the public release parameters reveal the optimal-policy occupancy or the
size of \eqref{eq:bias-ledger}, which proves the final qualification.
\end{proof}

\noindent\emph{On the hard families.} The two-feature family returns
$\wh r=2$. Isotropic-$P$ has spectrum
$\{\Theta(MN/r)\ (r\text{-fold}),\Theta(MN/2r),0,\ldots\}$, so the rule
returns $\wh r=r+1$, including the $e_0$ occupancy component, whenever the
public envelope lies below the populated block.  The largest-relative-gap
variant remains heuristic (Appendix F).

\begin{lemma}[Covering of the three-matrix value class]\label{lem:two-matrix-cover}
For $W, B_i, D_i > 0$ ($i=1,2,3$) let
\begin{equation}\begin{aligned}
  \mathcal V \;:=\; \Bigl\{\, s\mapsto\max_a\bigl[&\langle\phi(s,a),w\rangle - \beta_1\sqrt{\phi^{\top}A_1\phi}\\
  &- \beta_2\|A_2\phi\|_2-\beta_3\|A_3\phi\|_2\bigr]_{[-H',H']} \Bigr\},
\end{aligned}\end{equation}
over $\|w\|_2\le W$, $\beta_i\in[0,B_i]$, $A_i\succeq 0$, $\|A_i\|_F\le D_i$, and any $H'>0$. For every $\epsilon\in(0,1]$ the $\epsilon$-covering number of $\mathcal V$ in sup norm satisfies
{\allowdisplaybreaks
\begin{align}
  \log N_\epsilon \;\le\;& d\log(1+14W/\epsilon)\nonumber\\
  &+ d^{2}\log\bigl(1+98 D_1 B_1^{2}/\epsilon^{2}\bigr)\nonumber\\
  &+ \sum_{i=2}^3d^{2}\log(1+14 D_i B_i/\epsilon)\nonumber\\
  &+ \log(1+7B_1\sqrt{D_1}/\epsilon)\nonumber\\
  &+\sum_{i=2}^3\log(1+7B_i D_i/\epsilon)\nonumber\\
  &\;=\; \Otil(d^{2}).
\end{align}}
\end{lemma}

\begin{proof}
Since $\max_a$ and clipping are $1$-Lipschitz in sup norm, for parameter tuples $\theta = (w,\beta_1,A_1,\beta_2,A_2,\beta_3,A_3)$ and $\theta'$,
\begin{equation}
\begin{aligned}
  \|V_\theta - V_{\theta'}\|_\infty \le{}& \|w-w'\| + |\beta_1-\beta_1'|\sqrt{D_1}\\
  &+ B_1\sqrt{\|A_1-A_1'\|_F} + |\beta_2-\beta_2'|\,D_2\\
  &+ B_2\|A_2-A_2'\|_F+|\beta_3-\beta_3'|\,D_3\\
  &+ B_3\|A_3-A_3'\|_F,
\end{aligned}
\end{equation}
using, for $\|\phi\|\le 1$: $\sqrt{\phi^{\top}A_1\phi}\le\sqrt{D_1}$; $|\sqrt x-\sqrt y|\le\sqrt{|x-y|}$ with $|\phi^{\top}(A_1-A_1')\phi|\le\|A_1-A_1'\|_F$; and, for $i=2,3$, $\|A_i\phi\|\le D_i$ and $|\,\|A_i\phi\|-\|A_i'\phi\|\,|\le\|A_i-A_i'\|_F$. Allocate $\epsilon/7$ to the seven displayed terms and cover each parameter ball by the standard volume bound (a radius-$R$ ball in $\R^{k}$ admits a $\delta$-net of size $(1+2R/\delta)^{k}$; $\mathrm{Sym}_d\subset\R^{d^{2}}$).  Taking $\delta_w=\epsilon/7$, $\delta_{A_1}=(\epsilon/(7B_1))^2$, $\delta_{A_i}=\epsilon/(7B_i)$ for $i=2,3$, and the corresponding interval resolutions gives the stated bound.
\end{proof}

The class is instantiated at the \emph{deterministic envelope} --- a function of public release parameters and problem parameters only, fixed before any data or noise are drawn:
\begin{equation}
\begin{aligned}
  W :={}& \tfrac2\lambda\Bigl(\textstyle\sum_m U_m^{(b)}\\[-1mm]
  &\quad + \sigma_{\sum b}\bigl(\sqrt d+\sqrt{2\log(1/\eta_0)}\bigr)\Bigr),\\
  B_1 :={}& \beta_{\mathrm{stat}},\\
  B_2 :={}& \max_h\!\left\{
       \sigma_{\sum b,h}\sqrt{2L_h}
       +W_h(\tau_{\Lambda,h}+\lambda)\right\},\\
  B_3 :={}& \max_h W_h,\\
  D_1=D_2 :={}& 2\sqrt{r_{\mathrm{alg}}}/\lambda,
  \qquad D_3:=\sqrt d.
\end{aligned}
\end{equation}
The following membership argument is also restricted to $\mathcal E_{\rm nc}$, so that \eqref{eq:release-identities-noclip} is available.
\emph{Membership.} On the projected-domination event $\mathcal E_S$ of Sub-lemma~(S) below (implied by the operator-norm event $\mathcal E_{\mathrm{op}}$; see the derivation there), $\wh U_h^{\top}\wt\Lambda_h\wh U_h + \lambda I \succeq \tfrac12\wh U_h^{\top}(\bLam_h+\lambda I)\wh U_h \succeq \tfrac\lambda2 I$, hence $\|M_h\|_{\mathrm{op}} \le 2/\lambda$ and $\|M_h\|_F \le \sqrt{r_{\mathrm{alg}}}\,\|M_h\|_{\mathrm{op}} \le 2\sqrt{r_{\mathrm{alg}}}/\lambda$; also $\|I-\wh P_h\|_F\le\sqrt d$. Intersecting with the Gaussian-norm event $\|\text{aggregate $b$-noise}\|_2 \le \sigma_{\sum b}(\sqrt d+\sqrt{2\log(1/\eta_0)})$ (probability $\ge 1-\eta_0$ by Gaussian concentration of the norm, $\Pr(\|g\|_2 \ge \sigma\sqrt d + \sigma\sqrt{2t}) \le e^{-t}$) gives $\|\wh w_h\| = \|M_h\wt b_h\| \le W$. Thus on this event every $\wh V_{h+1}$ produced by Algorithm~\ref{alg:pevi}, including both $M_h$-norm bonuses and the $(I-\wh P_h)$-norm bonus, lies in $\mathcal V$ at the envelope above; since the envelope is data-independent, the union bound of Lemma~\ref{lem:selfnorm}(ii) over its $\epsilon$-net is legitimate, and $\log N_\epsilon = \Otil(d^{2})$ with polylogarithmic dependence on all problem parameters.

\begin{lemma}[Uniform self-normalized concentration for the pooled compliant dataset]\label{lem:selfnorm}
Let $\{(s_i,a_i,r_i,s_i')\}_{i=1}^{N_{\mathrm{tot}}}$ be the pooled step-$h$ transitions, compliant with the underlying MDP in the sense of \citet[Definition~2.1]{JinYangWang2021}, and let $\lambda \ge 1$. For $V:\mathcal S\to[-H,H]$ write $\xi_h(V) := \sum_i \phi_i\,\bigl(r_i + V(s_i') - (\mathbb B_h V)(s_i,a_i)\bigr)$.
(i) For any fixed $V$, with probability at least $1-\delta$,
\begin{equation}
  \bigl\|\xi_h(V)\bigr\|^{2}_{(\bLam_h+\lambda I)^{-1}}
  \;\le\; 32H^{2}\Bigl(\tfrac d2\log\bigl(1+\tfrac{N_{\mathrm{tot}}}{\lambda d}\bigr) + \log\tfrac1\delta\Bigr).
\end{equation}
(ii) With probability at least $1-\eta_0$, uniformly over the class $\mathcal V$ of Lemma~\ref{lem:two-matrix-cover} at the deterministic envelope stated after it,
\begin{equation}
\begin{gathered}
  \sup_{V\in\mathcal V}\ \bigl\|\xi_h(V)\bigr\|_{(\bLam_h+\lambda I)^{-1}}
  \;\le\; \beta_{\mathrm{stat}} \;=\; c\,dH\sqrt{\zeta},\\
  \zeta := \log\bigl(dHN_{\mathrm{tot}}\,\Xi/\eta_0\bigr),
\end{gathered}
\end{equation}
where $\Xi := 2 + W + B_2+B_3+D_1+D_2+D_3 + \lambda^{-1}$ is the (deterministic, public) envelope scale, so that $\beta_{\mathrm{stat}} = \Otil(dH)$ with polylogarithmic dependence on all public problem parameters.
\end{lemma}

\begin{proof}
(i) Order the samples by a deterministic, data-independent rule (e.g.\ by client block), and let
\begin{equation}
\begin{gathered}
  \mathcal F_{i-1} := \sigma(\phi_1,\eta_1,\ldots,\phi_{i-1},\eta_{i-1},\phi_i),\\
  \mathcal H_i := \mathcal F_{i-1}\vee\sigma(s_i,a_i),
\end{gathered}
\end{equation}
with $\eta_i := r_i + V(s_i') - (\mathbb B_h V)(s_i,a_i)$. \emph{Martingale structure of the pooled dataset.} Each trajectory contributes exactly one step-$h$ transition and distinct trajectories are independent, so conditioning on $\mathcal H_i$ --- which contains the current pair $(s_i,a_i)$ and data from \emph{other} trajectories only --- leaves the conditional law of $(r_i,s_i')$ equal to the shared kernels:
\begin{equation}
  (r_i,s_i')\mid\mathcal H_i \;\sim\; R_h(\cdot\mid s_i,a_i)\otimes P_h(\cdot\mid s_i,a_i)
\end{equation}
(compliance; which behavior policy $\mu_{m(i)}$ produced $(s_i,a_i)$ affects only how the pair was chosen, and the deterministic client-block ordering only fixes which independent trajectories appear first). Hence $\E[r_i+V(s_i')\mid\mathcal H_i] = (\mathbb B_h V)(s_i,a_i)$, i.e.\ $\E[\eta_i\mid\mathcal H_i]=0$, and by the tower property $\E[\eta_i\mid\mathcal F_{i-1}] = \E[\E[\eta_i\mid\mathcal H_i]\mid\mathcal F_{i-1}] = 0$. Moreover $|\eta_i|\le2(H+1)\le4H$ (using $|r_h|\le1$, $\|V\|_\infty\le H$, and $H\ge1$), so a conditionally $4H$-sub-Gaussian envelope applies. The self-normalized inequality of \citet[Theorem~1]{AbbasiYadkori2011} with regularizer $\lambda I$ gives, w.p.\ $1-\delta$,
\begin{equation}
  \bigl\|\xi_h(V)\bigr\|^{2}_{(\bLam_h+\lambda I)^{-1}}
  \le 2(4H)^{2}\log\Bigl(\tfrac{\det(\bLam_h+\lambda I)^{1/2}}{\lambda^{d/2}\,\delta}\Bigr),
\end{equation}
and $\det(\bLam_h+\lambda I)\le\bigl(\lambda + N_{\mathrm{tot}}/d\bigr)^{d}$ by AM--GM with $\|\phi_i\|\le 1$.
(ii) Apply (i) with $\delta = \eta_0/N_\epsilon$ to each element of the $\epsilon$-net of Lemma~\ref{lem:two-matrix-cover} at $\epsilon = 1/N_{\mathrm{tot}}^{2}$ and union-bound; this replaces $\log(1/\delta)$ by $\log N_\epsilon + \log(1/\eta_0)$; at $\epsilon = 1/N_{\mathrm{tot}}^{2}$ every logarithm in the bound of Lemma~\ref{lem:two-matrix-cover} is at most $O(\log(N_{\mathrm{tot}}\,\Xi\,B_1))$, so $\log N_\epsilon + \log(1/\eta_0) \le C\,d^{2}\zeta$ up to the $B_1$-dependence handled next, giving the claimed $\beta_{\mathrm{stat}} = c\,dH\sqrt\zeta$. The envelope parameter $B_1 = \beta_{\mathrm{stat}}$ makes the definition self-referential, but only through $\log N_\epsilon$: substituting the ansatz $\beta_{\mathrm{stat}} = c\,dH\sqrt\zeta$ into the covering bound changes $\log N_\epsilon$ only inside a logarithm, so the resulting scalar inequality is satisfied once the absolute constant $c$ is large enough; fix the smallest such solution. For off-net $V$ with $\|V-V'\|_\infty\le\epsilon$: $|\eta_i(V)-\eta_i(V')|\le 2\epsilon$ (the Bellman operator is a sup-norm contraction), hence $\|\xi_h(V)-\xi_h(V')\|_{(\bLam_h+\lambda I)^{-1}} \le \lambda^{-1/2}\sum_i\|\phi_i\|\cdot 2\epsilon \le 2/N_{\mathrm{tot}}$, an additive $O(1)$ absorbed into $c$.
\end{proof}

\begin{lemma}[Federated statistical term under the aggregated behavior policy]\label{lem:R3-proved}
Let $\mu_h := \sum_m (N_m/N_{\mathrm{tot}})\,\mu_{m,h}$ denote the aggregated behavior distribution at step $h$, with feature covariance $\bar\Sigma_h := \E_{(s,a)\sim\mu_h}[\phi\phi^{\top}]$, and define the matrix concentrability
$C^{\star}:=\max_h\inf\{C:\Sigma_h^\star\preceq C\bar\Sigma_h\}$.
Assume conditions (R0)--(R4) of Theorem~\ref{thm:upper}. Then, on $\mathcal E_{\rm nc}$ and the operator-norm event $\mathcal E_{\mathrm{op}} = \{\|E_{\Lambda,h}\|_{\mathrm{op}} \le \Delta_h/4\}$ of Sub-lemma~(S) below (implied by Prop.~\ref{prop:good-event} under (R2); its failure probability is budgeted separately in the union bound assembling Theorem~\ref{thm:upper}), with probability at least $1-\eta$ over the samples and the $b$-channel noise, simultaneously for all $(s,a,h)$, the statistical error of the projected solve of Algorithm~\ref{alg:pevi} satisfies
\begin{equation}
\begin{gathered}
  \bigl|\phi(s,a)^{\top} M_h\,\xi_h\bigr| \;\le\; \Gamma^{\mathrm{stat}}_h(s,a)
  \;:=\; \beta_{\mathrm{stat}}\,\|\phi(s,a)\|_{M_h},\\
  \beta_{\mathrm{stat}} = \Otil(dH),
\end{gathered}
\end{equation}
where $\xi_h := \sum_{i} \phi_i\,\eta_i$ with $\eta_i := r_i + \wh V_{h+1}(s_i') - (\mathbb B_h\wh V_{h+1})(s_i,a_i)$ and $\|x\|_{M_h}^{2} := x^{\top}M_h x$; and consequently
\begin{equation}
  \sum_{h=1}^{H}\E_{\pi^{\star}}\bigl[\Gamma^{\mathrm{stat}}_h\bigr]
  \;\le\; \Otil\!\Bigl(\sqrt{C^{\star}}\,d^{3/2}H^{2}/\sqrt{N_{\mathrm{tot}}}\Bigr).
\end{equation}
\end{lemma}

\begin{proof}
Fix $h$. Within this step the failure budget $\eta/H$ is split three ways, $\eta/(3H)$ each, among Step~2 (uniform self-normalized concentration), Step~4 (matrix Chernoff), and the envelope-membership event (the aggregate $b$-noise-norm event of the paragraph following Lemma~\ref{lem:two-matrix-cover}, instantiated at $\eta_0 = \eta/(3H)$); these are union-bounded over $h$ at the end. The operator-norm event $\mathcal E_{\mathrm{op}}$ that yields $\mathcal E_S$ (Step~3) is budgeted once at the theorem level together with Prop.~\ref{prop:good-event} and Lemma~\ref{lem:dk}, not here. The proof organizes the pooled federated dataset so that the linear-MDP PEVI analysis of \citet{JinYangWang2021} applies, then bridges their inverse-covariance geometry to the projected inverse $M_h$.

\emph{Step 1 (compliance of the pooled dataset).} Order the step-$h$ transitions of all clients arbitrarily as $\{(s_i,a_i,r_i,s_i')\}_{i=1}^{N_{\mathrm{tot}}}$ (each trajectory contributes one step-$h$ transition; transitions from distinct trajectories are independent). The pooled dataset is \emph{compliant} with the underlying MDP in the sense of \citet[Definition~2.1]{JinYangWang2021}: conditionally on the current state--action pair, the reward and next state are drawn from the \emph{shared} reward and transition kernels --- which client (hence which behavior policy $\mu_m$) generated the tuple affects only how $(s_i,a_i)$ was chosen, and Definition~2.1 explicitly allows the actions to be arbitrarily chosen. Behavior heterogeneity therefore enters the analysis \emph{only} through the design distribution $\bar\Sigma_h$ (Step~4).

\emph{Step 2 (uniform self-normalized concentration).} Lemma~\ref{lem:selfnorm}(ii) applies after Step~1. Its union bound uses the three-matrix value class of Lemma~\ref{lem:two-matrix-cover}, which contains every $\wh V_{h+1}$ produced by the pessimistic algorithm on the events above. Therefore, with probability $1-\eta/(3H)$, uniformly over $\mathcal V_{h+1}$,
\begin{equation}
  \bigl\|\xi_h(V)\bigr\|_{(\bLam_h+\lambda I)^{-1}}
  \;\le\; \beta_{\mathrm{stat}} \;=\; \Otil(dH).
\end{equation}
\emph{Step 3 (bridge to the projected inverse).}

\smallskip
\noindent\emph{Sub-lemma (S).} Let $B := \bLam_h + \lambda I \succ 0$ and suppose the \emph{projected-domination event}
\begin{equation}
  \mathcal E_S := \bigl\{\wh U_h^{\top}\wt\Lambda_h\wh U_h \succeq \tfrac12\,\wh U_h^{\top}\bLam_h\wh U_h\bigr\}
\end{equation}
holds. Then $x^{\top}M_h\,x \le 2\,x^{\top}B^{-1}x$ for every $x\in\R^{d}$.

\emph{Derivation of $\mathcal E_S$.} On $\mathcal E_{\rm nc}$, identity \eqref{eq:release-identities-noclip} shows that $\mathcal E_S$ is implied by the single operator-norm event
\begin{equation}
  \mathcal E_{\mathrm{op}} := \bigl\{\|E_{\Lambda,h}\|_{\mathrm{op}} \le \Delta_h/4\bigr\},
\end{equation}
which is the form in which the matrix-Gaussian-series bound of Prop.~\ref{prop:good-event} is applied: under the eigengap condition (R2) with implicit constant $\ge 4c_1\sqrt{\log(d/\eta)}$, $\mathcal E_{\mathrm{op}}$ holds with probability $\ge 1-\eta$, and its failure probability is budgeted at the theorem level. Indeed, write $A := \wh U_h^{\top}\bLam_h\wh U_h$, $G := \wh U_h^{\top}E_{\Lambda,h}\wh U_h$, let $U_\star$ be the clean top-$r_{\mathrm{alg}}$ eigenbasis of $\bLam_h$ and $\lambda_r := \lambda_{r_{\mathrm{alg}}}(\bLam_h)$. Since $\lambda_{r_{\mathrm{alg}}+1}(\bLam_h)\ge 0$ gives $\Delta_{r_{\mathrm{alg}}} \le \lambda_r$, on $\mathcal E_{\mathrm{op}}$ Lemma~\ref{lem:dk} yields $\|K\|_{\mathrm{op}} = \|\sin\Theta(\wh U_h,U_\star)\|_{\mathrm{op}} \le 2(\Delta_{r_{\mathrm{alg}}}/4)/\Delta_{r_{\mathrm{alg}}} = 1/2$. Decompose $\wh U_h = U_\star C + U_\star^{\perp}K$ with $C^{\top}C + K^{\top}K = I$ (from $\wh U_h^{\top}\wh U_h = I$); then, using $\bLam_h \succeq \lambda_r\,U_\star U_\star^{\top}$ on its top subspace and $\bLam_h \succeq 0$ off it,
\begin{equation}
\begin{gathered}
  A \;\succeq\; \lambda_r\,C^{\top}C \;=\; \lambda_r\bigl(I - K^{\top}K\bigr) \;\succeq\; \tfrac34\lambda_r I,\\
  G \;\succeq\; -\|E_{\Lambda,h}\|_{\mathrm{op}} I \;\succeq\; -\tfrac{\lambda_r}{4} I \;\succeq\; -\tfrac12 A,
\end{gathered}
\end{equation}
hence $\wh U_h^{\top}\wt\Lambda_h\wh U_h = A + G \succeq \tfrac12 A$, i.e.\ $\mathcal E_S$ holds. (No comparison between $\wt\Lambda_h$ and $\bLam_h$ is claimed in the ambient space, where $\bLam_h$ may be singular.)

\emph{Proof of (S).} First, on $\mathcal E_S$, $\wh U_h^{\top}\wt\Lambda_h\wh U_h + \lambda I \succeq \tfrac12\wh U_h^{\top}\bLam_h\wh U_h + \lambda I \succeq \tfrac12\,\wh U_h^{\top}(\bLam_h + \lambda I)\wh U_h = \tfrac12\,\wh U_h^{\top}B\,\wh U_h$ (using $\wh U_h^{\top}\wh U_h = I$), hence
\begin{equation}
  x^{\top}M_h x \;\le\; 2\,(\wh U_h^{\top}x)^{\top}
  (\wh U_h^{\top}B\,\wh U_h)^{-1}(\wh U_h^{\top}x).
\end{equation}
Second, by the variational identity $y^{\top}Q^{-1}y = \max_{z}\{2z^{\top}y - z^{\top}Qz\}$ for $Q\succ 0$,
\begin{equation}\begin{aligned}
  (\wh U_h^{\top}&x)^{\top}(\wh U_h^{\top}B\wh U_h)^{-1}(\wh U_h^{\top}x)\\
  &= \max_{z}\bigl\{2(\wh U_h z)^{\top}x - (\wh U_h z)^{\top}B(\wh U_h z)\bigr\}\\
  &\le \max_{y\in\R^{d}}\bigl\{2y^{\top}x - y^{\top}By\bigr\}
  \;=\; x^{\top}B^{-1}x,
\end{aligned}\end{equation}
a restricted maximum being at most the unrestricted one. $\square$

\smallskip
By Cauchy--Schwarz in the PSD form $M_h$ and Sub-lemma (S) applied to $x=\xi_h$,
\begin{equation}
\begin{gathered}
  |\phi^{\top}M_h\,\xi_h| \;\le\; \|\phi\|_{M_h}\,\|\xi_h\|_{M_h}
  \;\le\; \sqrt 2\,\beta_{\mathrm{stat}}\,\|\phi\|_{M_h}\\
  \text{for every } (s,a),
\end{gathered}
\end{equation}
the claimed pointwise bound ($\sqrt 2$ absorbed into $\Otil$). (R0) is not used for validity; it enters only in Step~6, where the $\pi^{\star}$-occupancy is supported on the captured subspace so that Sub-lemma (S) with $x=\phi$ transfers the integration to the $B^{-1}$-geometry.

\emph{Step 4 (aggregate coverage).} $\E[\bLam_h] = N_{\mathrm{tot}}\bar\Sigma_h$ with independent summands $\phi_i\phi_i^{\top}\preceq I$ (Step 1). By the matrix Chernoff inequality \citep[Thm.~1.1]{Tropp2012} on the feature span of $\mu_h$, at $\delta=1/2$ the tail exponent rate exceeds $1/8$, so under the sample-size condition (R3), w.p.\ $1-\eta/(3H)$, $\bLam_h \succeq \tfrac12 N_{\mathrm{tot}}\bar\Sigma_h$ on the span.

\emph{Step 5 (matrix concentrability).} By definition,
$\Sigma^{\star}_h\preceq C^{\star}\bar\Sigma_h$; this also places
$\mathrm{range}(\Sigma_h^\star)$ in the behavior feature span of Step~4.
No pointwise density ratio or action-support inclusion is invoked. Combining,
\begin{equation}
  \bLam_h + \lambda I \;\succeq\; I + \frac{N_{\mathrm{tot}}}{2C^{\star}}\,
  \Sigma^{\star}_h \qquad (\lambda = 1),
\end{equation}
i.e.\ the coverage event $\mathcal E^{\dagger}$ of \citet[Corollary~4.5]{JinYangWang2021} holds with their constant $c^{\dagger} = 1/(2C^{\star})$.

\emph{Step 6 (assembly).} By Step 3 and Sub-lemma (S) applied to $x = \phi$, on the good event $\Gamma^{\mathrm{stat}}_h(s,a) \le \sqrt 2\,\beta_{\mathrm{stat}}\,\|\phi(s,a)\|_{B^{-1}}$ for occupancy-supported $(s,a)$ (this is where (R0) enters). By Steps 4--5 and Jensen,
\begin{equation}
  \E_{\pi^{\star}}\bigl[\|\phi\|_{B^{-1}}\bigr]
  \;\le\; \sqrt{\mathrm{tr}\bigl(B^{-1}\Sigma^{\star}_h\bigr)}
  \;\le\; \sqrt{2C^{\star}d/N_{\mathrm{tot}}},
\end{equation}
so summing over the $H$ steps,
\begin{equation}
\begin{gathered}
  \sum_{h=1}^{H}\E_{\pi^{\star}}\bigl[\Gamma^{\mathrm{stat}}_h\bigr]
  \;\le\; H\cdot\Otil(dH)\cdot\sqrt{2C^{\star}d/N_{\mathrm{tot}}}\\
  \;=\; \Otil\!\Bigl(\sqrt{C^{\star}}\,d^{3/2}H^{2}\big/\sqrt{N_{\mathrm{tot}}}\Bigr),
\end{gathered}
\end{equation}
recovering the form of \citet[Corollary~4.5]{JinYangWang2021} with their coverage constant instantiated at $c^{\dagger} = 1/(2C^{\star})$.
The covariance, ridge, and projection terms are not part of this statistical
lemma; their pointwise-computable bonuses and their separate expected-size
bounds are given in Appendices~\ref{sec:apxB4}--\ref{sec:apxB6}.
\end{proof}

\begin{remark}[Ridge normalization]\label{rem:lambda-one}
Step 6 instantiates \citet[Corollary~4.5]{JinYangWang2021} at their normalization $\lambda = 1$. For a general algorithm input $\lambda \ge 1$ every step above holds verbatim with $B = \bLam_h + \lambda I$ (Sub-lemma (S) is stated for arbitrary $\lambda$, and a larger ridge only strengthens the coverage display of Step 5); for $\lambda < 1$ the additive $I$ in Step 5 is replaced by $\lambda I$ and only absolute constants change. The analytic choice of $\lambda$ in Appendix~\ref{sec:apxB6} is applied downstream of this lemma.
\end{remark}

We now close the algorithm-to-performance chain.  On the intersection of
$\mathcal E_{\rm nc}$ and the good events already budgeted above, the exact
identity \eqref{eq:error-decomp}, Lemma~\ref{lem:R3-proved},
Lemma~\ref{lem:mh-bonus}, and
\eqref{eq:covariance-bonus-valid}--\eqref{eq:ridge-bonus-valid} give, by the
triangle inequality and simultaneously for every $(s,a,h)$,
\begin{equation}
\begin{aligned}
 \left|\phi^\top(\wh w_h-w_h^{\wh V_{h+1}})\right|
 \le{}&\Gamma_h^{\rm stat}+\Gamma_h^{(b)}+\Gamma_h^{(\Lambda)}\\
 &+\Gamma_h^{(\rm ridge)}
 +\Gamma_h^{(\rm sub)}\\
 ={}&\Gamma_h,
\end{aligned}
 \label{eq:full-bonus-validity}
\end{equation}
which is exactly the bonus computed and subtracted in Algorithm~\ref{alg:pevi}.
Lemma~\ref{lem:full-pessimism} therefore applies before any occupancy-specific
rate calculation. Recalling the privacy term $\mathcal P_{\rm priv}$ of
main-text Eq.~\eqref{eq:stepwise-privacy-main}, established here as
\eqref{eq:privacy-rate} in Appendix~\ref{sec:apxB3},
\begin{equation}
 \mathcal P_{\rm priv}=
 \frac{H^{3/2}\sqrt{r_{\rm alg}}}{\sqrt{\rhot}}
 \sum_{h=1}^H\frac{\kappa_h}{\sqrt{\Mbarh}},
 \label{eq:stepwise-privacy-supp}
\end{equation}
which is an $\Otil(\sum_h\E_{\pi^\star}\Gamma_h^{(b)})$ envelope, while
\eqref{eq:model-bonus-expectation} gives
$\E_{\pi^\star}\Gamma_h^{\rm model}\le\mathcal B_h$.  Consequently the
actual bonus-to-performance calculation follows. Put
$\mathcal S_{\rm stat}:=\sqrt{C^{\star}}d^{3/2}H^2/\sqrt{N_{\rm tot}}$.
\begin{equation}
\begin{aligned}
 \SubOpt(\wh\pi)
 &\le2\sum_{h=1}^H\E_{\pi^\star}
 \left[\Gamma_h^{\rm stat}+\Gamma_h^{(b)}+\Gamma_h^{\rm model}\right]\\
 &\le\Otil\!\left(
 \mathcal S_{\rm stat}+\mathcal P_{\rm priv}
 +\sum_{h=1}^H\mathcal B_h\right)\\
 &\le\min\!\left\{2H,\Otil\!\left(
 \mathcal S_{\rm stat}+\mathcal P_{\rm priv}
 +\sum_{h=1}^H\mathcal B_h\right)\right\}\\
 &\le\Otil\!\Biggl(
 \mathcal S_{\rm stat}+\min\Bigl\{H,\mathcal P_{\rm priv}
 +\sum_{h=1}^H\mathcal B_h\Bigr\}\Biggr),
  \label{eq:upper-assembly-stepwise}
\end{aligned}
\end{equation}
where the last line also uses the deterministic $\SubOpt\le2H$ cap (the
constant two is absorbed by $\Otil$). Thus
$\mathcal B_h$ enters only through the expected size of
$\Gamma_h^{\rm model}$ already subtracted by the algorithm. Here the
$\sqrt{r_{\rm alg}}$ comes from the conditional Gaussian norm bound in
Lemma~\ref{lem:mh-bonus}. If $\kappa_h=O(1)$, $\Mbarh\equiv\Mbar$, and
the model terms are smaller,
the second line reduces to
$\Otil(H^{5/2}\sqrt{r_{\rm alg}}/\sqrt{\rhot\Mbar})$.
On the two-feature family $r_{\rm alg}=2$; on the isotropic-$P$ family
$r_{\rm alg}=r+1$. All non-clipping concentration events have total failure probability at most $\eta$; intersecting them with (R4) gives the main theorem's probability $1-\eta-\eta_{\rm clip}$. \hfill $\square$

\subsection{Privacy-Dominated Regime}\label{sec:apxB7}
The privacy term exceeds the nonprivate statistical term when
\begin{equation}
  \frac{\sqrt{r_{\text{alg}}}\,H^{5/2}}{\sqrt{\rhot\Mbar}}
  \;\gtrsim\;
  \frac{\sqrt{C^{\star}}\,d^{3/2}H^{2}}{\sqrt{N_{\text{tot}}}}.
\end{equation}
Solving this inequality for the privacy-normalized effective coverage gives
\begin{equation}
  \sqrt{\rhot\Mbar}
  \;\lesssim\;
  \frac{\sqrt{r_{\text{alg}}}\,\sqrt{H\,N_{\text{tot}}}}{\sqrt{C^{\star}}\,d^{3/2}}.
  \label{eq:privacy-dominated-boundary}
\end{equation}
Combined with (R1) and (R2), the privacy-dominated regime where
Theorem~\ref{thm:upper}'s upper and Theorem~\ref{thm:lower}'s lower meet
on the two-feature family (where $r_{\rm alg}=2$ and
$\Mbar\asymp\Mstar\asymp M$) is the window
\begin{equation}
\begin{gathered}
  \max\{\sqrt{Hr_{\text{alg}}},\,\sqrt{Hd}\}\;\lesssim\;\sqrt{\rhot\Mstar}\\
  \lesssim\;\sqrt{r_{\text{alg}}}\,\sqrt{H\,N_{\text{tot}}}\big/(\sqrt{C^{\star}}\,d^{3/2}).
\end{gathered}
\end{equation}
For $d\asymp r_{\text{alg}}$ and $N_{\text{tot}}\gg C^{\star}d^{3}$ this window is non-degenerate; the explicit constants in the boundary follow from those in Prop.~\ref{prop:good-event} and Lemma~\ref{lem:dk}.

\subsection{Central-DP Comparison}\label{sec:apxB8}
A trusted curator can observe the client blocks, clip each statistic at the same public radius, form a clean aggregate, and add one Gaussian perturbation per step and channel. The following proposition compares this model with the local releases studied in the paper.

\begin{proposition}[Central-DP PEVI comparator]\label{prop:central-comparator}
In the trusted-curator model, let the curator release $\sum_m C^\Lambda_{h,m}+E^{\mathrm{cen}}_{h}$ and $\sum_m C^b_{h,m}+e^{\mathrm{cen}}_{h}$ at each step, with Gaussian noise calibrated --- with the same balanced allocation and $2H$-release adaptive composition as Appendix~\ref{sec:apxA} --- to the client-level add/remove sensitivities $\max_m U_m^{(\Lambda)}$ and $\max_m U_m^{(b)}$. Then the release is client-level $(\eps,\delta)$-DP without a no-clipping assumption. On $\mathcal E_{\rm nc}$, the PEVI analysis of Appendices~\ref{sec:apxB2}--\ref{sec:apxB3} applies with $\sigma_{\sum b}$ replaced by
$\sigma_{\mathrm{cen}} = \sqrt{H/\rhot}\,\max_m U_m^{(b)}$,
giving the per-step privacy scale
\begin{equation}
  \Otil\Bigl(\sqrt{H/\rhot}\,\max_m U_m^{(b)}\,\sqrt{\mathrm{tr}(\bLam_h^{-2}\Sigma_h^{\star})}\Bigr),
\end{equation}
hence, after the $H$ step PEVI sum on the homogeneous two-feature family of
Appendix~\ref{sec:apxC} ($\max_mU_m^{(b)}=\Theta(HN)$ and
$\|\bLam_h^{-1}v_h^\star\|_2=\Theta(1/(MN))$), the privacy term is
$\Otil\bigl(H^{5/2}/(\sqrt{\rhot}M)\bigr)$.
\end{proposition}

\emph{Proof.} \emph{Privacy.} Under client-level add/remove adjacency the clipped aggregate changes by the removed client's clipped block, so the per-release sensitivities are at most the public radii $\max_m U_m^{(\Lambda)}$ (Frobenius) and $\max_m U_m^{(b)}$ ($\ell_2$), whether or not raw clipping activates. The broadcast argument of Appendix~\ref{sec:apxA2} applies unchanged because the $b$ target depends only on released statistics. Adaptive zCDP composition over the $2H$ releases and the conversion of Appendix~\ref{sec:apxA3} give client-level $(\eps,\delta)$-DP. \emph{Utility.} On $\mathcal E_{\rm nc}$, Lemma~\ref{lem:cs-b} makes both clipped aggregates equal the raw clean aggregates. Appendices~\ref{sec:apxB2}--\ref{sec:apxB3} then use only that the aggregate $b$ noise is isotropic Gaussian at a public scale. Substituting $\sigma_{\mathrm{cen}}$ for $\sigma_{\sum b}$ gives the display. The homogeneous two-feature family has $\eta_{\rm clip}=0$ by Appendix~\ref{sec:apxC2}. \hfill$\square$

\begin{corollary}[Privacy-term separation, regime-qualified]\label{cor:cen-separation}
On the homogeneous two-feature family, Theorem~\ref{thm:lower} gives
$\Omega(H^{5/2}/\sqrt{\rhot M})$ for every $\mathcal A\in\Cclass$ in its
matching regime, while the trusted-curator comparator of
Prop.~\ref{prop:central-comparator} attains privacy term
$\Otil(H^{5/2}/(\sqrt{\rhot}M))$: a factor-$\sqrt M$ separation of the privacy
terms. This upgrades to a separation of total suboptimality only when the
statistical and bias-ledger terms are lower-order on both sides.
\end{corollary}

Figure S1(c) is the numerical counterpart of this comparison: its fitted slopes $-1/2$ and $-1$ correspond to the two privacy terms above.

\smallskip

\section{Proof of the Lower Bound}\label{sec:apxC}

\subsection{Single-Step Two-Point Reduction}\label{sec:apxC1}
Three reusable ingredients:
\begin{itemize}
\item \emph{KL chain rule conditional on the broadcast filtration $\mathcal F_{>h}$.} Mirroring the adaptive composition argument of Appendix~\ref{sec:apxA2}, let $\mathcal F_{>h} := \sigma(\{\wt b_{h',m'}, \wt\Lambda_{h',m'} : h'>h,\ m'\in[M]\})$ denote the $\sigma$-algebra of releases at later steps. The transcript $P^{\sigma}_{\text{tr}} = \otimes_{h=1}^H\otimes_{m=1}^M P^{\sigma}_{h,m\mid\mathcal F_{>h}}$ factorizes step-by-step over the backward sweep, and the standard chain rule for KL under a filtration \citep[Thm.~2.5.3]{CoverThomas2006} applies.
Write
\begin{equation}
  Q_h^{\sigma}
  :=
  P^{\sigma}_{h\mid\mathcal F_{>h}}
\end{equation}
for the conditional step-$h$ release law at the realized filtration.  The chain rule becomes
\begin{equation}
\begin{aligned}
  \KL(P^{\sigma}_{\text{tr}}\,\|\,P^{\sigma'}_{\text{tr}})
  &=
  \sum_{h=1}^{H}
  \E_{\mathcal F_{>h}\sim P^{\sigma}}
  \Bigl[
    \KL\bigl(Q_h^{\sigma}\,\|\,Q_h^{\sigma'}\bigr)
  \Bigr].
\end{aligned}
\end{equation}
Conditional on every realization of $\mathcal F_{>h}$, the step-$h$
next-value target is a common constant under neighboring hypotheses.  On the
two-feature family of Appendix~\ref{sec:apxC2} the remaining mean shift is therefore
\eqref{eq:value-axis-mean-shift}, with no $\wh V$-dependence.  The inner KL is
the Gaussian KL in \eqref{eq:kl-total}; the expectation over
$\mathcal F_{>h}$ is trivial, and the chain collapses to
\begin{equation}
\begin{aligned}
  \KL(P^{\sigma}_{\text{tr}}\,\|\,P^{\sigma'}_{\text{tr}})
  &=
  \sum_{h:\sigma_h\ne\sigma'_h}
  \KL(P^{\sigma}_h\,\|\,P^{\sigma'}_h).
\end{aligned}
\label{eq:kl-additive}
\end{equation}
additive over steps (consumed by the $H$-bit Assouad argument in Appendix~\ref{sec:apxC3}). The conditional-filtration version is what justifies replacing the joint backward-adaptive KL with a sum of per-step Gaussian KLs.
\item \emph{Convolution DPI \citep{CoverThomas2006}.} Bounded reward noise $\xi$ is hypothesis- and noise-independent, hence a fixed Markov kernel; KL contracts through it, so we may compute on the DP-only Gaussian channel (no DP-dominance approximation needed).
\item \emph{Product KL across clients + $\Lambda$-channel zero.} Hypotheses
differ only in the decision coordinate of the reward/$b$ statistic; the
$\Lambda$-release is identical across hypotheses and contributes zero KL.
\end{itemize}

\subsection{A Realizable Two-Feature Family and Its Gaussian KL}\label{sec:apxC2}
Let $N$ be even.  The state space is
$\{s_1,\ldots,s_{H+1}\}$, every nonterminal state has actions
$a\in\{-1,+1\}$, and
\begin{equation}
\begin{aligned}
 \phi(s_h,a)&=\frac{(1,a)^\top}{\sqrt2},\\
 \mu_h(s_{h+1})&=(\sqrt2,0)^\top,\\
 \theta_h^\sigma&=(1/\sqrt2,\sqrt2\sigma_h\Delta)^\top.
\end{aligned}
 \label{eq:value-axis-family}
\end{equation}
All other transition-vector measures are zero.  Therefore
$\langle\phi(s_h,a),\mu_h(s_{h+1})\rangle=1$ and
\begin{equation}
 r_h^\sigma(s_h,a)=\langle\phi(s_h,a),\theta_h^\sigma\rangle
 =\tfrac12+\sigma_ha\Delta.
 \label{eq:value-axis-reward}
\end{equation}
For $0<\Delta\le1/2$, this is a valid nonnegative-reward linear MDP,
the transition is deterministic and common to all hypotheses, and the optimal
action is $a=\sigma_h$.

Each client contributes exactly $N/2$ trajectories with each action at each
step.  Thus
\begin{equation}
 \Lambda_{h,m}=\frac N2I_2,\qquad
 U_m^{(\Lambda)}=\frac N{\sqrt2},\qquad
 U_m^{(b)}=\frac{2HN}{2^{1/4}}.
 \label{eq:value-axis-budgets}
\end{equation}
Here $\|\Lambda_{h,m}\|_F=N/\sqrt2=U_m^{(\Lambda)}$ exactly, so $\mathcal E_{\rm nc}$ holds deterministically. Lemma~\ref{lem:cs-b} then gives $\|b_{h,m}\|_2\le U_m^{(b)}$ for every realized backward broadcast. Thus neither clipping map changes this family, and the Gaussian mean shift below is the mean shift of the \emph{actual} release, not an unclipped surrogate.
The populated covariance has rank two, while the optimal occupancy is
$\Sigma_h^\star=v_h^\star(v_h^\star)^\top$ with
$v_h^\star=(1,\sigma_h)^\top/\sqrt2$.  Direct substitution gives
\begin{equation}
\begin{aligned}
 r_{\rm alg}&=2,\qquad \kappa_h=1,\qquad C^\star=2,\\
 \Mstarh&=M/2,\qquad \Mbarh=M/(2\sqrt2).
\end{aligned}
 \label{eq:value-axis-effective-counts}
\end{equation}
In particular, the two effective counts agree up to an absolute factor; no
rank-one transition covariance is asserted.

For neighboring hypotheses that flip only bit $h$, the covariance release is
identical and the balanced design gives
\begin{equation}
 \E[\wt b_{h,m}^{\sigma}]-\E[\wt b_{h,m}^{\sigma'}]
 =\sqrt2N\Delta e_2.
 \label{eq:value-axis-mean-shift}
\end{equation}
Consequently the product Gaussian KL over clients is
\begin{equation}
\begin{aligned}
 \KL_h&\asymp
 \frac{\Delta^2\rhot M}{H^3}\\
 &\asymp\frac{\Delta^2\rhot\Mstarh}{H^3}
 \asymp\frac{\Delta^2\rhot\Mbarh}{H^3}.
\end{aligned}
 \label{eq:kl-total}
\end{equation}
The equality of covariance laws also shows that arbitrary post-processing of
the $\Lambda$ channel contributes zero KL.

\subsection{Le Cam and the $H$-Bit Assouad Argument}\label{sec:apxC3}

\begin{lemma}[$H$ bit Assouad bound on the two-feature family]\label{lem:hbit-assouad}
Fix the family \eqref{eq:value-axis-family} with
$\sigma=(\sigma_1,\ldots,\sigma_H)\in\{\pm1\}^H$.  It satisfies:
\begin{description}
\item[\normalfont(V1)] \emph{Bounded reward}: $\Delta\le1/2$ implies
$r_h^\sigma(s,a)\in[0,1]$;
\item[\normalfont(V2)] \emph{Bounded episodic value}: $V_h^{\star,\sigma}\in[0,H]$ under the iterated Bellman with discount-less episodic structure;
\item[\normalfont(V3)] \emph{Reachability}: the common deterministic transition visits
every $s_h$, and the optimal action at step $h$ is $a=\sigma_h$.
\end{description}
Then, with
$\mathcal R_{\Cclass}:=\inf_{\mathcal A\in\Cclass}
\sup_\sigma\E[V_1^{\star,\sigma}-V_1^{\wh\pi}]$,
\begin{equation}
 \mathcal R_{\Cclass}\gtrsim
 \min\!\Bigl\{H,\,\tfrac{H^{5/2}}{\sqrt{\rhot\Mbar}}\Bigr\}.
\end{equation}
Since $\Mbar\asymp\Mstar$ on the two-feature family, the same lower bound holds with $\Mstar$ in place of $\Mbar$. The nontrivial privacy branch is active when $\sqrt{\rhot\Mstar}\gtrsim H^{3/2}$.
\end{lemma}

\begin{proof}
\emph{Step 1 (per-step conditional independence; KL chain rule).}
Conditional on $\mathcal F_{>h}$, the next-value contribution is common to
neighboring hypotheses and lies on the constant coordinate.  A bit flip
therefore produces the decision-coordinate shift
\eqref{eq:value-axis-mean-shift}, independent of $\wh V_{>h}$.  The KL chain
rule \citep[Thm.~2.5.3]{CoverThomas2006} gives \eqref{eq:kl-additive}, with
each neighboring KL equal to \eqref{eq:kl-total}.

\emph{Step 2 (per-coordinate indistinguishability).} Assouad's bound uses the single-bit-flip distinguishability between neighbours $\sigma, \sigma'$ differing in one coordinate $h$, governed by the single-step $\KL_h$, not the $H$-step total. Requiring $\KL_h \le 1/2$ (so $\mathrm{TV}_h \le 1/2$ by Pinsker) and substituting the per-step KL \eqref{eq:kl-total} fixes
\begin{equation}
  \Delta \;\asymp\; H^{3/2}/\sqrt{\rhot\Mstar},\label{eq:delta-lecam}
\end{equation}
with the $H^{3/2}$ sourced as $H$ ($b$-channel sensitivity $U^{(b)}\propto H\sqrt{NU^{(\Lambda)}}$) $\times \sqrt H$ (zCDP composition over $H$ steps); the third $H$ factor (the outer Assouad step-sum) enters in Step~3.

\emph{Step 3 (Assouad value-error accumulation).} Under (V3), value is
additive along the deterministic chain and
\begin{equation}
  V_1^{\star,\sigma}-V_1^{\wh\pi}
  =2\Delta\sum_{h=1}^H
  \Pr_{\wh\pi}(a_h\ne\sigma_h\mid s_h).
\end{equation}
Thus a wrong bit costs $2\Delta$. The Assouad inequality
\citep[Thm.~2.12]{Tsybakov2009} then gives
\begin{equation}
  \E[V_1^{\star,\sigma} - V_1^{\wh\pi}] \;\gtrsim\; \sum_{h=1}^{H}\Delta\cdot\bigl(1 - \mathrm{TV}_h\bigr) \;\gtrsim\; H\,\Delta,
\end{equation}
where the last step uses Pinsker: $\mathrm{TV}_h \le \sqrt{\KL_h/2} \le 1/2$ at the Le Cam threshold. Substituting \eqref{eq:delta-lecam} from Step~2 gives $H\cdot\Delta = H^{5/2}/\sqrt{\rhot\Mstar}$, active iff $\sqrt{\rhot\Mstar}\gtrsim H^{3/2}$; otherwise the $\min\{H,\cdot\}$ ceiling from $\SubOpt\le H$ takes over.

\emph{Step 4 (DPI on $\Cclass$).} Data-processing of the released transcript by any $\mathcal A\in\Cclass$ does not increase KL, so the bound holds against arbitrary post-processing.
\end{proof}

Conditions (V1)--(V3) follow directly from
\eqref{eq:value-axis-family}--\eqref{eq:value-axis-reward}. \hfill $\square$

\smallskip
\noindent\emph{Explicit verification.} Equation~\eqref{eq:delta-lecam}
obeys $\Delta\le1/2$ after its absolute constant is chosen small enough in
the active regime $\sqrt{\rhot\Mstar}\gtrsim H^{3/2}$.  Thus rewards lie in
$[0,1]$ and remaining-horizon values lie in $[0,H-h+1]$.  The transition in
\eqref{eq:value-axis-family} reaches every step and is independent of
$\sigma$, while \eqref{eq:value-axis-reward} gives the exact wrong-action
gap $2\Delta$.

\subsection{Consistency of the Privacy Allocation}\label{sec:apxC4}
The lower and upper arguments use the same balanced allocation from Appendix~\ref{sec:apxA3}.

\begin{lemma}[Fixed-allocation calibration]\label{lem:alpha-split}
Under $\rho_{b,h}=\rho_{\Lambda,h}=\rhot/(2H)$, the neighboring KL on the two-feature family is $\Theta(\Delta^2\rhot\Mstar/H^3)$, and the $b$-channel upper term is $\Otil(H^{5/2}/\sqrt{\rhot\Mstar})$. Both use the same privacy allocation.
\end{lemma}

\noindent\emph{Proof.} Equation~\eqref{eq:calibration} gives
$\sigma_{b,m}^2=H(U_m^{(b)})^2/\rhot$. Substitution into Gaussian KL gives
\eqref{eq:kl-total}; substitution into the aggregate Gaussian norm gives the
Appendix~\ref{sec:apxB3} upper term. Both use the identical fixed allocation. \hfill $\square$

\subsection{From High Probability to Expectation}\label{sec:apxC5}
Theorem~\ref{thm:upper} holds with high probability, whereas Theorem~\ref{thm:lower} is stated in expectation. The following lemma connects them.

\begin{lemma}[Mode translation]\label{lem:mode-translation}
Suppose for every $\eta\in(0,1)$, $\SubOpt(\mathcal A)\le U(\eta) := U_0\sqrt{\log(1/\eta)}$ with probability at least $1-\eta$, and $\SubOpt\le2H$ deterministically. Then
\begin{equation}
  \E[\SubOpt(\mathcal A)] \;\le\; (1-\eta)U(\eta) + 2\eta H \;\le\; U(\eta) + 2\eta H,
\end{equation}
and the optimal $\eta$ depends on the regime of $\Mstar$:
\begin{itemize}
\item \emph{Regime $\Mstar\gtrsim 1$ (so the privacy-dominated $U_0 = \Otil(H^{5/2}/\sqrt{\rhot\Mstar}) \gtrsim 1$):} choose $\eta=1/H$. Then $2\eta H = 2=O(U_0)$, and $\E[\SubOpt]\le U_0\sqrt{\log H} + 2 = \Otil(U_0)$ at the same rate.
\item \emph{Regime $\Mstar<1$ (so $U_0$ is amplified by $1/\sqrt{\Mstar}$ but $U_0 < H$ may still hold):} choose $\eta = \sqrt{\Mstar}/H$. Then $2\eta H = 2\sqrt{\Mstar}$, which is dominated up to an absolute constant by $U_0$ whenever $U_0\gtrsim \sqrt{\Mstar}$, and the $\sqrt{\log(1/\eta)}$ factor becomes $\sqrt{\log(H/\sqrt{\Mstar})} = \sqrt{\log H + \tfrac12\log(1/\Mstar)}$. Hence the expectation upper carries an additional $\sqrt{\log(1/\Mstar)}$ overhead beyond $H^{5/2}/\sqrt{\rhot\Mstar}$, absorbed in $\Otil(\cdot)$.
\end{itemize}
\end{lemma}

In both regimes the upper and lower bounds match up to $\Otil$ on the stated two-feature families, where (R4) holds deterministically and $\eta_{\rm clip}=0$. Proposition~\ref{prop:dim} gives the separate dimension bounds. The $\Mstar<1$ regime absorbs $\log(1/\Mstar)$ into $\Otil$.

\smallskip
\noindent\emph{Mode transition at $\sqrt{\rhot\Mstar}\asymp H^{3/2}$.} The upper $\min\{H,H^{5/2}/\sqrt{\rhot\Mstar}\}$ switches branches at $\sqrt{\rhot\Mstar}=H^{3/2}$. Below this threshold the privacy expression exceeds $H$ and is capped by deterministic boundedness; above it the analytic term is sub-$H$. At the threshold $U_0=H$, so either mode-translation choice of $\eta$ gives the same $\Otil(H)$ expectation.

\smallskip
\noindent\emph{Instances with $\Mstar < 1$.} The sensitivity-to-coverage ratio depends on the alignment between $v^{\star}$ and each client's data. The regime $\Mstar < 1$ occurs when $\sum_m(U_m^{(\Lambda)})^{2}$ exceeds $A(v^{\star})^{2}$. For example, let all $M$ clients have radius $U$, but let only one have $a_m(v^{\star})>0$. Then $A(v^{\star})\le U$ and $\Mstar\le1/M<1$.

\subsection{Known Relevant Clients}\label{sec:apxC6}
We extend the two-point argument to a fixed spiked profile. The relevant set $S$ is public, fixed, and shared by all hypotheses.

\begin{proposition}[Spiked profile with known relevant clients]\label{prop:spiked-oracle}
Consider the spiked rank-one family: $M$ clients have uniform public sensitivity radii $U_m^{(\Lambda)} = N_m = N$. A fixed public set $S\subseteq[M]$, with $|S| = M_{\mathrm{sig}}\ge 1$, has $\Lambda_{h,m} = N\,v^{\star}(v^{\star})^{\top}$. The remaining clients have $\Lambda_{h,m} = N\,u_m u_m^{\top}$ with $u_m\perp v^{\star}$. Rewards vary only along $v^{\star}$, and the transition kernel is common across hypotheses. The definition gives $\Meff([M])=\Mstar=M_{\mathrm{sig}}^{2}/M$ when all clients are used and $\Meff(S)=M_{\mathrm{sig}}$ when only $S$ is used. Then:
\begin{description}
\item[\normalfont(i)] \emph{(Lower bound.)} Every server computation applied to the Gaussian releases, including algorithms given $S$, satisfies
\begin{equation}
  \sup_{\sigma}\,\E[V_1^{\star,\sigma} - V_1^{\wh\pi}]
  \;\ge\; \Omega\Bigl(\min\bigl\{H,\ \tfrac{H^{5/2}}{\sqrt{\rhot M_{\mathrm{sig}}}}\bigr\}\Bigr),
\end{equation}
active in the regime $\sqrt{\rhot M_{\mathrm{sig}}}\gtrsim H^{3/2}$.
\item[\normalfont(ii)] \emph{(Upper bound.)} Assume the aggregate over $S$ satisfies (R0)--(R4) of Theorem~\ref{thm:upper}, with $N_{\mathrm{tot}}^{S} = M_{\mathrm{sig}}N$ and matrix concentrability $C_S^{\star}$ defined for this subset. Selecting $S$ and running Algorithm~\ref{alg:pevi} uses no additional privacy budget and attains
\begin{equation}
  \SubOpt \;\le\; \Otil\Bigl(\tfrac{C_S^{\star}d^{3/2}H^{2}}{\sqrt{M_{\mathrm{sig}}N}} + \min\bigl\{H,\ \tfrac{H^{5/2}}{\sqrt{\rhot M_{\mathrm{sig}}}}\bigr\}\Bigr).
\end{equation}
\end{description}
\end{proposition}

\emph{Proof.} Every client has $\|\Lambda_{h,m}\|_F=N=U_m^{(\Lambda)}$, so $\mathcal E_{\rm nc}$ holds deterministically; Lemma~\ref{lem:cs-b} also makes the $b$-clipping inactive for every backward broadcast. Thus the Gaussian means used below are the means of the \emph{actual} releases, not of an unclipped surrogate. (i) The three ingredients of Appendix~\ref{sec:apxC1} apply verbatim: the transcript KL factorizes conditionally on the broadcast filtration; the $\Lambda$-channel is hypothesis-independent (the perturbation moves rewards only) and contributes zero KL; bounded reward noise contracts through DPI. Fix a step $h$ and condition on $\mathcal F_{>h}$: the frozen $\wh V_{h+1}$ is common to both hypotheses, and the conditional mean shift of $\wt b_{h,m}$ is $2\Delta A_m(v^{\star})v^{\star}$ exactly as in Appendix~\ref{sec:apxC2}. For $m\notin S$ the step-$h$ features are orthogonal to $v^{\star}$, so $A_m(v^{\star}) = 0$ and the shift vanishes. For $m\in S$, $A_m(v^{\star}) = N = U$. With the balanced calibration $\sigma_{b,m}^{2}=4H^3U^2/\rhot$,
\begin{equation}
  \KL_h \;=\; \sum_m \frac{2\Delta^{2}A_m(v^{\star})^{2}}{\sigma_{b,m}^{2}}
  \;\asymp\; \frac{\Delta^{2}\rhot}{H^{3}}\; M_{\mathrm{sig}}.
\end{equation}
No balancing step is needed because the client sum evaluates directly. Le Cam's threshold $\KL_h\le 1/2$ fixes $\Delta\asymp H^{3/2}/\sqrt{\rhot M_{\mathrm{sig}}}$. Conditions (V1)--(V3) of Lemma~\ref{lem:hbit-assouad} hold on the subset $S$, so the $H$ bit Assouad argument gives the claim. Since $S$ is public and common to both hypotheses, data processing also covers algorithms that know $S$.

(ii) Selecting the releases in $S$ is a deterministic function of the transcript and uses no additional privacy budget. This subset is a homogeneous balanced rank one instance with $M_{\mathrm{sig}}$ clients, and $\Meff(S)=\Mstar|_S=M_{\mathrm{sig}}$. Applying Theorem~\ref{thm:upper} to its aggregate gives the display. \hfill$\square$

\begin{remark}[Unweighted aggregation on the spiked family; deep spikes excluded]\label{rem:spiked-unweighted}
For the \emph{unweighted} full-roster aggregator, the general trace functional evaluates to $\Meff([M]) = M_{\mathrm{sig}}^{2}/M = \Mstar$ on this family (rank-1 occupancy; $v^{\star}$ is an aggregate eigendirection with $\mathrm{tr}(\bLam_h^{-2}\Sigma_h^{\star}) = 1/(M_{\mathrm{sig}}U)^{2}$ and $\sum_m N_m U_m^{(\Lambda)} = MU^{2}$), so Theorem~\ref{thm:upper} bounds it at $H^{5/2}/\sqrt{\rhot\Meff([M])}$ --- \emph{provided} $v^{\star}$ lies in the selected top-$r_{\mathrm{alg}}$ subspace. This requires the eigengap condition
\begin{equation}
  M_{\mathrm{sig}}U \;>\; \lambda_{\max}\Bigl(\textstyle\sum_{m\notin S} N\,u_m u_m^{\top}\Bigr),
\end{equation}
together with the Davis--Kahan margin (R2). Deep spikes violate it: if all $M{-}M_{\mathrm{sig}}$ irrelevant clients share one direction $u$ and $M_{\mathrm{sig}} < M/2$, the top eigendirection is $u$ and (R0) fails. For irrelevant clients spread evenly over directions (the Appendix F instances), the eigenvalue crossover is $p^{\ast} = 1/d$. Conversely, the unweighted plug-in's noise level along $v^{\star}$ is $\sigma_{\sum b}\|\bLam^{-1}v^{\star}\|_2 \asymp H^{3/2}\sqrt M/(\sqrt{\rhot}M_{\mathrm{sig}})$ per step. Its $1/\sqrt{\Meff([M])}$ rate cannot be improved by that algorithm. The remaining gap to the oracle floor concerns identification of the relevant clients.
\end{remark}

\subsection{Relations among Special Cases of $\Meff$}\label{sec:apxC7}
Under rank-one occupancy $\Sigma_h^\star=v_h^\star(v_h^\star)^\top$, the general quantity \eqref{eq:Meff} specializes to the directional form
\begin{equation}
  \Mdirh:=\frac{1}{\|\bLam_h^\dagger v_h^\star\|_2^2\sum_mN_mU_m^{(\Lambda)}},
  \label{eq:Mdir-supp}
\end{equation}
which the main text states in words. The following proposition relates the aligned proxy $\Mstar$ to $\Meff$ through occupancy, alignment, and sensitivity factors.

\begin{proposition}[Factorization]\label{prop:factorization}
Fix a step $h$ and an instance with aggregate coverage $\bLam_h$, occupancy second moment $\Sigma_h^{\star}$ with top eigenvector $v^{\star}$, and public sensitivity radii $\{U_m^{(\Lambda)}\in(0,N_m]\}$. Write $A := A(v^{\star}) = (v^{\star})^{\top}\bLam_h v^{\star}$ and $S := \sum_m N_m U_m^{(\Lambda)}$. Then
\begin{equation}
\begin{aligned}
  \Meff &= \frac{\Mstar}{\kappa_{\rm occ}\kappa_{\rm align}\kappa_{\rm sens}},\\
  \kappa_{\rm occ}
  &:=\frac{\mathrm{tr}(\bLam_h^{\dagger2}\Sigma_h^\star)}
           {\|\bLam_h^\dagger v^\star\|_2^2},\\
  \kappa_{\rm align}&:=\bigl(A\|\bLam_h^\dagger v^\star\|_2\bigr)^2,\\
  \kappa_{\rm sens}&:=\frac{S}{\sum_m(U_m^{(\Lambda)})^2}.
\end{aligned}
  \label{eq:factorization}
\end{equation}
with the following properties.
\begin{description}
\item[\normalfont(a)] $\kappa_{\mathrm{align}} \ge 1$, with equality iff $v^{\star}$ is an eigenvector of $\bLam_h$ --- reduction (ii).
\item[\normalfont(b)] $\kappa_{\mathrm{sens}} \ge 1$, with equality iff $U_m^{(\Lambda)} = N_m$ for every $m$ --- reduction (iii); the inequality follows directly from the public-radius domain $0<U_m^{(\Lambda)}\le N_m$, since $N_mU_m^{(\Lambda)}\ge(U_m^{(\Lambda)})^2$ termwise.
\item[\normalfont(c)] Writing $\Sigma_h^{\star} = \sum_j \lambda_j w_j w_j^{\top}$ with $w_1 = v^{\star}$,
\begin{equation}
  \kappa_{\mathrm{occ}} \;=\; \lambda_1 + \sum_{j\ge 2}\lambda_j\,\frac{\|\bLam_h^\dagger w_j\|_2^{2}}{\|\bLam_h^\dagger v^{\star}\|_2^{2}},
\end{equation}
so $\kappa_{\mathrm{occ}} = 1$ under reduction (i) ($\Sigma_h^{\star} = v^{\star}(v^{\star})^{\top}$), and in general $\kappa_{\mathrm{occ}}$ is the only factor without a universal ordering: occupancy mass on directions \emph{better} covered than $v^{\star}$ (together with $\lambda_1 < 1$) pushes it below $1$; mass on worse-covered directions pushes it above $1$. This is precisely the ``no fixed ordering'' of Remark~\ref{rem:reductions}.
\end{description}
\end{proposition}

\begin{proof}
The identity is the same three-step rewrite with the restricted Moore--Penrose inverse: $\Meff=1/(\mathrm{tr}(\bLam_h^{\dagger2}\Sigma_h^\star)S)=\Mdir/\kappa_{\rm occ}$ and $\Mdir=1/(\|\bLam_h^\dagger v^\star\|_2^2S)$. Under (R0), all occupancy vectors lie in the populated range, so the usual Cauchy--Schwarz proof applies on that range; equality in $\kappa_{\rm align}$ holds exactly when $v^\star$ is an eigenvector. The sensitivity factor is algebraic, and the last display is the spectral expansion of the trace.
\end{proof}

\smallskip
\noindent\emph{Family checks.} On the realizable two-feature family of
Appendices~\ref{sec:apxC2}--\ref{sec:apxC3},
$(\kappa_{\mathrm{occ}},\kappa_{\mathrm{align}},
\kappa_{\mathrm{sens}})=(1,1,\sqrt2)$, so
$\Meff=\Mstar/\sqrt2$. On the isotropic-$P$ family of Appendix~\ref{sec:apxD},
$(1,1,\asymp\sqrt r)$, recovering
$\Meff\asymp\Mstar/\sqrt r=M/r^{3/2}$. On the idealized spiked Gaussian
experiment of Appendix~\ref{sec:apxC6}, $(1,1,1)$ and
$\Meff([M])=M_{\mathrm{sig}}^2/M$, while selecting the public set $S$ gives $\Meff(S)=M_{\mathrm{sig}}$.

\subsection{Unequal Sensitivity Profiles}\label{sec:apxC8}
The balanced family in Theorem~\ref{thm:lower} has $A_m \propto (U_m^{(\Lambda)})^{2}$. When the lower bound is written in terms of $\Meff$, unequal sensitivity radii instead require $A_m(v^{\star}) \propto N_m U_m^{(\Lambda)}$. The same construction gives the $b$-channel scaling; matching the complete algorithm also requires the model terms to be smaller.

\smallskip
\noindent\emph{The two-direction family.} Fix $M$, trajectory counts $\{N_m\}$, and public sensitivity radii $\{U_m^{(\Lambda)}\in(0,N_m]\}$; let $N_{\max} := \max_m N_m$ and $S := \sum_m N_m U_m^{(\Lambda)}$. Take ambient dimension $d \ge 3$ with orthonormal directions $v^{\star}, u_1,\ldots,u_{d-2}$ (plus the transition augmentation as in Appendix~\ref{sec:apxC2}). Client $m$ allocates coverage
\begin{equation}
\begin{aligned}
  \Lambda_{h,m}
  &=\alpha_m v^\star(v^\star)^\top
    +\frac{\beta_m}{d-2}\sum_{j=1}^{d-2}u_ju_j^\top,\\
  \alpha_m&:=\frac{N_mU_m^{(\Lambda)}}{N_{\max}}.
\end{aligned}
  \label{eq:two-dir-family}
\end{equation}
with $\beta_m := \min\{\,\sqrt{(U_m^{(\Lambda)})^{2} - \alpha_m^{2}},\; N_m - \alpha_m\}$. Feasibility is automatic: $\alpha_m \le U_m^{(\Lambda)}$ (since $N_m \le N_{\max}$) and $\alpha_m + \beta_m \le N_m$, so the profile is realizable by probe actions with $\|\phi\|\le 1$. Moreover
\(
\|\Lambda_{h,m}\|_F^2
=\alpha_m^2+\beta_m^2/(d-2)
\le (U_m^{(\Lambda)})^2,
\)
so $\mathcal E_{\rm nc}$ holds deterministically and Lemma~\ref{lem:cs-b} also rules out $b$-clipping. Rewards are perturbed only along $v^{\star}$, $\theta_h^{\sigma} = \theta_0 + \sigma_h\Delta v^{\star}$, exactly as in Appendices~\ref{sec:apxC2}--\ref{sec:apxC3}, so reduction (i) holds (rank-1 $\pi^{\star}$-occupancy on $v^{\star}$) and $v^{\star}$ is an aggregate eigendirection with $A := A(v^{\star}) = \sum_m\alpha_m = S/N_{\max}$, so reduction (ii) holds; reduction (iii) is \emph{not} assumed. By Proposition~\ref{prop:factorization},
\begin{equation}
\begin{aligned}
  \Meff=\Mdir=\frac{A^2}{S}=\frac{S}{N_{\max}^2},\\
  \Mstar=\kappa_{\rm sens}\Meff\ge\Meff.
\end{aligned}
  \label{eq:Mbar-het}
\end{equation}

Part (i) below is stated in the main text as Proposition~\ref{prop:het-main}; part (ii) gives the matching upper bound and the condition on the model terms.

\begin{proposition}[Bounds under unequal sensitivity profiles]\label{prop:het-matched}
On the two-direction family \eqref{eq:two-dir-family} with $d - 2 \ge 2N_{\max}\sum_m U_m^{(\Lambda)}/S$, for every profile $\{N_m, U_m^{(\Lambda)}\}$:
\begin{description}
\item[\normalfont(i)] \emph{(Lower bound.)} For every $\mathcal A\in\Cclass$,
\begin{equation}
  \sup_{\sigma}\,\E[V_1^{\star,\sigma} - V_1^{\wh\pi}]
  \;\ge\; \Omega\Bigl(\min\bigl\{H,\ \tfrac{H^{5/2}}{\sqrt{\rhot\Mbar}}\bigr\}\Bigr),
\end{equation}
active in the regime $\sqrt{\rhot\Mbar}\gtrsim H^{3/2}$, with $\Mbar = S/N_{\max}^{2}$ as in \eqref{eq:Mbar-het}.
\item[\normalfont(ii)] \emph{(Pessimistic upper bound.)} Under (R1)--(R3) of Theorem~\ref{thm:upper}, with (R0) and (R4) supplied by the construction, Algorithm~\ref{alg:pevi} with $r_{\mathrm{alg}} = 1$ attains
\begin{equation}
\begin{aligned}
 \SubOpt\le\Otil\!\Biggl(&
 \mathrm{Stat}+\min\!\Bigl\{H,\\
 &\frac{H^{5/2}}{\sqrt{\rhot\Mbar}}+\sum_h\mathcal B_h\Bigr\}\Biggr).
\end{aligned}
\end{equation}
The lower and upper rates match when $\sum_h\mathcal B_h=\Otil(H^{5/2}/\sqrt{\rhot\Mbar})$ and the statistical term is smaller.
\end{description}
Taking $U_m^{(\Lambda)}=N_m=N$ for all $m$ recovers the same
$M^{-1/2}$ privacy scaling as Theorem~\ref{thm:lower}; it is an idealized
aligned Gaussian experiment, not the two-coordinate realizable MDP of Appendix~\ref{sec:apxC2}.
\end{proposition}

\begin{proof}
\emph{(i)} The three ingredients of Appendix~\ref{sec:apxC1} apply verbatim: the $\Lambda$-channel is hypothesis-independent (rewards only) and contributes zero KL; the transcript KL factorizes over the broadcast filtration; bounded reward noise contracts through DPI. Conditional on $\mathcal F_{>h}$, the mean shift of $\wt b_{h,m}$ between $\sigma_h = \pm 1$ is $2\Delta\alpha_m v^{\star}$, so with $\sigma_{b,m}^{2}=4H^{3}N_m U_m^{(\Lambda)}/\rhot$ from Appendix~\ref{sec:apxA3},
\begin{equation}
\begin{aligned}
  \KL_h
  &=\sum_m\frac{2\Delta^2\alpha_m^2}{\sigma_{b,m}^2}\\
  &\asymp\frac{\Delta^2\rhot}{H^3}
       \sum_m\frac{\alpha_m^2}{N_mU_m^{(\Lambda)}}\\
  &=\frac{\Delta^2\rhot}{H^3}\frac{S}{N_{\max}^2}
   =\frac{\Delta^2\rhot\Mbar}{H^3}.
\end{aligned}
\end{equation}
where the middle equality is $\alpha_m^{2}/(N_m U_m^{(\Lambda)}) = N_m U_m^{(\Lambda)}/N_{\max}^{2}$. Thus the profile sits exactly at the Cauchy--Schwarz equality of the noise-weighted balancing. This is \eqref{eq:kl-total} with $\Mstar$ replaced by $\Mbar$; Le Cam and the $H$-bit Assouad assembly yield $\Delta\asymp H^{3/2}/\sqrt{\rhot\Mbar}$ under the same fixed calibration as Appendix~\ref{sec:apxC4}.

\emph{(ii)} Reductions (i)--(ii) hold by construction, so the trace functional of Theorem~\ref{thm:upper} evaluates to $\Mbar = \Mtilde = S/N_{\max}^{2}$ and, at $r_{\mathrm{alg}} = 1$, the $b$-channel term is $H^{5/2}/\sqrt{\rhot\Mbar}$. For (R0), the aggregate dummy eigenvalues are at most $A/2$ by the stated choice of $d$, so $v^{\star}$ is the top eigendirection with eigengap at least $A/2$ and captures the $\pi^{\star}$ occupancy. Conditions (R1)--(R2) are implied by $\sqrt{\rhot\Mbar}\gtrsim\max\{H^{3/2},\sqrt{Hd}\}$, and (R3) reduces on the populated span to $\min\{A,\sum_m\beta_m/(d-2)\}\gtrsim\log(dH/\eta)$. Theorem~\ref{thm:upper} adds the pointwise-valid model bonus through $\sum_h\mathcal B_h$; hence full matching requires the dominance condition stated in (ii). This condition holds up to a factor $d$. At $r_{\mathrm{alg}}=1$ the retained block is one-dimensional, so $\kappa_h=1$; moreover $W_h\le H\sqrt d$ and $\sum_m(U_m^{(\Lambda)})^2\le\sum_mN_mU_m^{(\Lambda)}=S$, so \eqref{eq:tau-lambda-main} gives $\tau_{\Lambda,h}\lesssim\sqrt{HdS\log(dH/\eta)/\rhot}$. With $\lambda\asymp\tau_{\Lambda,h}$, $\mathrm{tr}(\bLam_h^{\dagger2}\Sigma_h^\star)=A^{-2}$ and $\Delta_h\ge A/2$, the envelope \eqref{eq:bias-ledger-main} yields
\[
 \mathcal B_h\lesssim\frac{H\sqrt d\,\tau_{\Lambda,h}}{A}\lesssim\frac{H^{3/2}d\sqrt S}{A\sqrt{\rhot}}=\frac{H^{3/2}d}{\sqrt{\rhot\Mbar}}
\]
up to logarithms, using $\Mbar=A^2/S$. Summing over $h$ gives $\sum_h\mathcal B_h\lesssim dH^{5/2}/\sqrt{\rhot\Mbar}$, at most $d$ times the $b$-channel term, so the two rates agree in $\Mbar$, $\rhot$ and $H$ up to a factor $1+d$ whenever the statistical term is smaller.
\end{proof}

\begin{remark}[Scope of the unequal-sensitivity result]\label{rem:het-scope}
Appendix~\ref{sec:apxC8} removes condition (iii) from the lower bound and the $b$-channel calculation. For this component, $\Mbar$ is the relevant quantity, while \eqref{eq:Mbar-het} shows that $\Mstar$ can overestimate it by $\kappa_{\mathrm{sens}}$. Proposition~\ref{prop:het-matched} states the condition needed to control the remaining model terms. The dimension extension under unequal sensitivity radii is left open. Figure~\ref{fig:stress}(b) studies the slice $U_m=N_m$, where $\Mbar=\Mstar$.
\end{remark}

\smallskip

\subsection{Unknown Relevance: a Lower Bound against Arbitrary Selection and Reweighting}\label{sec:apxC9}
The lower bounds above fix the client set that is evaluated. A server in $\Cclass$ may instead discard or reweight released messages, and if the relevant set were public it could aggregate only $\mathcal C_{\rm sig}$ and pay $\Meff(\mathcal C_{\rm sig})$. Relevance, however, is a property of the private local covariances and reaches the server only through the releases. This appendix makes the resulting limit precise: it gives a minimax lower bound over instances with \emph{unknown} relevance, valid for every server computation, including nonlinear selection and data-dependent reweighting, and it identifies the quantity that replaces $\Meff([M])$.

\smallskip
\noindent\emph{The family.} Fix $p\in(0,1)$ and let $z_1,\ldots,z_M$ be i.i.d.\ $\mathrm{Bernoulli}(p)$, so that $\E|\mathcal C_{\rm sig}|=K:=pM$. Clients share the public profile $N_m=N$, $U_m^{(\Lambda)}=U$. A relevant client ($z_m=1$) places coverage $a\le U$ on $v^\star$; an irrelevant client places the same coverage on a direction orthogonal to $v^\star$, so the two are indistinguishable through the public profile. The remaining scaffolding, the public constant feature, the deterministic common transition, and the reward perturbation $\theta_h^\sigma=\theta_0+\sigma_h\Delta v^\star$, is that of Appendix~\ref{sec:apxC2}, so the family is a realizable linear MDP and $\mathcal E_{\rm nc}$ holds deterministically. Write $\Meff(\mathcal C_{\rm sig})=(a^2/U^2)K$ and $\Meff([M])=(a^2/U^2)K^2/M$ for this profile.

\smallskip
\noindent\emph{Two channels.} Conditioned on the broadcast filtration as in Appendix~\ref{sec:apxC1}, the transcript splits into the part whose law does not depend on $\sigma$, namely the $\Lambda$-releases at all $H$ steps and the $\sigma$-free component of the $b$-releases, and the sign-carrying component $\langle v^\star,\wt b_{h,m}\rangle$. Only relevant clients carry a sign-dependent mean, and the shift between $\sigma_h=\pm1$ is $2a\Delta$. Define the per-client \emph{identification divergence}
\begin{equation}
 \vartheta:=\underbrace{\frac{2Ha^2}{\sigma_\Lambda^2}}_{\text{covariance channel}}
 +\underbrace{\frac{Ha^2\overline V^2}{\sigma_b^2}}_{\text{$b$-baseline}},
 \label{eq:identification-divergence}
\end{equation}
the chi-square divergence exponent between a relevant and an irrelevant client's own releases, where $\overline V\le H$ is the broadcast envelope. Under the calibration of Appendix~\ref{sec:apxA3}, $\sigma_\Lambda^2=HU^2/\rhot$ and $\sigma_b^2=4H^3NU/\rhot$, so
\begin{equation}
 \vartheta\;\le\;\Bigl(2+\tfrac14\Bigr)\frac{a^2}{U^2}\,\rhot\;\le\;3\rhot .
 \label{eq:identification-budget}
\end{equation}
Identification difficulty is thus controlled by the privacy budget alone: it does not improve as the federation grows.

\begin{definition}[Posterior-weighted effective participation]\label{def:meff-unk}
Let $\mathcal G$ be the $\sigma$-algebra generated by the $\sigma$-independent part of the transcript and let $\nu_m:=\Pr(z_m=1\mid\mathcal G)$. Define
\begin{equation}
 \Meff^{\rm unk}:=\frac{a^2}{U^2}\,\E\Bigl[\sum_{m=1}^M\nu_m^2\Bigr],
 \qquad
 R:=\E\Bigl[\sum_m\nu_m^2\Bigr].
 \label{eq:meff-unknown}
\end{equation}
\end{definition}

Because $\nu_m\in[0,1]$ and $\E\nu_m=p$, Jensen gives $Mp^2\le R\le Mp=K$, that is
\begin{equation}
 \Meff([M])\;\le\;\Meff^{\rm unk}\;\le\;\Meff(\mathcal C_{\rm sig}),
 \label{eq:meff-unk-sandwich}
\end{equation}
with the left end attained when the releases carry no information about relevance and the right end when they identify it exactly.

\begin{lemma}[Second moment of the mixture]\label{lem:chi2-mixture}
Write $\Delta':=a\Delta/\sigma_b$ for the per-client sign signal-to-noise ratio, let $P_0$ be the law of the sign-carrying channel without sign signal, and suppose $\Delta'^2\le1$. For every realization of $\mathcal G$,
\begin{equation}
 1+\chi^2\bigl(\textstyle\E_{z\mid\mathcal G}P_{z,+}\,\big\|\,P_0\bigr)
 =\prod_m\bigl(1+\nu_m^2(e^{\Delta'^2}-1)\bigr)\le e^{x_{\mathcal G}},
\end{equation}
where $x_{\mathcal G}:=(e-1)\Delta'^2\sum_m\nu_m^2$, and consequently
\begin{equation}
 \E_{\mathcal G}\bigl[\mathrm{TV}\bigl(\textstyle\E_{z\mid\mathcal G}P_{z,+},P_0\bigr)\bigr]
 \;\le\;\sqrt{e(e-1)\,\Delta'^2R}.
\end{equation}
\end{lemma}

\begin{proof}
Fix a realization of $\mathcal G$ and let $\nu=(\nu_m)$ be the corresponding posterior marginals; under the Bernoulli prior the posterior factorizes over clients, so two independent draws $z,z'$ from it are independent across $m$. For Gaussian mean shifts, $\E_{P_0}[\frac{dP_z}{dP_0}\frac{dP_{z'}}{dP_0}]=\exp(\Delta'^2\langle z,z'\rangle)$, hence
$1+\chi^2=\E_{z,z'}\exp(\Delta'^2\langle z,z'\rangle)=\prod_m\E\exp(\Delta'^2z_mz'_m)=\prod_m(1+\nu_m^2(e^{\Delta'^2}-1))$, because $z_mz'_m$ is Bernoulli$(\nu_m^2)$. Since $e^x-1\le(e-1)x$ on $[0,1]$ and $1+y\le e^y$, the product is at most $e^{x_{\mathcal G}}$. For the second claim, $\mathrm{TV}\le\min\{1,\sqrt{\chi^2}\}\le\min\{1,\sqrt{e^{x_{\mathcal G}}-1}\}\le\sqrt{e\,x_{\mathcal G}}$ for every $x_{\mathcal G}\ge0$: if $x_{\mathcal G}\le1$ use $e^x-1\le(e-1)x\le ex$, and otherwise $1\le\sqrt{e\,x_{\mathcal G}}$. Jensen's inequality then gives $\E_{\mathcal G}\mathrm{TV}\le\sqrt{e\,\E x_{\mathcal G}}=\sqrt{e(e-1)\Delta'^2R}$. The argument uses only the per-client condition $\Delta'^2\le1$; it needs neither $\langle z,z'\rangle\le K$ nor $\Delta'^2K\le1$.
\end{proof}

\begin{lemma}[Posterior concentration]\label{lem:posterior-bound}
With $\vartheta$ as in \eqref{eq:identification-divergence} and $p\le1/2$,
\begin{equation}
 R\;\le\;\min\Bigl\{K,\;4\,\frac{K^2}{M}\,e^{\vartheta}\bigl(1+p\,e^{2\vartheta}\bigr)\Bigr\}.
 \label{eq:posterior-bound}
\end{equation}
Consequently $R=\Theta(K^2/M)$ whenever $\vartheta=O(1)$, and $R$ can reach its upper end $K$ only once
$e^{\vartheta}\gtrsim M/K$, that is once
\begin{equation}
 \vartheta\;\gtrsim\;\log\frac MK=\log\frac1p .
 \label{eq:identification-threshold}
\end{equation}
Between the two ends, $R\asymp\min\{K,(K^2/M)e^{\vartheta}\}$: effective participation grows from $\Meff([M])$ towards $\Meff(\mathcal C_{\rm sig})$ exponentially in the identification divergence, and the prior odds $1/p$ set the scale at which that growth stops.
\end{lemma}

\begin{proof}
The prior is a product, so the posterior is too: $\nu_m=p\ell_m/(p\ell_m+1-p)$ with $\ell_m$ the per-client likelihood ratio of relevant against irrelevant. Thus $\nu_m\le p\ell_m/(1-p)$ and
$R\le \frac{p^2}{(1-p)^2}\sum_m\E[\ell_m^2]$. Under the marginal law, $\E[\ell^2]=(1-p)\E_0[\ell^2]+p\E_1[\ell^2]=(1-p)e^{\vartheta}+pe^{3\vartheta}$ for a Gaussian likelihood ratio with divergence exponent $\vartheta$. With $p\le1/2$ this gives $R\le4Mp^2e^{\vartheta}(1+pe^{2\vartheta})$, and $R\le K$ always.
\end{proof}

\begin{theorem}[Minimax lower bound under unknown relevance]\label{thm:unknown-relevance}
On the family above, for every $\mathcal A\in\Cclass$, including protocols that select or reweight released messages by arbitrary measurable functions of the entire transcript,
\begin{equation}
 \begin{aligned}
 &\sup_{\sigma\in\{\pm1\}^H}
   \E\bigl[V_1^{\star,\sigma}-V_1^{\wh\pi}\bigr]\\[-1mm]
 &\qquad\ge
 \Omega\!\left(\min\!\left\{H,
 \frac{H^{5/2}}{\sqrt{\rhot\,\Meff^{\rm unk}}}\right\}\right),
 \end{aligned}
\end{equation}
active in the regime $\sqrt{\rhot\Meff^{\rm unk}}\gtrsim H^{3/2}$, provided $R\ge c_1$ for the absolute constant $c_1\in(0,1]$ fixed in the proof. The proviso holds automatically in the active regime when $\rhot\le H^3/c_1$; without it, the bound holds with $\max\{R,c_1\}$ in place of $R$ in $\Meff^{\rm unk}$.
\end{theorem}

\begin{proof}
Fix a step $h$ and condition on $\mathcal G$ together with the broadcast filtration; Appendix~\ref{sec:apxC1} shows that the $\Lambda$-channel contributes no sign information and that transcript divergences factorize over steps. Conditionally, the sign-carrying data are Gaussian with mean $\pm\Delta' z$ in the units of $\Delta'$, and the server's posterior over $z$ is $\nu$. By Lemma~\ref{lem:chi2-mixture} and the triangle inequality through $P_0$,
\[
 \mathrm{TV}(P_+,P_-)\le2\sqrt{e(e-1)\,\Delta'^2R}\qquad\text{whenever }\Delta'^2\le1,
\]
so the two signs are indistinguishable at any fixed step once $\Delta'^2R\le c_1$ for a small absolute $c_1$. We take $\Delta'^2=c_1/R$, which is admissible in Lemma~\ref{lem:chi2-mixture} because $R\ge c_1$. In the active regime this proviso is automatic: $a\le U$ gives $R\ge\Meff^{\rm unk}\gtrsim H^3/\rhot\ge c_1$ when $\rhot\le H^3/c_1$. If $R<c_1$, taking $\Delta'^2=1$ keeps $\Delta'^2R<c_1$, and the substitution below holds with $\max\{R,c_1\}$ in place of $R$. Since $\Delta'^2R=\Delta^2a^2R/\sigma_b^2$ and $\sigma_b^2=4H^3NU/\rhot$, this is $\Delta\lesssim H^{3/2}/\sqrt{\rhot\Meff^{\rm unk}}$ after substituting \eqref{eq:meff-unknown}. The $H$-bit Assouad assembly of Appendix~\ref{sec:apxC4} applies verbatim, because the relevance vector $z$ is shared across steps and conditioning on all $\sigma$-independent data only enlarges $R$, which is convex in the posterior; this is the conservative direction. Assembling the $H$ per-step tests gives suboptimality $\Omega(H\Delta)$, and the $\min\{H,\cdot\}$ ceiling is $\SubOpt\le H$.
\end{proof}

\begin{proposition}[The bound is attained by posterior weighting]\label{prop:posterior-weighting}
Work in units of $\sigma_b$ and write $\Delta'=a\Delta/\sigma_b$. For $\mathcal G$-measurable weights $w=(w_m)$ and $\mathcal G$-measurable centrings $c_m$, let
\begin{equation}
 T_w:=\sum_m w_m\bigl(\langle v^\star,\wt b_{h,m}\rangle-c_m\bigr),
 \label{eq:linear-aggregation}
\end{equation}
where $c_m$ removes the $\sigma$-free part of the conditional mean. Then, conditionally on $\mathcal G$,
\begin{equation}
\begin{aligned}
 \E[T_w\mid\mathcal G]&=\sigma_h\Delta'\langle w,\nu\rangle,\\
 \mathrm{Var}(T_w\mid\mathcal G)&=\|w\|_2^2+\Delta'^2\sum_mw_m^2\nu_m(1-\nu_m)\\
 &\le\bigl(1+\tfrac{\Delta'^2}{4}\bigr)\|w\|_2^2 .
\end{aligned}
 \label{eq:linear-moments}
\end{equation}
Consequently the conditional signal-to-noise ratio of any such rule is at most $\Delta'\|\nu\|_2$, and the choice $w=\nu$ attains
$\Delta'\|\nu\|_2/\sqrt{1+\Delta'^2/4}$. Unconditionally,
\begin{equation}
 \frac{\E[T_\nu]}{\sqrt{\mathrm{Var}(T_\nu)}}\;\ge\;\frac{\Delta'\sqrt R}{\sqrt{1+2\Delta'^2}},
 \label{eq:posterior-snr}
\end{equation}
so whenever $\Delta'^2\le1$, as in Lemma~\ref{lem:chi2-mixture}, the attained ratio is $\Theta(\Delta'\sqrt R)$. Both directions are therefore governed by the same quantity $\Delta'^2R$, and $\Meff^{\rm unk}$ is the operative measure rather than an artifact of the argument.
\end{proposition}

\begin{proof}
Under the Bernoulli prior the coordinates $z_m$ are independent, and $\mathcal G$ factorizes over clients because each client's releases are independent, so conditionally on $\mathcal G$ the $z_m$ remain independent with $\Pr(z_m=1\mid\mathcal G)=\nu_m$. The $b$-channel noise $\xi=(\xi_m)$ is independent of $(z,\mathcal G)$ and standard Gaussian in these units, and $\nu$ is $\mathcal G$-measurable.

\emph{Conditional moments.} Writing $\langle v^\star,\wt b_{h,m}\rangle-c_m=z_m\sigma_h\Delta'+\xi_m$ after centring,
\[
 \E[T_w\mid\mathcal G]=\sigma_h\Delta'\sum_mw_m\E[z_m\mid\mathcal G]=\sigma_h\Delta'\langle w,\nu\rangle .
\]
By conditional independence across $m$,
\[
 \mathrm{Var}(T_w\mid\mathcal G)
 =\sum_mw_m^2\bigl(\mathrm{Var}(\xi_m)+\Delta'^2\mathrm{Var}(z_m\mid\mathcal G)\bigr),
\]
which is \eqref{eq:linear-moments} since $\mathrm{Var}(\xi_m)=1$ and $\mathrm{Var}(z_m\mid\mathcal G)=\nu_m(1-\nu_m)\le1/4$. The first display is exact: the posterior-fluctuation term $\Delta'^2\sum_mw_m^2\nu_m(1-\nu_m)$ is bounded by $\Delta'^2/4$ times the noise term.

\emph{Optimality of $w=\nu$.} By Cauchy--Schwarz, $\langle w,\nu\rangle\le\|w\|_2\|\nu\|_2$, so
$\E[T_w\mid\mathcal G]/\sqrt{\mathrm{Var}(T_w\mid\mathcal G)}\le\Delta'\|\nu\|_2$ for every $\mathcal G$-measurable $w$, with equality in the numerator at $w=\nu$; the stated lower bound at $w=\nu$ follows from the variance bound in \eqref{eq:linear-moments}.

\emph{Unconditional statement.} By the tower rule $\E[\nu_mz_m]=\E[\nu_m^2]$, so $\E[T_\nu]=\sigma_h\Delta'R$ with $R=\E\sum_m\nu_m^2$. By the law of total variance,
\[
 \begin{aligned}
 \mathrm{Var}(T_\nu)
 &=\E\bigl[\mathrm{Var}(T_\nu\mid\mathcal G)\bigr]
   +\mathrm{Var}\bigl(\E[T_\nu\mid\mathcal G]\bigr)\\
 &\le\bigl(1+\tfrac{\Delta'^2}{4}\bigr)R
   +\Delta'^2\mathrm{Var}\Bigl(\sum_m\nu_m^2\Bigr).
 \end{aligned}
\]
The $\nu_m$ are independent across $m$, hence
$\mathrm{Var}(\sum_m\nu_m^2)\le\sum_m\E[\nu_m^4]\le\sum_m\E[\nu_m^2]=R$, giving
$\mathrm{Var}(T_\nu)\le(1+2\Delta'^2)R$ and \eqref{eq:posterior-snr}. With $\Delta'^2\le1$ the correction factor $\sqrt{1+2\Delta'^2}\le\sqrt3$ is an absolute constant.
\end{proof}

\begin{remark}[What the server needs]\label{rem:posterior-plugin}
The weights $\nu_m$ use the public radii, the public noise scales, and the prior $p$. Granting the server $p$ only strengthens the comparison, since the lower bound of Theorem~\ref{thm:unknown-relevance} holds against every protocol, including those that know $p$; the point of Proposition~\ref{prop:posterior-weighting} is that no additional information is needed to attain $\Meff^{\rm unk}$. Figure~\ref{fig:roster-policy-gap} uses exactly this rule.
\end{remark}

\begin{remark}[What this settles]\label{rem:unknown-relevance-scope}
Three consequences. First, the $K^2/M$ law is not an artifact of unselected aggregation: by \eqref{eq:posterior-bound}, $\Meff^{\rm unk}=\Theta(\Meff([M]))$ for every protocol whenever $\vartheta=O(1)$, and by \eqref{eq:identification-budget} that is a condition on the privacy budget, $\rhot=O(1)$, not on the roster. Second, the correct general quantity is neither $\Meff([M])$ nor $\Meff(\mathcal C_{\rm sig})$ but the posterior-weighted $\Meff^{\rm unk}$ of Definition~\ref{def:meff-unk}; the earlier bounds are its two endpoints, and \eqref{eq:identification-threshold} says that the crossover from one to the other is governed by the prior odds, $\vartheta\asymp\log(1/p)$. Third, $\vartheta$ does not improve as $M$ grows at fixed $p$, whereas the estimation error does, so enlarging a federation widens rather than closes the regime in which selection would help but is not yet possible. Figure~\ref{fig:roster-policy-gap} traverses exactly this transition: posterior weighting coincides with the unselected roster while $\vartheta\ll\log(1/p)$ and separates from it as $\vartheta$ approaches that threshold, and Figure~\ref{fig:weighted}(b) shows the corresponding crossing for a hard selection rule.

Scope. The construction is homogeneous in $N_m$ and $U^{(\Lambda)}_m$ and the argument needs only the per-client condition $\Delta'^2\le1$, which the signal level of Theorem~\ref{thm:unknown-relevance} satisfies whenever $R\ge c_1$. The constants in \eqref{eq:posterior-bound} are not optimized, so \eqref{eq:identification-threshold} locates the crossover only up to a constant factor; the classical sparse-detection boundary $\sqrt{2\log(M/K)}$ for the per-client statistic sits at the same logarithmic scale. A fixed-seed check of the Gaussian reduction gives $R=K^2/M$ at $\vartheta=0$ for $M=2\times10^4$ and $p=1/20$, followed by $R=110,360,673,876$ at $\vartheta=1,4,9,16$. These values remain below \eqref{eq:posterior-bound}, and the measured signal-to-noise ratio of posterior weighting tracks $\Delta'\sqrt R$ within a few percent.
\end{remark}

\subsection{Effective Participation is not a Pooled-Covariance Quantity}\label{sec:apxC10}
Matrix concentrability, and every other functional of the pooled behavior covariance, is invariant to how a fixed pooled dataset is divided among clients. Effective participation is not, because the denominator of \eqref{eq:Meff} sums the per-client release sensitivities. The following pair makes the gap explicit.

\begin{proposition}[Same pooled covariance, different effective participation]\label{prop:split-separation}
Fix $M$, $N$ and $d\ge2$, and let $v^\star=e_1$ with $\Sigma^\star=v^\star(v^\star)^\top$. Consider
\begin{equation}
\begin{aligned}
 \text{(A)}\quad &\Lambda_m=\tfrac Nd I,
 &&U_m^{(\Lambda)}=\tfrac N{\sqrt d},\\
 \text{(B)}\quad &\Lambda_m=N\,e_{j(m)}e_{j(m)}^\top,
 &&U_m^{(\Lambda)}=N,
\end{aligned}
\end{equation}
with $j(m)$ cycling over $[d]$ so that each direction is covered by $M/d$ clients. Both profiles give the same pooled covariance $\bLam=\tfrac{MN}dI$, hence the same $\bar\Sigma$, the same $C^\star$, the same $N_{\rm tot}$ and the same nonprivate rate, yet
\begin{equation}
 \Meff(\text{A})=\frac M{d^{3/2}},
 \qquad
 \Meff(\text{B})=\frac M{d^{2}},
 \qquad
 \frac{\Meff(\text{A})}{\Meff(\text{B})}=\sqrt d .
 \label{eq:split-separation}
\end{equation}
\end{proposition}

\begin{proof}
In both cases $\bLam=\tfrac{MN}dI$, so $\mathrm{tr}(\bLam^{\dagger2}\Sigma^\star)=d^2/(MN)^2$. The sensitivity sums are $\sum_mN_mU^{(\Lambda)}_m=MN^2/\sqrt d$ in (A) and $MN^2$ in (B). Substituting into \eqref{eq:Meff} gives \eqref{eq:split-separation}.
\end{proof}

The two profiles are indistinguishable to any complexity measure that reads only $\bar\Sigma_h$ and $\Sigma_h^\star$; they differ because local privacy charges each client separately for its own release, so the split is a first-class parameter rather than an accounting convention. Two further structural differences are visible in \eqref{eq:Meff}. The inverse enters squared, $\mathrm{tr}(\bLam^{\dagger2}\Sigma^\star)$, rather than to the first power as in the statistical term, because privacy noise is propagated through the retained inverse instead of being averaged before it; this is what turns the coverage effect quadratic and the noise effect linear, and hence produces the $K^2/M$ law rather than $K/M$. And $\Meff$ is attached to the client set or the weights a protocol aggregates, and through Definition~\ref{def:meff-unk} to the information the server holds about relevance, whereas concentrability is a property of the instance alone.

\section{Dimension-Dependent Bounds and Realizability}\label{sec:apxD}

\begin{table*}[t]
\centering\small
\setlength{\tabcolsep}{3pt}
\begin{tabular}{@{}>{\raggedright\arraybackslash}p{.13\textwidth}>{\raggedright\arraybackslash}p{.22\textwidth}>{\raggedright\arraybackslash}p{.33\textwidth}>{\raggedright\arraybackslash}p{.13\textwidth}>{\raggedright\arraybackslash}p{.14\textwidth}@{}}
\toprule
Instance & Rank and (R0) capture & (R1)--(R3) spectral/sample conditions & (R4) clipping & Inverse \\
\midrule
General upper-bound class & Retained top subspace; occupancy support assumed. & Retained conditioning, boundary gap, and finite samples as in Theorem~\ref{thm:upper}. & Failure $\le\eta_{\rm clip}$. & $\bLam_h^\dagger$ on the retained subspace. \\
Two-feature MDP (Appendix~\ref{sec:apxC2}) & $r_{\rm alg}=2$ on $\mathbb R^2$; rank one occupancy lies in this subspace. & $\kappa_h=1$; (R2) omitted because $r_{\rm alg}=d$; family condition for (R3). & Exact radius; $\eta_{\rm clip}=0$. & $2\times2$ inverse. \\
Aligned heterogeneous (Appendix~\ref{sec:apxC8}) & $r_{\rm alg}=1$ on $\mathrm{span}(v^\star)$; rank-1 occupancy by construction. & (R1) governed by $A(v^\star)$; dummy-axis eigenvalues $\le A/2$; explicit family regime. & $\|\Lambda_m\|_F\le U_m^{(\Lambda)}$. & Scalar reciprocal. \\
Isotropic-$P$ (Appendix~\ref{sec:apxD}) & $r_{\rm alg}=r+1$ on $S=P\oplus\mathrm{span}(e_0)$; $v^\star(\sigma)\in S$. & Minimum populated eigenvalue; $\Delta_{r+1}=\Theta(MN/r)$; $N_{\rm tot}\gtrsim\log(dH/\eta)$. & Exact radius; $\eta_{\rm clip}=0$. & Pseudoinverse on $S$. \\
\bottomrule
\end{tabular}
\caption{Conditions used by the general theorem and the constructed families. For isotropic-$P$, the ambient dimension is $d=2(r+1)$ and the retained rank is $r+1$. The Assouad directions $v_j\in P$ differ from the optimal occupancy direction $v^\star(\sigma)=\wt\phi(x(\sigma))$.}
\label{tab:dependency-audit}
\end{table*}

\subsection{Isotropic-$P$ Hypercube Construction}\label{sec:apxD1}
Let $P=\mathrm{span}\{v_1,\ldots,v_r\}$ and $S=P\oplus\mathrm{span}(e_0)$. We embed $S$ in $\R^d$ with $d=2(r+1)$ and pad all features and parameters by zeros outside $S$. Take $\beta^{2}=1/(2r)$ and $\wt\phi(x)=(x,\beta)/\sqrt{1+\beta^{2}}\in S$. Probe actions are $\{\pm v_j\}$, decision actions are $x(a)=r^{-1/2}\sum_j a_jv_j$, and $\theta^{\sigma}=\sqrt{1+\beta^{2}}\Delta\sum_j\sigma_jv_j$.

\smallskip
\noindent\emph{Why $\beta^{2}=1/(2r)$.} The unscaled augmentation $(x,1)/\sqrt2$ would make the constant-axis Frobenius contribution $\Theta(N_m)$ and break $\Mstar=\Theta(M/r)$. Any $\beta^2=\Theta(1/r)$ fixes that order. We choose $1/(2r)$ so the $P$ and $e_0$ eigenvalues are separated while both remain populated; the theorem and Algorithm~\ref{alg:pevi} retain \emph{both} blocks by setting $r_{\rm alg}=r+1$. For
\begin{equation}
  \Lambda_m
  =
  \frac{N_m}{1+\beta^{2}}
  \Bigl(\frac{P}{r}+\beta^{2}e_0e_0^{\top}\Bigr),
  \label{eq:Lambda-m}
\end{equation}
the chosen augmentation gives
\begin{equation}
  \lambda_P
  =
  \frac{N_m}{(1+1/(2r))r}
  =
  \frac{N_m}{r+\tfrac12}
  \asymp
  \frac{N_m}{r},
\end{equation}
\begin{equation}
  \lambda_{e_0}
  =
  \frac{N_m\beta^{2}}{1+\beta^{2}}
  =
  \frac{N_m}{2r+1}
  \asymp
  \frac{N_m}{2r}.
\end{equation}
The internal $P$--$e_0$ separation is
\begin{equation}
  \lambda_P-\lambda_{e_0}=\frac{N_m}{2r+1}=\Theta(N_m/r).
\end{equation}
More importantly, because the ambient complement is zero and $r_{\rm alg}=r+1$, the subspace-recovery boundary gap is
\begin{equation}
\begin{aligned}
  \Delta_{r+1}(\bLam)
  &=\lambda_{e_0}(\bLam)-\lambda_{r+2}(\bLam)\\
  &=\Theta(MN/r)-0=\Theta(MN/r).
\end{aligned}
  \label{eq:delta-r-agg}
\end{equation}
Thus (R0) captures the full optimal-occupancy support and (R2) uses $\Delta_{r+1}$, not the internal $P$--$e_0$ gap. The remaining invariants are checked in Appendix~\ref{sec:apxD6}.

\begin{itemize}
\item \emph{Transition.} $\mu_h=(0,\ldots,0,\sqrt{1+\beta^2}/\beta)$ in $S$ (zero-padded outside) gives $\langle\wt\phi,\mu_h\rangle=1$ and $\|\mu_h\|=\sqrt{2r+1}\le\sqrt d$ for $d=2(r+1)$.
\item \emph{Reward.} $\langle\wt\phi(x(a)), \theta^{\sigma}\rangle = (\Delta/\sqrt r)\sum_j a_j\sigma_j$; optimal $a = \sigma$; Hamming-$h$ error costs $2\Delta h/\sqrt r$; bounded iff $\Delta\sqrt r\le O(1)$.
\item \emph{Covariance (balanced probes).} The covariance is the matrix in Eq.~\eqref{eq:Lambda-m}. Its Frobenius radius is
\begin{equation}
  U_m^{(\Lambda)} = \|\Lambda_m\|_F = \frac{N_m}{1+\beta^{2}}\sqrt{\tfrac{1}{r} + \beta^{4}}\asymp \frac{N_m}{\sqrt r}.
\end{equation}
Thus the declared radius equals the raw covariance norm, so $\mathcal E_{\rm nc}$ holds deterministically; Lemma~\ref{lem:cs-b} then makes the $b$-clipping inactive for every backward broadcast.
The constant coordinate contributes only $\asymp N_m/r$. This is why the unscaled augmentation $(x,1)/\sqrt 2$, which would contribute $\asymp N_m$, is unsuitable for the dimension axis. Each $v_j$ is an eigendirection of $\Lambda_m$, so a bit-flip mean shift is rank-1 along $v_j$ and the $\Lambda$-channel is identical across hypotheses.
\item \emph{Occupancy and effective participation.} For hypothesis $\sigma$, $v^\star(\sigma)=\wt\phi(x(\sigma))\in S$ and $\Sigma_h^\star=v^\star(v^\star)^\top$, whereas $v_j\in P$ indexes an Assouad reward bit. Moreover $v^{\star\top}\Lambda_mv^\star=\Theta(N_m/r)$, so the aligned proxy is $\Mstar=\Theta(M/r)$. The exact factorization in Appendix~\ref{sec:apxC7} has $\kappa_{\rm sens}=\Theta(\sqrt r)$ on this family, hence the general quantity is $\Meff=\Theta(M/r^{3/2})$.
\end{itemize}

\subsection{Matrix Concentrability}\label{sec:apxD2}
For $\bar\Sigma=\Sigma_m^{\rm beh}=\Lambda_m/N_m$ and rank-one
$\Sigma_h^\star=v^\star(v^\star)^\top$, the smallest $C$ satisfying
$\Sigma_h^\star\preceq C\bar\Sigma$ is
$v^{\star\top}\bar\Sigma^\dagger v^\star$. A direct calculation yields
\begin{equation}
  \wt\phi(x^{\star})^{\top}(\Sigma^{\text{beh}}_m)^{-1}\wt\phi(x^{\star}) \;=\; \underbrace{r}_{\text{signal}} + \underbrace{1}_{\text{const}} \;=\; r+1,
\end{equation}
where the signal term comes from the $P/r$ block (contributing $r(1+\beta^{2})\cdot\tfrac{1}{1+\beta^{2}}=r$) and the constant term from the $\beta^{2}e_0e_0^{\top}$ block (contributing $1$). Therefore
$C^{\star}=r+1$. This is feature-covariance domination, not a pointwise
density-ratio claim: the behavior may assign zero probability to most
hypercube decision actions. Since $d=2(r+1)=\Theta(r)$, (R2)'s
$\sqrt{Hd}$ factor remains $\Theta(\sqrt{Hr})$.

\subsection{Sensitivity Scaling and the Lower Bound}\label{sec:apxD3}
The $b$-channel sensitivity radius specializes to
\begin{equation}
  U_m^{(b)} = 2H\sqrt{N_m U_m^{(\Lambda)}} \asymp H N_m / r^{1/4},
\end{equation}
\emph{not} the rank one shortcut $H N_m/\sqrt r$. Using $\Meff\asymp\Mstar/\sqrt r$, the KL and Le Cam scale become
\begin{equation}
  \KL_j \;\asymp\; \frac{\Delta^{2}\rhot\Meff}{H^{3}},
  \qquad
  \Delta \;\asymp\; \frac{H^{3/2}}{\sqrt{\rhot\Meff}}.\label{eq:perbit-kl}
\end{equation}
Hypercube Assouad ($\E[h]\gtrsim r$, value gap $\gtrsim\Delta\sqrt r$ per step) accumulated over $H$ steps:
\begin{equation}
  \SubOpt_{\text{priv}}\gtrsim\frac{H^{5/2}\sqrt r}{\sqrt{\rhot\Meff}}.
\end{equation}
\subsection{Pessimistic Upper Bound on the Same Family}\label{sec:apxD4}
The retained subspace is $S=P\oplus\mathrm{span}(e_0)$, not $P$ alone. On $P$, $\lambda_P(\bLam)=\Theta(MN/r)$; on $e_0$, $\lambda_{e_0}(\bLam)=\Theta(MN/r)$ with a different absolute constant; the ambient complement is the kernel. Therefore
\begin{equation}\begin{aligned}
  \bLam^\dagger|_S
  &= \lambda_P^{-1}P+\lambda_{e_0}^{-1}e_0e_0^\top,\\
  \|\bLam^\dagger v^\star(\sigma)\|_2
  &=\Theta(r/MN),
\end{aligned}\end{equation}
because the $P$ contribution is $\Theta(r/MN)$ and the $e_0$ contribution is $\Theta(\sqrt r/MN)$. Assemble the point-form bonus (no uniform factor yet): with $\sigma_{\sum b}\asymp H^{3/2}N\sqrt M\,r^{-1/4}/\sqrt{\rhot}$ and $\Meff\asymp M/r^{3/2}$,
\begin{equation}\begin{aligned}
  \sigma_{\sum b}\cdot\|\bLam^\dagger v^\star(\sigma)\|
  &\asymp \frac{H^{3/2}}{\sqrt{\rhot}}\cdot(N\sqrt M\,r^{-1/4})\cdot(r/MN) \\
  &= \frac{H^{3/2}}{\sqrt{\rhot}}\cdot\frac{r^{3/4}}{\sqrt M}
   = \frac{H^{3/2}}{\sqrt{\rhot\Meff}}.
\end{aligned}\label{eq:point-form-r14}\end{equation}
The point-form contribution scales as $1/\sqrt{\Meff}$ per step. Lemma~\ref{lem:mh-bonus}'s uniform Gaussian-norm factor is $\sqrt{r_{\rm alg}}=\sqrt{r+1}=\Theta(\sqrt r)$, yielding the residual $\sqrt r$:
\begin{equation}
  r^{1/2}
  =
  \underbrace{1}_{\text{point-form}}
  \times
  \underbrace{\sqrt r}_{\text{union bound}}.
  \label{eq:r34-factor}
\end{equation}
Here the point-form factor is Eq.~\eqref{eq:point-form-r14}; the uniform factor is $\sqrt{r+1}$. Keeping the constant axis changes only absolute constants and closes (R0).

\smallskip
\emph{Equivalent $\ell_1$ calculation on $P$.} We can also write
\begin{equation}\begin{aligned}
  \sup_a\bigl|\phi(a)^{\top}\bLam^\dagger E_b\bigr|
  &= (\sqrt r/MN)\,\|E_b\|_{1,P} \\
  &\asymp (\sqrt r/MN)\,(r\,\sigma_{\sum b}) \\
  &= r^{3/2}\sigma_{\sum b}/(MN),
\end{aligned}\end{equation}
which is the leading $P$ contribution. The $e_0$ coordinate is action-independent and its norm contribution is lower by $r^{-1/2}$; retaining it in $M_h$ is nevertheless necessary for occupancy capture. Multiplying by $H$ and substituting $\Meff\asymp M/r^{3/2}$ gives $H^{5/2}\sqrt r/\sqrt{\rhot\Meff}$.

\smallskip
\emph{Model bonuses required for pointwise pessimism.} Here $d=2(r+1)$,
$\sum_m(U_m^{(\Lambda)})^2=\Theta(MN^2/r)$, and therefore
\begin{equation}
\begin{aligned}
 \tau_{\Lambda,h}&=\Otil\!\left(\frac{N\sqrt{HM}}{\sqrt{\rhot}}\right),\\
 W_h&=O(H\sqrt r),\\
 \sqrt{\mathrm{tr}(\bLam^{\dagger2}\Sigma_h^\star)}
 &=\Theta\!\left(\frac r{MN}\right).
\end{aligned}
\end{equation}
Choose $\lambda=\Theta(\tau_{\Lambda,h})$ inside the spectral window. Since
$\Delta_{r+1}=\Theta(MN/r)$ and $\kappa_h=2$, the combined scale in
\eqref{eq:bias-ledger} is
\begin{equation}
 \mathcal B_h=\Otil\!\left(
 \frac{H^{3/2}r^{3/2}}{\sqrt{\rhot M}}\right)
 =\Otil\!\left(
 \frac{H^{3/2}r^{3/4}}{\sqrt{\rhot\Meff}}\right).
 \label{eq:isotropic-full-model-rate}
\end{equation}
After summing over $H$, the pessimistic estimator gives
$\Otil(H^{5/2}r^{3/4}/\sqrt{\rhot\Meff})$. The condition
$\sqrt{\rhot\Meff}\gtrsim\sqrt H\,r^{1/4}$ ensures the spectral window but does not
remove the extra $r^{1/4}$ relative to the $b$-channel term.

\smallskip
\emph{Comparison with the lower bound: where the $r^{1/4}$ sits.} The residual
exponents are $1/2$ for the lower bound of Appendix~\ref{sec:apxD3} and for the
isolated $b$-bonus, against $3/4$ for the complete estimator. The excess is not
slack in how $\mathcal B_h$ is bounded; it is the price of the covariance
channel relative to the $b$ channel on this family. Comparing the two per-step
point-form errors along $v^\star$,
\begin{equation}
 \begin{aligned}
 \frac{|\langle v^\star,M_hE_{\Lambda,h}w_h^V\rangle|}
      {|\langle v^\star,M_hE_{b,h}\rangle|}
 &\;\asymp\;
 \frac{\sigma_{\Lambda}\,\|w_h^V\|_2}{\sigma_{b}}\\
 &=\frac{U_m^{(\Lambda)}\|w_h^V\|_2}{U_m^{(b)}}\\
 &=\Theta(r^{1/4}),
 \end{aligned}
 \label{eq:isotropic-channel-ratio}
\end{equation}
because $U_m^{(b)}=2H\sqrt{N_mU_m^{(\Lambda)}}$ is a square-root sensitivity, so
it decays only as $r^{-1/4}$ while $U_m^{(\Lambda)}\asymp N_m/\sqrt r$ decays as
$r^{-1/2}$, and because $\beta^2=1/(2r)$ forces $\|\mu_h\|=\Theta(\sqrt r)$ and
hence $\|w_h^V\|_2=\Theta(H\sqrt r)$, at which the public envelope
$W_h=(H-h+1)\sqrt d$ is tight rather than loose. Both channels then pay the same
$\Theta(\sqrt r)$ uniform factor, so \eqref{eq:isotropic-channel-ratio} is
exactly the surviving $r^{1/4}$.

Two consequences. First, the gap cannot be removed by a sharper analysis of
$\mathcal B_h$ at fixed estimator: the covariance-noise term is genuinely larger
than the $b$ term by $r^{1/4}$ before any union bound. Second, the lower bound
cannot see it: the construction of Appendix~\ref{sec:apxD1} makes the
$\Lambda$-releases identical across hypotheses, which is what keeps the KL
calculation clean, so the covariance channel contributes zero divergence there.
Deciding whether $r^{3/4}$ or $r^{1/2}$ is the minimax exponent therefore
requires either an estimator whose covariance-noise term improves on the plug-in
one, or a hard family in which the covariance channel itself carries the
hypothesis. We also note that the excess is tied to the augmentation rather than
to higher rank as such: at $\beta^2=\Theta(1)$ one has $\|w_h^V\|_2=\Theta(H)$
and $U_m^{(\Lambda)}=\Theta(N_m)$, so \eqref{eq:isotropic-channel-ratio} becomes
$\Theta(1)$ and the gap closes, but then the constant axis carries Frobenius
mass $\Theta(N_m)$ and the coverage scaling $\Mstar=\Theta(M/r)$ of
Appendix~\ref{sec:apxD1} is lost. A direct numerical evaluation of this family
separates the three factors: normalized by $1/\sqrt{\Meff}$, the realized
$b$-channel error has $r$-slope $0.00$, the model envelope has slope $+0.69$,
the envelope-to-realized ratio has slope $+0.51$, the same uniform factor the
$b$ channel pays, and \eqref{eq:isotropic-channel-ratio} has slope $+0.24$.

\smallskip
\emph{Rewriting the rate in terms of $M$.} After normalization by $\sqrt{\Meff}$, the lower bound and the $b$ term have residual $r^{1/2}$. Since $\Meff\asymp M/r^{3/2}$, their fixed-$M$ dependence is
\begin{equation}
\begin{aligned}
  \mathrm{SubOpt}_{b}
  &\asymp\frac{H^{5/2}r^{5/4}}{\sqrt{\rhot M}},\\
  r^{5/4}&=r^{1/2}_{\rm coverage}\,
            r^{1/4}_{b\text{-sensitivity}}\,
            r^{1/2}_{\rm uniform}.
\end{aligned}
\end{equation}
whereas the complete upper bound is
$\Otil(H^{5/2}r^{3/2}/\sqrt{\rhot M})$. Equivalently, the residual exponents after normalization by $\sqrt{\Meff}$ are $1/2$ and $3/4$. The numerical plots use $\sqrt{\Mstar}$ to show the separate sensitivity factor $\kappa_{\rm sens}=\Theta(\sqrt r)$.

\subsection{Matching Regime}\label{sec:apxD5}
Reward boundedness $\Delta\sqrt r\le O(1)$ gives $\sqrt{\rhot\Meff}\gtrsim H^{3/2}$; spectral stability adds $\sqrt H\,r^{1/4}$. In the combined regime $\sqrt{\rhot\Meff}\gtrsim\max\{H^{3/2},\sqrt H\,r^{1/4}\}$, the lower bound and $b$ term have residual $r^{1/2}$, while the complete upper bound has residual $r^{3/4}$. \hfill $\square$

\subsection{Realizability}\label{sec:apxD6}
We collect the construction in one lemma.

\begin{lemma}[Isotropic-$P$ realizability]\label{lem:realizability}
Let $r\ge2$, $d=2(r+1)$, $S=P\oplus\mathrm{span}(e_0)\subset\R^d$, and $\beta^2=1/(2r)$. The instance specified by
\begin{enumerate}
\item feature $\wt\phi(x)=(x,\beta)/\sqrt{1+\beta^2}\in S$, zero-padded in $S^\perp$;
\item action set $\mathcal A = \{\pm v_j\}_{j=1}^{r}\cup\{x(a):a\in\{\pm 1\}^{r}\}$ with $x(a) = r^{-1/2}\sum_j a_j v_j$;
\item transition factor $\mu_h = (0,\ldots,0,\sqrt{1+\beta^{2}}/\beta)$;
\item reward $r_h(s,a) = \langle\wt\phi(s,a),\theta_h^{\sigma}\rangle$ with $\theta_h^{\sigma} = \sqrt{1+\beta^{2}}\,\Delta\sum_j\sigma_j v_j$, $\sigma\in\{\pm 1\}^{H r}$;
\end{enumerate}
satisfies the linear-MDP regularity of \citet{JinYangWang2021}: $\|\wt\phi\|=1$, $\langle\wt\phi,\mu_h\rangle=1$, $\|\mu_h\|_2=\sqrt{2r+1}\le\sqrt d$, $|r_h|\le1$ when $\Delta\sqrt r=O(1)$, and $V_h^\star\in[0,H]$. With balanced probes, the declared $U_m^{(\Lambda)}=\|\Lambda_m\|_F=\Theta(N/\sqrt r)$, hence $\mathcal E_{\rm nc}$ holds deterministically and Lemma~\ref{lem:cs-b} rules out $b$-clipping; also $\Mstar=\Theta(M/r)$. Moreover $\mathrm{supp}(\Sigma_h^\star)=\mathrm{span}(v^\star(\sigma))\subset S$, so Algorithm~\ref{alg:pevi} at $r_{\rm alg}=r+1$ satisfies (R0), and $\Delta_{r+1}=\Theta(MN/r)$.
\end{lemma}

\smallskip
\noindent\emph{Checks at $\beta^{2} = 1/(2r)$.}
\begin{description}
\item[\normalfont(a)] \textbf{Frobenius radius.} $U_m^{(\Lambda)} = \tfrac{N}{1+\beta^{2}}\sqrt{1/r + \beta^{4}} = \tfrac{N\sqrt{4r+1}}{2r+1}\asymp N/\sqrt r$, since $\beta^{4} = 1/(4r^{2})$ is lower-order than $1/r$.
\item[\normalfont(b)] \textbf{Effective participation.} $\wt\phi(x^{\star})^{\top}\Lambda_m\wt\phi(x^{\star}) = \tfrac{N(4r+1)}{(2r+1)^{2}}\asymp N/r$, so $A(v^{\star})\asymp MN/r$, $\sum_m(U_m^{(\Lambda)})^{2}\asymp MN^{2}/r$, and $\Mstar\asymp M/r$. Together with $\kappa_{\rm sens}=\Theta(\sqrt r)$, this gives $\Meff\asymp M/r^{3/2}$.
\item[\normalfont(c)] \textbf{Bounded reward and factorization.} Reward uses $x(a)\in P$, and $\Delta\sqrt r\le O(1)$ is required as in Appendix~\ref{sec:apxD1}. Also $\|\mu_h\|_2=\sqrt{2r+1}\le\sqrt{2(r+1)}=\sqrt d$, $\|\wt\phi\|=1$, and $\langle\wt\phi,\mu_h\rangle=1$ exactly.
\item[\normalfont(d)] \textbf{$C^{\star}$.} The leverage $\wt\phi(x^{\star})^{\top}(\Sigma^{\mathrm{beh}}_m)^{-1}\wt\phi(x^{\star}) = r + 1$ exactly (the $\beta$ cancels in both the $P$-block contribution $r\|x^{\star}\|^{2} = r$ and the $e_0$-block contribution $(\beta^{2}/(1+\beta^{2}))\cdot ((1+\beta^{2})/\beta^{2}) = 1$). Hence $C^{\star} = \Theta(r)$.
\end{description}

These checks separate four distinct objects: $r$ hypercube reward bits in $P$, $r+1$ populated covariance directions in $S$, algorithm input $r_{\rm alg}=r+1$, and ambient dimension $d=2(r+1)$.

\subsection{Unequal Sensitivity in Higher Dimensions}\label{sec:apxD7}
Proposition~\ref{prop:dim} uses the homogeneous isotropic-$P$ family, with $U_m^{(\Lambda)} = U$ and $N_m=N$. The Cauchy--Schwarz equality in Appendix~\ref{sec:apxC2} requires $A_m(v^{\star})\propto (U_m^{(\Lambda)})^{2}$. The natural scaled-probe construction below does not achieve this relation for arbitrary radii. Appendix~\ref{sec:apxC8} solves the single-direction case by balancing against $N_m U_m^{(\Lambda)}$; the extension to $r>1$ remains open.

\begin{remark}[Scaled-probe construction; conclusion restricted to homogeneous radii]\label{rem:heterogeneous}
Consider the per-client probe allocation $n_{m,j} := N_m/r$ ($j = 1,\ldots,r$) with per-client probe radius scaling $c_m > 0$ (client $m$ uses probe actions $\pm c_m v_j$). The resulting covariance is
\begin{equation}
  \Lambda_m = \frac{N_m c_m^{2}}{1+\beta^{2}}\Bigl(\frac{P}{r} + \beta^{2}e_0 e_0^{\top}\Bigr),
\end{equation}
rank-$(r+1)$ on $P\oplus\mathrm{span}(e_0)$. Calibrating $\|\Lambda_m\|_F = U_m^{(\Lambda)}$ at $\beta^{2} = 1/(2r)$ forces (algebra below)
\begin{equation}
  N_m c_m^{2} \;=\; U_m^{(\Lambda)}\cdot\frac{2r+1}{\sqrt{4r+1}} \;=\; \Theta(U_m^{(\Lambda)}\sqrt r),
\end{equation}
and hence the $v^{\star}$-leverage
\begin{equation}
  A_m(v^{\star}) \;=\; \frac{N_m c_m^{2}}{r(1+\beta^{2})} \;=\; \frac{2\,U_m^{(\Lambda)}}{\sqrt{4r+1}} \;=\; \Theta(U_m^{(\Lambda)}/\sqrt r),
\end{equation}
so
\begin{equation}
  \frac{A_m(v^{\star})}{(U_m^{(\Lambda)})^{2}}
  =
  \Theta\!\Bigl(\frac{1}{U_m^{(\Lambda)}\sqrt r}\Bigr),
  \label{eq:scaled-probe-ratio}
\end{equation}
which is constant across $m$ \emph{only} when $U_m^{(\Lambda)}$ is homogeneous (up to absolute constants). The balanced condition $A_m(v^{\star})\propto(U_m^{(\Lambda)})^{2}$ used in Appendix~\ref{sec:apxC2} is therefore \emph{not} attained for arbitrary $\{U_m^{(\Lambda)}\}$ under this construction; the $\Mstar$ collapse equality fails and a multiplicative sensitivity-imbalance factor enters. Consequently, this construction does \emph{not} extend Proposition~\ref{prop:dim} to arbitrary heterogeneous sensitivity radii.
\end{remark}

\noindent\emph{Verification of the algebra.} On $P$, the unit direction $v^{\star}$ satisfies $\|v^{\star}\|^{2} = 1$, so $A_m(v^{\star}) = (v^{\star})^{\top}\Lambda_m v^{\star} = N_m c_m^{2}/(r(1+\beta^{2}))$. The Frobenius calibration uses
\begin{equation}
  \|\Lambda_m\|_F^{2} \;=\; \Bigl(\frac{N_m c_m^{2}}{1+\beta^{2}}\Bigr)^{2}\Bigl(\frac{1}{r} + \beta^{4}\Bigr).
\end{equation}
At $\beta^{2} = 1/(2r)$, $\beta^{4} = 1/(4r^{2})$, so $1/r + \beta^{4} = (4r+1)/(4r^{2})$ and $(1+\beta^{2})^{2} = (2r+1)^{2}/(4r^{2})$, giving $\|\Lambda_m\|_F^{2} = (N_m c_m^{2})^{2}\cdot(4r+1)/(2r+1)^{2}$. Setting $\|\Lambda_m\|_F = U_m^{(\Lambda)}$ yields $N_m c_m^{2} = U_m^{(\Lambda)}(2r+1)/\sqrt{4r+1}\asymp U_m^{(\Lambda)}\sqrt r$. Substituting,
\begin{equation}\begin{aligned}
  A_m(v^{\star})
  &= \frac{U_m^{(\Lambda)}(2r+1)/\sqrt{4r+1}}{r(1+\beta^{2})} \\
  &= \frac{U_m^{(\Lambda)}(2r+1)/\sqrt{4r+1}}{r\cdot(2r+1)/(2r)} \\
  &= \frac{2 U_m^{(\Lambda)}}{\sqrt{4r+1}}
   \asymp \frac{U_m^{(\Lambda)}}{\sqrt r}.
\end{aligned}\end{equation}
Therefore $A_m(v^{\star})/(U_m^{(\Lambda)})^{2}\asymp 1/(U_m^{(\Lambda)}\sqrt r)$, constant across $m$ iff $U_m^{(\Lambda)}$ is $m$-independent.

\smallskip
\noindent\emph{Future work.} Extending the dimension result to unequal sensitivity radii requires either a different probe allocation that balances all $r$ directions at once, or a lower bound that avoids a separate Cauchy--Schwarz equality for each direction. Appendix~\ref{sec:apxC8} balances one direction, but the construction does not immediately extend to the hypercube family.

\smallskip

\section{Additional Analysis of Off-Block Bias}\label{sec:apxE}

\subsection{Toy Model}\label{sec:apxE1}
Let $\R^{d} = P\oplus Q$ with $\dim P = r$, $\Lambda = \lambda_P P + \lambda_Q Q$ ($\lambda_Q\ll\lambda_P$). Let $E$ be GOE with per-entry variance $\sigma^{2}$ off-diagonal and $2\sigma^{2}$ diagonal. Let $\phi, w\in\mathrm{range}(P)$ with $\|\phi\| = 1$; $\alpha = 1/(\lambda_P+\lambda)$, $\beta = 1/(\lambda_Q+\lambda)$. The second-order Neumann expansion of $T_{\text{base}} = -\phi^{\top}(\Lambda + E + \lambda I)^{-1} E w$ is
\begin{equation}
  \E[T_{\text{base}}^{(2)}] = \alpha\sigma^{2}(\phi^{\top}w)\bigl[(r+1)\alpha + (d-r)\beta\bigr].
\end{equation}
The off-block term $(d-r)\sigma^{2}\alpha\beta\,\phi^{\top}w$ follows from $\E[E_{PQ}E_{QP}]=(d-r)\sigma^{2}I_P$.\par
\smallskip
\noindent\begin{minipage}{\columnwidth}
It forces $\lambda^{\star}\asymp\sigma\sqrt{d-r}$ and leaves bias $\sigma\sqrt d/\lambda_P$. Projection onto $P$ removes this term, leaving bias $r\sigma^{2}/\lambda_P^{2}$ and fluctuation $\sigma\sqrt r/\lambda_P$, a $\sqrt{d/r}$ improvement.
\end{minipage}

\subsection{Subspace Projection by Post-Processing}\label{sec:apxE2}
On $\mathcal E_{\rm nc}$, the server can aggregate $\wt\Lambda = \bLam + E_\Sigma$, compute $\wh P$ by SVD, project, and solve in the $r_{\text{alg}}$ subspace. These operations are post-processing and use no additional privacy budget. If clipping activates, they remain private, but the clean covariance comparison in Appendix~\ref{sec:apxE1} no longer applies. A separate subspace pass would use $3H$ releases instead of $2H$ and increase the noise scale. Algorithm~\ref{alg:pevi} therefore projects the standard release before inversion.

\section{Numerical Diagnostics and Reproducibility Details}\label{sec:apxF}\label{sec:exp-details}
All figures use synthetic instances designed to match the analyzed mechanism; no real environment or dataset is used.

\subsection{Common Parameters}\label{sec:apxF1}
\begin{figure*}[!t]
  \centering
  \includegraphics[width=0.94\textwidth]{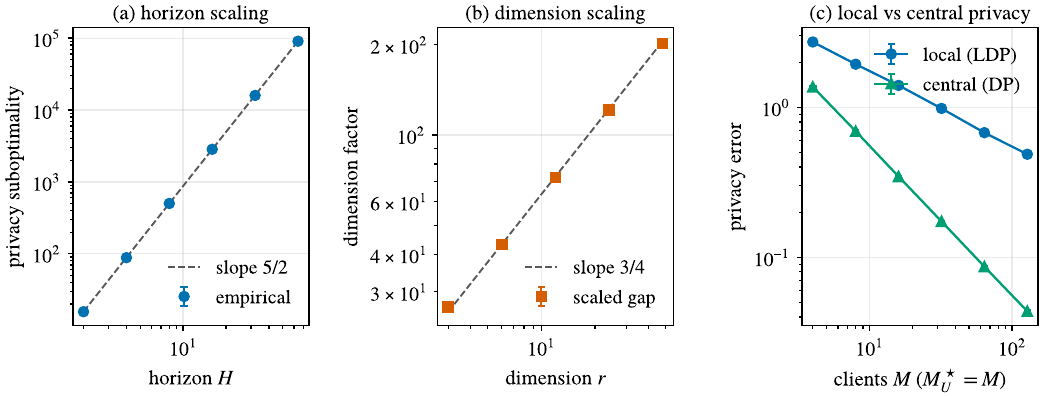}
  \caption{Formula calculations with fitted slopes. Panels (a) and (b) sample the calibrated $b$ noise directly; they do not run the complete Algorithm~\ref{alg:pevi}. \textbf{(a)} Horizon: $H^{5/2}$ ($2.50$ vs.\ $5/2$). \textbf{(b)} Isotropic-$P$ family: the gap times $\sqrt{\Mstar}$ scales as $r^{3/4}$ ($0.73$ vs.\ $3/4$). Since $\Meff\asymp\Mstar/\sqrt r$, normalization by $\sqrt{\Meff}$ gives residuals $r^{1/2}$ for the $b$ term and $r^{3/4}$ for the complete bonus. \textbf{(c)} Privacy terms: local releases scale as $1/\sqrt M$ (fitted $-0.50$), compared with $1/M$ (fitted $-1.00$) for a central curator. Error bars show one standard error over $4000$ Monte Carlo draws per point.}
  \label{fig:further}
\end{figure*}

The illustrations use the following shared conventions unless a figure subsection states otherwise:
\begin{itemize}
\item Feature dimension is figure-specific: $d\in\{6,8,12\}$ in rank-1 instances and ambient $d=2(r+1)$ with populated rank $r+1$ in isotropic-$P$.
\item Horizon values lie in $H\in\{2,\ldots,8\}$ for the appendix figures; Figure S1(a) separately uses the larger horizon sweep listed below.
\item Each client contributes $N_m$ samples; the number of clients is swept over $M\in\{4,\ldots,128\}$ unless a figure fixes a larger $M$ to make the asymptotic slope visible.
\item Every privacy-calibrated figure uses the fixed balanced allocation and
\begin{equation}
\begin{aligned}
  \rho^{\mathrm{total}}
  &=
  \Bigl(\sqrt{\log(1/\delta)+\eps}-\sqrt{\log(1/\delta)}\Bigr)^{2},\\
  \delta = 10^{-5}.
\end{aligned}
\end{equation}
\item The sole exception is the explicitly labeled approximation curve in Fig.~\ref{fig:stress}(c), included only to diagnose the error from replacing $1/\sqrt{\rhot}$ by its small-$\eps$ corollary. Algorithm-level diagnostics use $\lambda=1$ unless stated otherwise; formula-only panels do not use a ridge. The off-block toy model in Appendix~\ref{sec:apxE} uses $\lambda=64$.
\end{itemize}
All numerical figures in this appendix average at least $20$ i.i.d.\ seeds per point and report standard-error bars, except Figures~\ref{fig:further} and~\ref{fig:proxy}, which report Monte-Carlo means $\pm 1$ standard error over $4000$ Monte Carlo draws per point.

\subsection{Clipping Verification}\label{sec:apxF2}
\begin{figure*}[!t]
  \centering
  \includegraphics[width=0.9\textwidth]{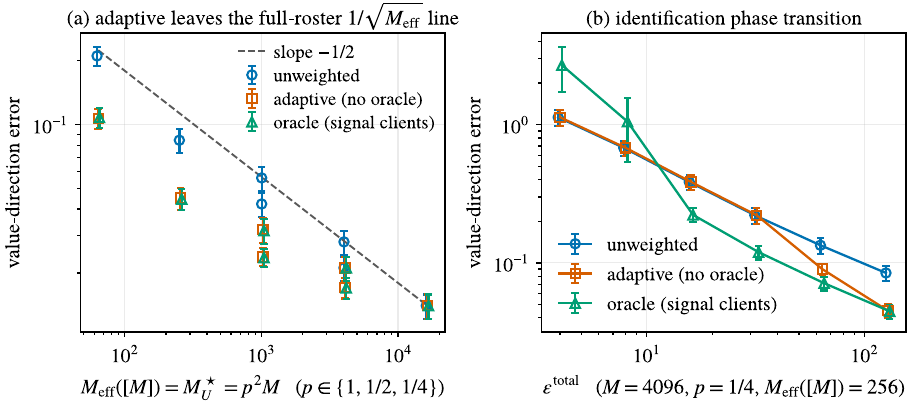}
  \caption{Weighted aggregation on spiked profiles (Proposition~\ref{prop:unknown-relevance}). \textbf{(a)} Adaptive selection moves from the all-client rate $1/\sqrt{\Meff([M])}$ toward the rate $1/\sqrt{\Meff(S)}=1/\sqrt{M_{\mathrm{sig}}}$ for the known relevant clients; it does not split aligned profiles. \textbf{(b)} Below the identification threshold, adaptive and unweighted aggregation agree. Above it, adaptive aggregation matches the oracle. Error bars show one standard error over $40$ seeds.}
  \label{fig:weighted}
\end{figure*}

\begin{figure*}[!t]
  \centering
  \includegraphics[width=\textwidth]{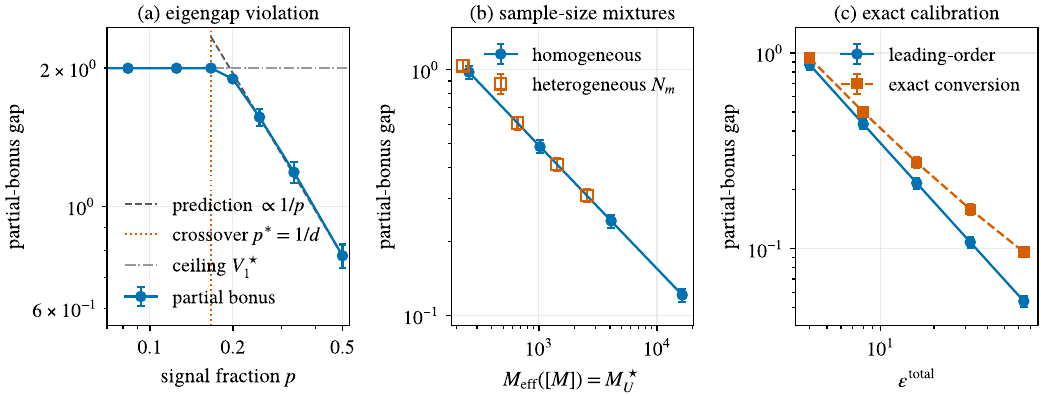}
  \caption{Diagnostics across spectral, heterogeneous, and privacy-calibration regimes. \textbf{(a)} As target coverage crosses the spectral-resolution threshold $p^{\ast}=1/d$, the effective-participation scaling transitions toward the value ceiling: above the threshold the $\Meff([M])=\Mstar$ prediction holds, below it the gap saturates. \textbf{(b)} With unequal sample sizes and $U_m=N_m$, mixtures align against $\Meff$ rather than nominal $M$. \textbf{(c)} Quadratic zCDP conversion compared with its $1/\eps$ approximation: fitted slopes $-0.82$ and $-1.00$. Error bars show one standard error over $20$ seeds.}
  \label{fig:stress}
\end{figure*}

Every algorithm-level rank one run (Figs.~\ref{fig:e2e}, \ref{fig:weighted}, \ref{fig:sensitivity}, and \ref{fig:stress}) uses covariance with radius $U_m^{(\Lambda)}=N_m=\|\Lambda_{h,m}\|_F$. The isotropic-$P$ run (Fig.~\ref{fig:e2e-iso}) uses $U_m^{(\Lambda)}=\|\Lambda_m\|_F$ from Eq.~\eqref{eq:Lambda-m}. Thus $\mathcal E_{\rm nc}$ holds deterministically in each algorithm run, and Lemma~\ref{lem:cs-b} makes $b$ clipping inactive for every backward iterate. The direct formula calculations and the toy model in Appendix~\ref{sec:apxE} do not simulate raw client records, so they do not evaluate clipping.

\subsection{Formula-Based Scaling Calculations}\label{sec:apxF3}
\begin{figure*}[!t]
  \centering
  \includegraphics[width=0.9\textwidth]{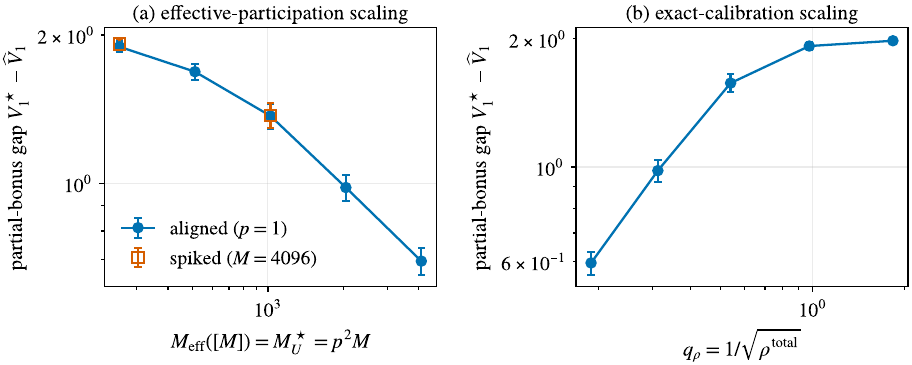}
  \caption{Diagnostic using only the $b$ bonus: the gap against \textbf{(a)} $\Meff([M])=\Mstar$ (slope $-0.44$) and \textbf{(b)} $q_\rho=1/\sqrt{\rhot}$ (slope $+0.93$). The complete theorem also includes covariance, ridge, and subspace terms. Error bars show one standard error over $20$ seeds.}
  \label{fig:e2e}
\end{figure*}

\begin{figure*}[!t]
  \centering
  \includegraphics[width=0.9\textwidth]{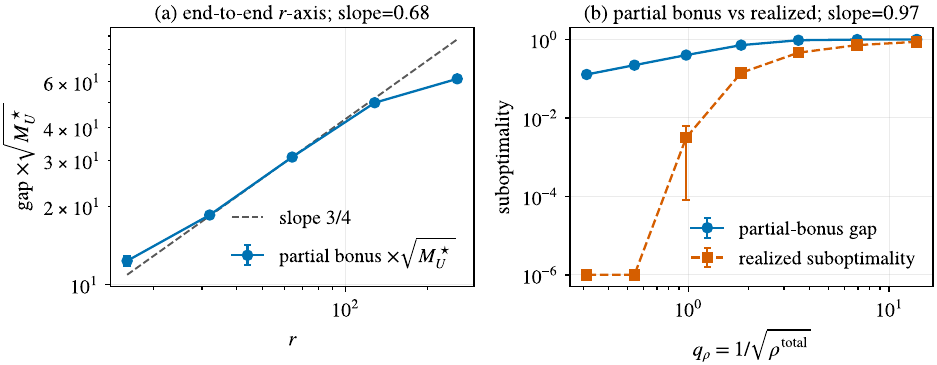}
  \caption{Diagnostic using only the $b$ bonus on the isotropic-$P$ family. \textbf{(a)} The gap times $\sqrt{\Mstar}$ has slope $0.68$ (theory $3/4$); normalization by $\sqrt{\Meff}$ has theoretical slope $1/2$. \textbf{(b)} The gap (slope $+0.98$) and realized suboptimality against $q_\rho=1/\sqrt{\rhot}$ at $r=16$. Error bars show one standard error over $20$ seeds.}
  \label{fig:e2e-iso}
\end{figure*}

Figure S1(a)--(b) samples the calibrated noise formulas directly: the $\sigma_{\sum b}\propto H^{3/2}$ scaling and the $\ell_1$ form of the $b$ bonus on $P$. These panels do not estimate a subspace, solve the projected system, or run the backward sweep. Figures~\ref{fig:e2e} and~\ref{fig:e2e-iso} also omit the model terms. The three panels vary:
\begin{itemize}
\item Panel (a) sweeps $H\in\{2,4,\ldots,64\}$ at fixed $\Mstar$ and $\eps$.
\item Panel (b) sweeps the isotropic-$P$ hypercube dimension with $r\in\{3,6,12,24,48\}$ and $\beta^{2}=1/(2r)$.
\item Panel (c) uses the same total privacy budget across $M\in\{4,\ldots,128\}$ under two mechanisms: per-client Gaussian LDP release and a single-curator central-DP release.
\end{itemize}
Each panel uses $4000$ Monte Carlo draws per point and reports $\pm 1$ standard-error bars.

\begin{figure*}[!t]
  \centering
  \includegraphics[width=\textwidth]{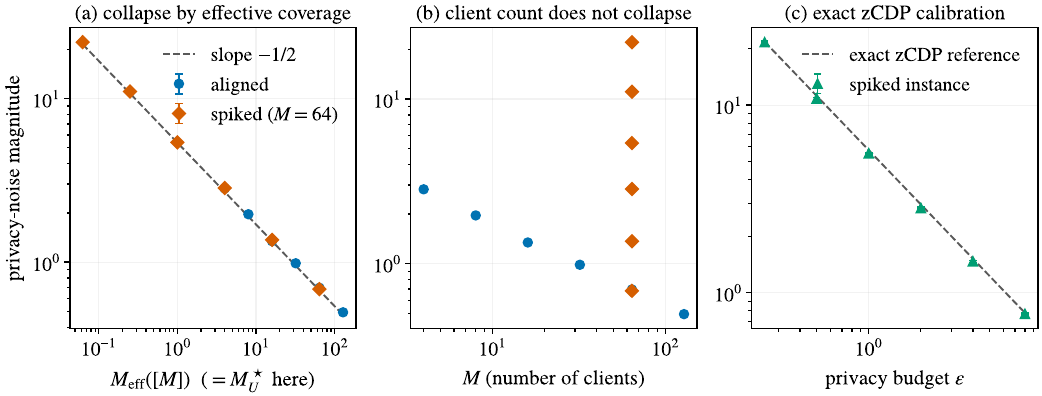}
  \caption{The noise quantity $\E|\langle v^\star,\bLam^\dagger E_b\rangle|$ (not policy return). \textbf{(a)} Aligned and spiked instances using all clients collapse against $\Meff([M])=\Mstar$ with slope $-0.500$. \textbf{(b)} They do not collapse against nominal client count $M$. \textbf{(c)} Quadratic zCDP calibration at $\delta=10^{-5}$ has slope $-0.963$ on this grid. Error bars show one standard error over $4000$ draws.}
  \label{fig:proxy}
\end{figure*}

\subsection{Coverage-Scaling Diagnostic}\label{sec:apxF4}
Figure~\ref{fig:proxy} uses aligned instances with $a_m=1,c_m=0$ and spiked instances that fix $M=64$ while varying the relevant fraction. On both displayed rank one slices using all clients, $\Meff([M])=\Mstar$. The quantity $\E|\langle v^\star,\bLam^\dagger E_b\rangle|$ uses the quadratic conversion above at $\delta=10^{-5}$, $4000$ draws, and seed $7$. Its slope against $\Meff([M])$ is $-0.500$, and its slope over the displayed $\eps$ grid is $-0.963$.

\subsection{Partial-Bonus End-to-End Diagnostic}\label{sec:apxF5}
The illustration runs the release, projected solve, and backward-sweep pipeline but subtracts only the $b$-channel bonus:
\begin{enumerate}
\item release the privatized sufficient statistics;
\item estimate the subspace;
\item compute the projected solve $M_h\wt b_h$;
\item compute and subtract the $b$-channel privacy bonus;
\item run the pessimistic backward sweep.
\end{enumerate}
on a rank-1 synthetic MDP with
\[
  d=6,\qquad H=4,\qquad N_m=32.
\]
The aligned instances sweep $M\in\{256,\ldots,4096\}$.  The spiked instances fix $M=4096$ and use signal fraction $p\in\{1/2,1/4\}$; for full-roster aggregation the general quantity evaluates to $\Meff([M])=\Mstar=p^{2}M$, \emph{not} $pM$.

The reported metric is the gap $V_1^{\star}-\wh V_1$ after subtracting only the $b$ bonus. It measures the scaling of $b$ noise but is not the performance guarantee in Theorem~\ref{thm:upper}, which also subtracts the covariance, ridge, and subspace bonuses in \eqref{eq:full-model-bonus}. Realized suboptimality on a two-action rank one instance is a step function and is unsuitable for slope fits. The fitted slopes are $-0.44$ against $\Meff([M])=\Mstar$ (theory $-1/2$) and $+0.93$ against $q_\rho:=1/\sqrt{\rhot}$ (theory $+1$). Points above $0.9V_1^\star$ are excluded from the fits ($4$ of $12$ points). See Figure~\ref{fig:e2e}.

\begin{figure}[!t]
  \centering
  \includegraphics[width=\columnwidth]{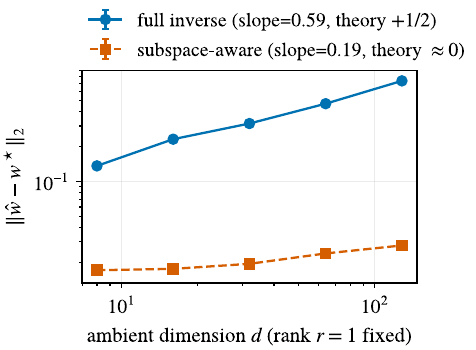}
  \caption{Off-block bias (Appendix~\ref{sec:apxE}): full-inverse error grows as $\sqrt d$ while subspace-aware post-processing is nearly flat; $\sim 26\times$ separation at $d = 128$. $20$ seeds, standard-error bars.}
  \label{fig:offblock}
\end{figure}

\subsection{Off-Block Bias Diagnostic}\label{sec:apxF6}
The numerical instantiation of the toy model in Appendix~\ref{sec:apxE} ($\Lambda = \lambda_P P + \lambda_Q Q$, GOE noise; $\lambda_P = 4096$, $\lambda_Q = 256$, $\sigma = 8$, $\lambda = 64$, $r = 1$) compares the full-inverse solve with subspace-aware Algorithm~\ref{alg:pevi} post-processing on the same release as $d\in\{8,\ldots,128\}$; it reports $\|\wh w - w^{\star}\|_2$ versus $d$ on log-log axes. Fitted slopes are $+0.59$ for the full inverse (theory $+1/2$) and $+0.19$ for subspace-aware post-processing (theory $\approx 0$; the residual growth is the Davis--Kahan subspace-recovery error, the only place ambient $d$ enters, cf.\ (R2)). At $d = 128$, the separation is approximately $26\times$; see Figure~\ref{fig:offblock}.

\subsection{Weighted-Aggregation Diagnostic}\label{sec:apxF7}
This diagnostic uses the rank-1 spiked family with
\[
  d=6,\qquad H=4,\qquad N_m=32,
\]
and equal public sensitivity radii.  The three aggregators are run on the \emph{same} release and share the same direction estimate $\wh v$ from the full aggregate; this isolates the client-selection effect.  The three variants are:
\begin{itemize}
\item unweighted aggregation;
\item oracle aggregation, using the true signal set;
\item adaptive aggregation, using per-client scores $\wh v^{\top}\wt\Lambda_{h,m}\wh v$ averaged over the $H$ released steps.
\end{itemize}
The adaptive two-means split is accepted only if the separation exceeds $3.2\times$ the \emph{public} score-noise scale.  This is pure post-processing and consumes no additional privacy budget.

At $\eps=128$ (using its exact $\rhot$), spiked profiles with signal fraction $p=1/4$ make the adaptive aggregator track the oracle and improve on the unweighted one by $1.87$--$2.36\times$; the prediction is $\sqrt{M/M_{\mathrm{sig}}}=2$. At $p=1/2$, the improvement is $1.32$--$1.64\times$; the prediction is $1.41$. On aligned profiles, the split test never fires.

Sweeping $\eps$ at $(M,p)=(4096,1/4)$ shows the identification transition. Through $\eps=32$, adaptive and unweighted aggregation agree; at $\eps=64$ selection begins; by $\eps=128$ adaptive aggregation matches the oracle. For deep spikes the aggregate top eigendirection is no longer $v^{\star}$ and all methods saturate. When irrelevant clients are spread evenly, the crossover is $p^\ast=1/d$. The figure uses $40$ seeds and standard error bars.

\begin{figure*}[!t]
  \centering
  \includegraphics[width=0.9\textwidth]{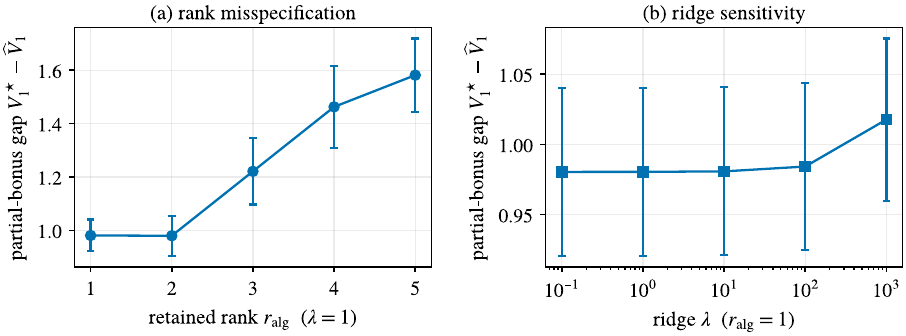}
  \caption{Sensitivity of the partial-bonus diagnostic to \textbf{(a)} retained-rank misspecification (smooth, no cliff) and \textbf{(b)} the ridge $\lambda$ (flat over four decades). $20$ seeds, standard-error bars.}
  \label{fig:sensitivity}
\end{figure*}

\subsection{Sensitivity to Retained Rank and Ridge}\label{sec:apxF8}
On the aligned rank-1 end-to-end instance with $M=2048$ and $\eps=32$ under exact calibration, sweeping the retained rank
\[
  r_{\mathrm{alg}}\in\{1,\ldots,5\}
  \qquad
  \text{at }\lambda=1
\]
gives partial-bonus gaps
\[
  0.98,\quad 0.98,\quad 1.22,\quad 1.46,\quad 1.58.
\]
The degradation is smooth, with no cliff, consistent with the $\sqrt{r_{\mathrm{alg}}}$ union-bound factor in the bonus.

Sweeping
\[
  \lambda\in\{10^{-1},\ldots,10^{3}\}
  \qquad
  \text{at }r_{\mathrm{alg}}=1
\]
is nearly flat over four decades: the partial-bonus gap ranges from $0.980$ to $1.018$.  The projected-block scale in this instance is
\[
  A(v^{\star}) = MN \approx 6.5\times 10^{4},
\]
so the sweep assesses robustness \emph{beyond} the band-gap regime in which Corollary~\ref{cor:data-driven} certifies the spectrum-based threshold rule exactly.  The figure uses $20$ seeds and standard-error bars; see Figure~\ref{fig:sensitivity}.

\subsection{Isotropic-$P$ Diagnostic}\label{sec:apxF9}
This run applies the same pipeline to the isotropic-$P$ family in Appendix~\ref{sec:apxD}, with ambient dimension $d_{\mathrm{amb}} = 2(r+1)$. Parameters are $H=2$, $N_m=32$, $M=2^{20}$, $r_{\mathrm{alg}}=r+1$, $\Delta=1/(2\sqrt r)$, $\lambda=1$, balanced calibration at $\delta=10^{-5}$, and $20$ seeds. Panel (a), at $\eps=128$, uses $\sqrt{\Mstar}$ and fits slope $0.68$ after excluding the saturated $r=256$ point; normalization by $\sqrt{\Meff}$ corresponds to theoretical slope $1/2$. Panel (b) fits against $q_\rho$ and gives slope $+0.98$ after excluding three ceiling points. Realized suboptimality is $0.14$ at $\eps=4$ and $0.003$ at $\eps=8$; observing $0/20$ errors for $\eps\ge16$ does not imply zero population error. These curves omit the three model terms and are not theorem guarantees.

\subsection{Regime Diagnostics}\label{sec:apxF10}
Three diagnostics use the rank-1 end-to-end machinery with $d=6$, $H=4$, and $20$ seeds, and locate the boundaries of the regimes the theory describes. Panels (a) and (c) set $N_m=32$; panel (b) varies $N_m$.

\textbf{(a) Spectral-resolution threshold.} At $M=4096$ and $\eps=64$, spiked profiles cross over at $p^\ast=1/d=1/6$: above the threshold the gap follows the $\Meff$ prediction $1/(p\sqrt M)$, and at or below it the behaviour transitions to the value ceiling $V_1^\star=2$.
\textbf{(b) Heterogeneous sample sizes.} With the exact radius $U_m=N_m$, $\Meff=\Mstar$. Under exact calibration at $\eps=128$, all four two-point mixtures align with the homogeneous $1/\sqrt{\Meff}$ reference. The $U_m<N_m$ separation between $\Meff$ and $\Mstar$ remains a theoretical result.
\textbf{(c) Exact calibration.} On the aligned family with $M=65536$ and $\delta=10^{-5}$, the leading-order approximation has slope $-1.00$, whereas the exact quadratic conversion has slope $-0.82$ over $\eps\in\{4,\ldots,64\}$. This quantifies the deviation predicted in Appendix~\ref{sec:apxA3} once $\eps\gtrsim\log(1/\delta)$.

\begin{figure}[!t]
  \centering
  \includegraphics[width=\columnwidth]{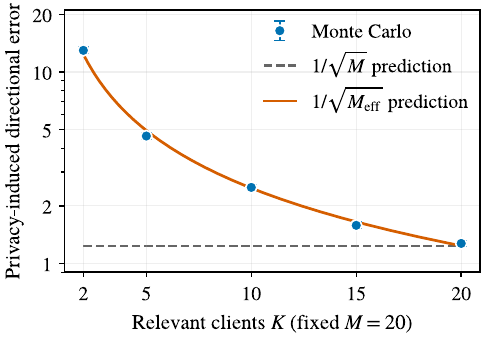}
  \caption{Noise law behind Figure~\ref{fig:roster-policy-gap}. With $M=20$ fixed and $K$ varying, Monte-Carlo estimates of $\E|\langle v^\star,\bLam^\dagger E_b\rangle|$ over $400$ draws of the aggregate Gaussian release follow $\Meff=K^2/M$, whereas nominal $M$ predicts a constant. Both curves use the same analytically determined Gaussian prefactor and are not fitted. Error bars show one standard error.}
  \label{fig:participation-curve-supp}
\end{figure}

\begin{figure}[!t]
  \centering
  \includegraphics[width=\columnwidth]{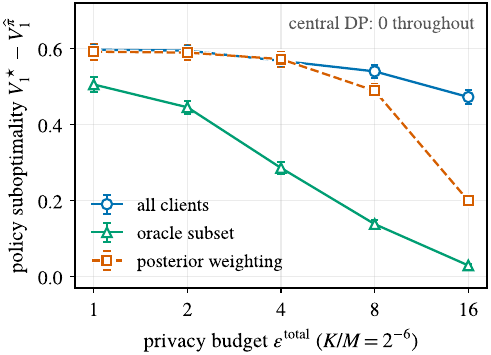}
  \caption{Budget axis of Figure~\ref{fig:roster-policy-gap}(a): the same three rules at $M=2^{20}$ and $K/M=2^{-6}$ as the privacy budget varies. Posterior weighting tracks the unselected roster while $\vartheta\ll\log(1/p)$ and separates from it as $\vartheta$ approaches that threshold. Error bars show one standard error over $200$ seeds.}
  \label{fig:budget-sweep}
\end{figure}

\subsection{Roster Experiment behind Figure~\ref{fig:roster-policy-gap}}\label{sec:apxF11}
This diagnostic runs the complete pipeline, reports the realized policy suboptimality of the executed policy rather than a noise proxy, and is the empirical counterpart of Appendix~\ref{sec:apxC9}. The instance has $d=6$, $H=4$, $N_m=32$, $M=2^{20}$, and $A=3$ actions with features $e_0,e_1,e_2$ and per-step rewards $0.5>0.35>0.2$; transitions are deterministic and common to all actions, so $V_1^\star=H\Delta$ and the realized suboptimality of a greedy policy is $\sum_h(\Delta-r(\wh a_h))$. A relevant client splits its $N$ samples evenly over the three action directions; an irrelevant client splits them evenly over $e_3,e_4,e_5$, which no action uses. Both types therefore declare the same public radius $U=\|c_m\|_2=N/\sqrt A$, so relevance is not public and can only be inferred from the noisy releases; with $a=N/A$ the coverage of a relevant client, $\Meff(\mathcal C_{\rm sig})=K/A$ and $\Meff([M])=K^2/(AM)$. Calibration is the exact conversion at $\delta=10^{-5}$ with the balanced allocation, $r_{\rm alg}=d$ so that (R0) holds by construction and (R2) is vacuous, and the ridge is $\lambda=2\tau_{\Lambda,h}$ as required by (R1).

Because coverage is symmetric across the three actions, a suboptimal action is selected only when $b$-channel noise reverses a reward gap, so the metric responds to privacy noise rather than to a coverage artifact of pessimism. Four rules read the same released messages and differ only in the weight they place on each: $w_m=1$; $w_m=\mathbf 1\{m\in\mathcal C_{\rm sig}\}$, which is not implementable and is shown as the target; the posterior weights $w_m=\Pr(m\in\mathcal C_{\rm sig}\mid\text{client }m\text{'s own releases})$ of Proposition~\ref{prop:posterior-weighting}, computed from the public radii, the public noise scales and the prior $p$; and a trusted curator that aggregates clean statistics and perturbs once at the same $\rhot$ with single-client sensitivity. Granting the server the prior only makes the comparison more favourable to selection. All weighting is post-processing of the release, so no budget is spent on it.

The per-client identification divergence of \eqref{eq:identification-divergence} evaluates to $\vartheta=\rhot$ from the covariance channel plus about $0.07\rhot$ from the $b$-baseline, so $\vartheta=0.02,0.09,0.32,1.12,3.67$ at $\eps=1,2,4,8,16$. Panel~(a) fixes $\eps=8$ and varies $K/M$, which moves $\log(1/p)$ from $6.9$ down to $1.4$; panel~(b) fixes $K/M=1/64$, where $\log(1/p)=4.2$, and raises the budget. The figure therefore crosses the threshold \eqref{eq:identification-threshold} in two different ways, and in both the posterior rule leaves the unselected roster exactly where $\vartheta$ becomes comparable to $\log(1/p)$.

Panels~(b) and~(c) of Figure~\ref{fig:roster-policy-gap} test which quantity predicts the realized error. They run all three rules on $45$ configurations spanning $M\in\{2^{16},2^{18},2^{20}\}$, $K/M\in\{1/64,1/16,1/4\}$ and $\eps\in\{1,\ldots,16\}$, and plot each of the $135$ runs against the effective participation of the rule that produced it, $\Meff([M])$, $\Meff(\mathcal C_{\rm sig})$ or $\Meff^{\rm unk}=(a^2/U^2)R$, and against the roster size. Figure~\ref{fig:budget-sweep} repeats panel~(a) along the budget axis. Configurations with different rosters, relevant fractions and budgets but equal $\rhot\Meff$ land on the same error, whereas one value of the nominal scale carries errors between $0$ and $0.6$; fitting a common monotone curve gives residual RMS $0.026$ against $\Meff$ and $0.144$ against nominal $M$. This is the empirical counterpart of Corollary~\ref{cor:matching-rate}, whose rate depends on the roster only through $\Meff$.

\paragraph{Full bonus.} Figure~\ref{fig:roster-policy-gap} subtracts only $\Gamma^{(b)}_h$, with noise in both channels, ridge $2\tau_{\Lambda,h}$ and $r_{\rm alg}=d$; deterministic rewards remove the sampling term, so the error isolates the privacy term \eqref{eq:stepwise-privacy-main} and the covariance part of $\mathcal B_h$. Rerunning the same $45$ configurations, three rules and $200$ seeds while subtracting $\Gamma^{(b)}_h+\Gamma^{\rm model}_h$ with $W_h=(H-h+1)\sqrt d$ raises the realized errors, for example at $K/M=1/64$ and $\eps=8$ from $0.540$, $0.489$ and $0.138$ to $0.569$, $0.544$ and $0.198$ for uniform, posterior and oracle weighting, but leaves the collapse intact: the residual RMS is $0.033$ against each rule's $\Meff$ and $0.143$ against $M$, compared with $0.026$ and $0.144$ for the figure.

The measured $R=\E\sum_m\nu_m^2$ tracks the interpolation of Lemma~\ref{lem:posterior-bound}. In panel~(b) it is $261,277,341,668,2776$ against the envelope $\min\{K,(K^2/M)e^{\vartheta}\}=262,279,352,787,10059$, with $\Meff([M])\cdot A=256$ and $\Meff(\mathcal C_{\rm sig})\cdot A=16384$: the two agree closely while $\vartheta\lesssim1$ and the envelope becomes a strict upper bound as $\vartheta$ grows, as the constant in \eqref{eq:posterior-bound} allows.

Simulation at this scale does not materialize $M$ releases. Only three scalars per rule enter its aggregate, the sums of $w_m$ over the relevant and irrelevant groups and the sum of $w_m^2$; the group expectations are computed by quadrature, which is faithful because with $M$ of order $10^6$ these sums concentrate, and a subsample would add noise from the heavy-tailed irrelevant weights that has nothing to do with the mechanism. The rules are then drawn jointly through a Cholesky factor of the Gram matrix $\langle w^{(r)},w^{(r')}\rangle$, so all of them read one and the same release. At the smallest relevant fractions, $K/M\le1/256$, the ridge required by (R1) becomes comparable to the weighted coverage, which marks the finite-sample boundary of the posterior-weighting regime: there the weights carry almost no information and the plug-in rule tracks uniform weighting.

\subsection{Heterogeneous Rosters with Radii That Do Not Track Sample Sizes}\label{sec:apxF12}
This experiment tests whether $\Meff$ remains the operative quantity when the public radii do not track sample sizes, so that $\Meff$, $\Mstar$ and $M$ separate as in Proposition~\ref{prop:het-main}. It runs the complete pipeline of Algorithm~\ref{alg:pevi} with the full bonus $\Gamma^{(b)}_h+\Gamma^{\rm model}_h$, $W_h=(H-h+1)\sqrt d$, ridge $\lambda=2\tau_{\Lambda,h}$ and $r_{\rm alg}=d$.

The instance extends Appendix~\ref{sec:apxF11}: $d=12$, $H=4$, three actions with features $e_0,e_1,e_2$ and per-step rewards $0.5>0.35>0.2$, and deterministic transitions common to all actions. A relevant client splits its $N_m$ samples evenly over the three action directions and an irrelevant client over the nine unused directions $e_3,\dots,e_{11}$. Sample sizes are heterogeneous, $N_m\in\{16,64\}$, and each client declares either its exact radius $\|\Lambda_m\|_F$ ($N_m/\sqrt3$ if relevant, $N_m/3$ otherwise) or the conservative default $U_m^{(\Lambda)}=N_m$, independently of relevance; a fraction $q$ of clients uses the default. Calibration follows \eqref{eq:Ub} with the balanced allocation at $\delta=10^{-5}$. The grid is $M\in\{2^{20},2^{22},2^{24}\}$, $K/M\in\{1/64,1/16,1/4\}$, $q\in\{0,1/2,1\}$ and $\eps\in\{2,4,8,16,32\}$, giving $135$ configurations. Seven rules read the same release: uniform weights; size weights $w_m\propto N_m$; noise-level weights $w_m\propto1/U_m^{(\Lambda)}$; posterior weights $w_m=\nu_m/U_m^{(\Lambda)}$, with $\nu_m$ computed from client $m$'s own covariance releases under the correct prior $p$ or a prior four times too large or too small; and oracle weights $w_m=z_m/U_m^{(\Lambda)}$, which are not implementable. Each rule--configuration pair averages $200$ seeds, and group sums are computed by quadrature as in Appendix~\ref{sec:apxF11}.

\begin{table}[t]
\centering
\small
\begin{tabular}{@{}lrccc@{}}
\toprule
Subset & $n$ & $\Meff$ & $\Mstar$ & $M$\\
\midrule
All pairs & 945 & 0.037 & 0.042 & 0.174\\
$\lambda\le A/2$ ((R1) holds) & 541 & 0.017 & 0.033 & 0.125\\
$\lambda\le A/4$ & 401 & 0.012 & 0.028 & 0.073\\
$\lambda>A/2$ & 404 & 0.026 & 0.028 & 0.052\\
\bottomrule
\end{tabular}
\caption{Residual RMS of one common monotone fit of the realized error against $1/\sqrt{\rhot X}$ for $X=\Meff(w)$, $\Mstar(w)$ or $M$, over the rule--configuration pairs of Appendix~\ref{sec:apxF12}.}
\label{tab:hetero}
\end{table}

Table~\ref{tab:hetero} reports the residual RMS of one common monotone fit of the realized error against each participation scale, using $\lambda\le A(v^\star)/2$ as the operational form of (R1). Where (R1) holds, the error collapses against $\Meff$ (RMS $0.017$) rather than against $\Mstar$ ($0.033$) or $M$ ($0.125$), and the single pair of configurations on which $\Meff$ and $\Mstar$ predict opposite orderings with a significant error difference agrees with $\Meff$. Outside (R1) the two measures are close (RMS $0.026$ and $0.028$), and all four such pairs favor $\Mstar$, as expected once the covariance channel, which $\Meff$ does not price, enters the error.

Averaged over the $135$ configurations, the realized errors are $0.355$ for uniform, $0.371$ for size and $0.359$ for noise-level weights, $0.313$ for posterior weighting ($0.311$ and $0.322$ with the prior four times too large or too small), and $0.165$ for the oracle. Size and noise-level weights do no better than uniform pooling because neither uses target-direction coverage; with exact radii, noise-level weights even favor irrelevant clients, whose radii are smaller, and across configurations their $\Meff(w)$ ranges from $0.46$ to $1.36$ times its uniform value. Posterior weighting is robust to a fourfold prior misspecification (mean absolute change $0.011$, maximum $0.084$).

\end{document}